\PassOptionsToPackage{table}{xcolor}
\documentclass{FudanCVL}

\usepackage[misc]{ifsym}
\DeclareRobustCommand{\corresponding}{\text{\normalfont\Letter}} %
\usepackage{silence}
\usepackage{times} %

\usepackage{caption}
\usepackage{booktabs}
\usepackage{array}
\usepackage{multirow}
\usepackage{xspace}
\usepackage{amsmath}
\usepackage{amssymb}
\usepackage{colortbl}
\usepackage{multirow}
\usepackage{makecell}
\usepackage{environ}
\newcommand{\dblrule}{\Xhline{0.4pt}\noalign{\vskip1.5pt}\Xhline{0.4pt}}
\definecolor{objevtint}{HTML}{514579}
\newcommand{\hdrow}{\rowcolor{objevtint!14}[\dimexpr\tabcolsep-.15pt][\dimexpr\tabcolsep+.15pt]\global\rownum=0\relax}
\makeatletter
\newcommand{\stripes}{\rowcolors{1}{}{objevtint!5}%
  \def\@evenrowcolor{\gdef\CT@row@color{\CT@color{objevtint!5}\@tempdimb\dimexpr\col@sep-.15pt\relax\@tempdimc\dimexpr\col@sep+.15pt\relax}}}
\makeatother
\AtBeginEnvironment{table}{\stripes}
\AtBeginEnvironment{table*}{\stripes}
\renewcommand{\toprule}{\Xhline{0.8pt}}
\renewcommand{\midrule}{\Xhline{0.5pt}}
\renewcommand{\bottomrule}{\Xhline{0.8pt}}
\RenewExpandableDocumentCommand{\cmidrule}{d() m}{\Xcline{#2}{0.4pt}}
\makeatletter
\newdimen\ft@ta \newdimen\ft@tb \newdimen\ft@wa \newdimen\ft@wb \newdimen\ft@t
\NewEnviron{fittab}[2]{%
  \def\ft@measure##1{\setbox0=\hbox{\setlength{\tabcolsep}{##1}\begin{tabular}{#2}\BODY\end{tabular}}}%
  \ft@ta=0pt \ft@measure{\ft@ta}\ft@wa=\wd0
  \ft@tb=4pt \ft@measure{\ft@tb}\ft@wb=\wd0
  \@tempcnta=0
  \loop
    \ifdim\ft@wb=\ft@wa \ft@t=\ft@tb \else
      \ft@t=\dimexpr\ft@tb+(#1-\ft@wb)*\numexpr\dimexpr\ft@tb-\ft@ta\relax\relax/\numexpr\dimexpr\ft@wb-\ft@wa\relax\relax\relax
    \fi
    \ifdim\ft@t<.5pt \ft@t=.5pt \fi
    \ft@ta=\ft@tb \ft@wa=\ft@wb \ft@tb=\ft@t \ft@measure{\ft@tb}\ft@wb=\wd0
    \advance\@tempcnta 1
  \ifnum\@tempcnta<6 \repeat
  \setlength{\tabcolsep}{\ft@tb}%
  \begin{tabular}{#2}\BODY\end{tabular}}
\makeatother

\AtEndPreamble{\crefname{section}{Section}{Sections}\crefname{table}{Table}{Tables}\crefname{figure}{Figure}{Figures}\crefname{equation}{Equation}{Equations}}

\hypersetup{pdftitle={Objev: A Unified Object-Centric Decision Model},pdfauthor={Kaining Ying, Henghui Ding}}

\title{Objev: A Unified Object-Centric Decision Model}

\author[1]{Kaining Ying}
\author[1,\corresponding]{Henghui Ding}
\affiliation[1]{Fudan University, China}
\contribution[\corresponding]{Corresponding author}
\metadata[Project Page]{\url{https://FudanCVL.github.io/robotics/objev/}}
\metadata[GitHub]{\url{https://github.com/FudanCVL/Objev}}
\metadata[Hugging Face]{\url{https://huggingface.co/FudanCVL/Objev}}
\metadata[Email]{\email{henghui.ding@gmail.com}}

\makeatletter
\renewenvironment{figure}[1][]{\@float{figure}[!tp]}{\end@float}
\renewenvironment{table}[1][]{\@float{table}[!tp]}{\end@float}
\renewenvironment{figure*}[1][]{\@float{figure}[!tp]}{\end@float}
\renewenvironment{table*}[1][]{\@float{table}[!tp]}{\end@float}
\makeatother

\let\fudanabstract\abstract
\let\abstract\relax

\NewEnviron{abstract}{\global\let\abstractbody\BODY}
\begin{abstract}
We study whether a single candidate-selection model can make object-level decisions across image referring, reasoning segmentation, video track selection, and object association.
We present \textbf{Objev}, which takes an image or video, a question, and candidate masks, boxes, or tracks from an external generator, and outputs a probability for every candidate in one forward pass to select one, several, or no instances.
Each candidate enters a vision-language model as a hybrid instance, a token pooled from the model's own visual features followed by its box as text, and a Yes/No readout scores all candidates without generating an answer.
One checkpoint per scale (0.8B, 4B, and 9B) is trained on all tasks.
We also introduce \textbf{Objev-Bench}, groups of related image and video questions whose answers must stay fixed when options are reordered or added, and must change when the question, the referenced instance, or the target changes.
Objev-4B achieves \textbf{64.6\% exact-set accuracy} on Objev-Bench test, against at most 18.2\% for released decision models, and 77.8 gIoU on gRefCOCO val versus 68.9 for RAS-13B using the same candidates.
Because a RAS-style selector trained with the same backbone and data matches Objev-4B there, this lead stems mostly from backbone and data.
Under the same training recipe, hybrid instances outperform text boxes and object tokens by 3.0 and 1.8 points on Objev-Bench test, while generating the answer is more accurate but slower.
Accuracy is bounded by candidate recall and by the question types seen in training.
\end{abstract}

\fudanabstract{\abstractbody}

\makeatletter
\g@addto@macro\mymaketitle{%
  \vskip 0.38cm
  \begin{center}
  \includegraphics[width=\textwidth]{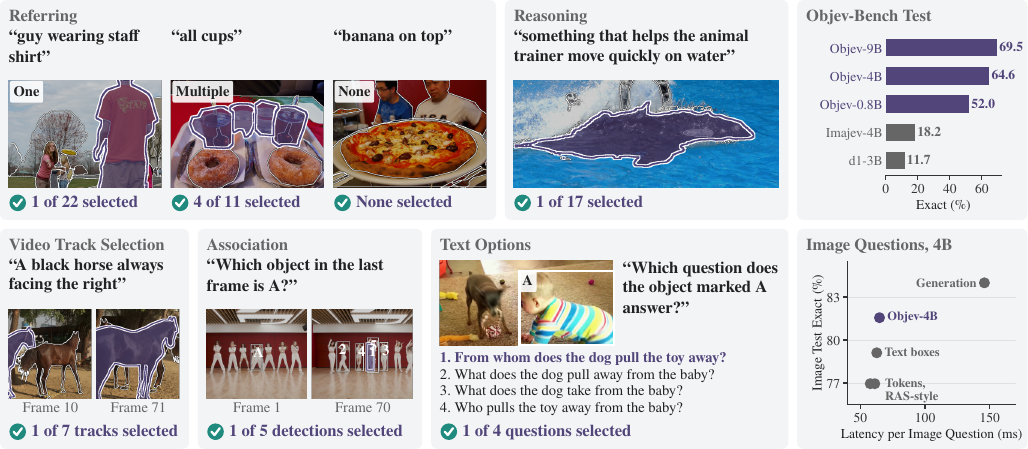}
  \captionof{figure}{Objev, One Decision Model for Object-Level Tasks. Given candidates from an external generator, one Objev-4B checkpoint selects one, several or no instances, a video track, the detection that continues a track, or the text option that matches an object (purple, real predictions, association question shortened). Right: exact-set accuracy on Objev-Bench test against released decision models, and exact accuracy on the image questions of the test against median latency on 1,000 dev questions on one H100 for Objev-4B and models trained with its recipe but another input or readout.}
  \label{fig:teaser}
  \end{center}}
\makeatother

\begin{document}
\maketitle
\section{Introduction}
\label{sec:intro}

JeV-style decision models~\cite{imajev2026,d12026,visualjev2026} answer a question by scoring the options they are given in one forward pass instead of generating an answer.
This suits perception pipelines, where the options already exist. In object-centric vision the options are image regions, video tracks, or detections that may continue a track, and the question itself may point at one of them.

Deciding over such options raises three difficulties.
The model must bind the question to specific instances rather than to the gist of the image, and instances of one kind often differ only in position, attributes or motion.
The answer may be one candidate, several, or none, and rejecting a question whose target is absent is as important as picking the right instance.
We test whether one checkpoint can perform image referring and reasoning, video track selection and detection association.

We present \textbf{Objev}, a unified object-centric decision model: one jointly trained checkpoint serves the object-level task families of \Cref{fig:teaser}.
Objev casts every task as one decision over externally provided candidates: given visual content, a question and $N$ candidates, it returns one probability per candidate.
Each candidate enters the language model as a \emph{hybrid instance}, an object token pooled from the model's own visual tokens inside the candidate box followed by the box as text, and a Yes/No readout decides all candidates in a single forward pass without generating an answer.
One set of weights per size is trained on referring, reasoning, video, composed and association questions, and counterfactual no-target questions improve rejection when the named kind is present but the described one is not.

Objev-Bench tests these decisions directly with groups of related questions, in which reordered or extended options must keep the answer and a changed question, referenced instance or target must change it; image and video benchmarks with predicted candidates test downstream results, and matched controls isolate representation and readout.

\noindent\textbf{Contributions.}
(1) \emph{Objev}, one checkpoint per size (0.8B, 4B and 9B) that selects one, several or no instances on images and videos, places instances in the question or among the options, and decides all options in one pass. Per-candidate binary selection follows RAS~\cite{cao2025ras} and mixed region features and coordinates follow Ferret~\cite{you2024ferret}; region tokens from backbone features follow GPT4RoI, RegionGPT and Groma~\cite{zhang2023gpt4roi,guo2024regiongpt,ma2024groma}. We pool the projected visual embeddings without an added encoder; our contribution is one decision interface and training recipe for images, videos, references and association. With the same candidates and decoding rule for both systems and thresholds chosen on validation, Objev-4B leads RAS-13B by 4.7 to 7.8 gIoU on gRefCOCO testA and testB at 2.2 times its speed.
(2) \emph{Objev-Bench}, grouped image and video decision questions with instances in questions and options, a dev split for design and a test split built afterwards on unused media.
(3) \emph{Matched controls} under one recipe: hybrid instances beat text boxes and object tokens at 4B but only object tokens at 9B, and generating answers is more accurate but slower.

\section{Related Work}
\label{sec:related}

\noindent\textbf{Decision Models.}
Imajev~\cite{imajev2026}, Visual Jev~\cite{visualjev2026} and d1~\cite{d12026} are public vision-language checkpoints that read a distribution over option codes at one position per question, an idea that predates them for text~\cite{robinson2023mcsb}; VQAScore~\cite{lin2024vqascore} reads $P(\text{yes})$ as an image--text score. Their options are short strings or marks drawn on the image.
We test them zero-shot natively. Objev starts from Qwen3.5~\cite{qwen35_2026}; Imajev-4B initializes only controlled studies.

\noindent\textbf{Object-Centric Representations and Candidate Selection.}
Two-stage referring methods rank detector proposals~\cite{yu2018mattnet}, and zero-shot methods score cropped or circled regions with CLIP~\cite{subramanian2022reclip,shtedritski2023redcircle,yang2023fgvp}.
MLLM selectors choose among specialist proposals or none~\cite{yang2025specialistmllm}, draw marks on proposals~\cite{yang2023som,carion2025sam3}, verify proposals one at a time~\cite{liu2025tfverify}, generate the indices of detector boxes~\cite{cardiel2025llmwrapper,jiang2024chatrex,jiang2025humanref,jiang2025rexthinker}, or score proposals outside the language model~\cite{wang2024llmseg,kang2025vgent,zhang2024groundhog,pieri2026panorama}. Video benchmarks ask for objects by motion expressions in MeViS~\cite{ding2023mevis,ding2025mevisv2}, in complex scenes in MOSEv2~\cite{ding2025mosev2} and the LSVOS challenge~\cite{liu2025lsvos}, by foresight expressions in FeVOS~\cite{lan2026fevos}, by omnimodal expressions in OmniAVS~\cite{ying2025omniavs}, across shots~\cite{hu2026saas} and by motion examples in MOVE~\cite{ying2025move}.
In video, SOLA~\cite{kim2024sola} matches SAM2 track tokens to the expression, AgentRVOS~\cite{jin2026agentrvos} reasons over SAM3 mask tracks without training, Molmo2~\cite{clark2026molmo2} generates object identities across frames, and YesTrack~\cite{hu2026yestrack} verifies tracked objects with Yes/No answers, trained per tracking task.
Region models feed regions as continuous tokens~\cite{yuan2024osprey,ma2024groma,yuan2025videorefer,heo2025omnirgpt}, as overlays~\cite{cai2024vipllava,wang2025rga3} or as coordinates in text~\cite{chen2023shikra,peng2023kosmos2,bai2025qwen25vl}, and Ferret~\cite{you2024ferret,zhang2024ferretv2} pairs a region's coordinates with its pooled features for regions in the question. VLM-FO1~\cite{liu2025vlmfo1} feeds candidate boxes as region tokens and generates the selected indices.
RAS~\cite{cao2025ras} is the closest design. It pools candidate masks into tokens with a frozen encoder ensemble, classifies all candidates in one pass and accepts reference masks in the prompt, and is trained for referring.
Generalized referring~\cite{liu2023gres,he2023grec,hu2023refzom,nguyen2024instalign} allows zero, one or several targets, and mask-decoding models~\cite{lai2024lisa,liu2025segzero,xia2024gsva,rasheed2024glamm,zhang2024psalm,yuan2025sa2va,zhou2026samtok,carion2025sam3,yuan2026instructsam} segment end to end. UNINEXT~\cite{yan2023uninext} unifies instance tasks, tracking included, without a language model. ISDA~\cite{ying2022isda} segments instances with position-aware deformable attention, and CTVIS~\cite{ying2023ctvis} and bidirectional SAM2 mask propagation~\cite{hu2026bisam2} associate instances across video frames. Choosing one referent among several candidates also underlies multimodal named entity disambiguation~\cite{zhou2024ned}, and relations between people are the subject of human interaction detection~\cite{wang2023h2h,meng2023hiu}. Objev leaves masks to the generator and covers image, video and association decisions in one checkpoint, as \Cref{tab:related_methods}\footnote{Tables and figures numbered with an S prefix are in the supplementary material.} summarizes.

\noindent\textbf{Visual Decision Benchmarks.}
VCR~\cite{zellers2019vcr} places object tags in questions and answers, and program-generated benchmarks~\cite{johnson2017clevr,liu2019clevrref,hudson2019gqa} execute questions on annotations.
Scoring a group of minimally different items is established by contrast sets~\cite{gardner2020contrast}, Winoground~\cite{thrush2022winoground}, the circular option orders of MMBench~\cite{liu2024mmbench} and NaturalBench~\cite{li2024naturalbench}. Broad benchmarks evaluate vision-language models over many tasks in MMT-Bench~\cite{ying2024mmtbench}, over multi-turn conversations with hierarchical ablation in ConvBench~\cite{liu2024convbench} and over space and events in real-life videos in SENRI~\cite{lan2026senri}, and WBench~\cite{ying2026wbench} evaluates interactive video world models, a line that includes text-controlled world generation~\cite{mao2026yume15,sun2026worldcraft} and long-video sampling~\cite{mao2026packforcing}.
Objev-Bench applies these ideas to image and video decisions whose options are visual instances.

\section{Objev: An Object-Centric Decision Model}
\label{sec:method}

\begin{figure*}[t]
\centering
\includegraphics[width=\textwidth]{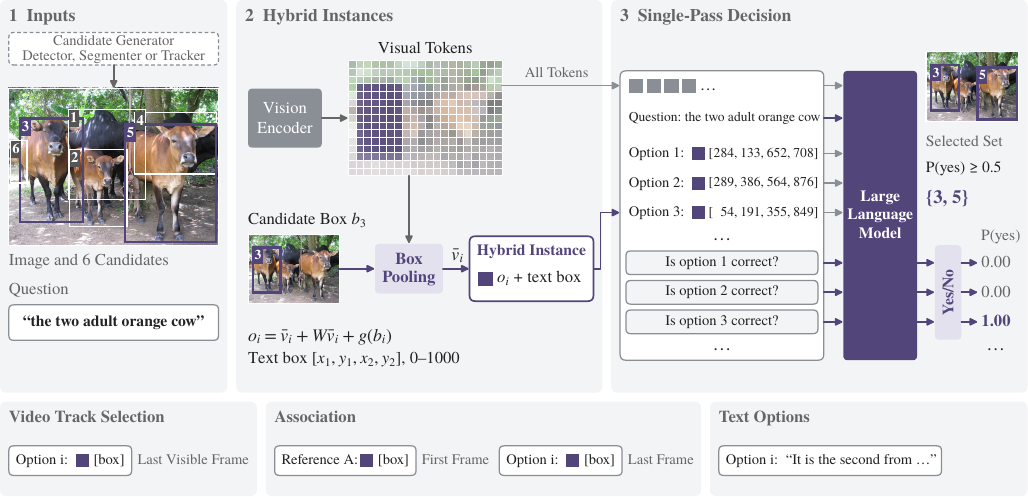}
\caption{Objev. An external generator provides the candidates. Each candidate becomes a hybrid instance, an object token $o_i$ box-pooled from the visual tokens followed by its box as text, and the language model answers one Boolean question per option in a single forward pass, giving $P(\text{yes})$ for every option. All options are listed before the decision turns. Values are real outputs of Objev-4B on gRefCOCO val, with its verbatim expression. The bottom row shows how other tasks fill the same prompt.}
\label{fig:method}
\end{figure*}

\subsection{Unified Decision Formulation}
\label{sec:task}
The input is visual content $V$ (an image or $T$ video frames), a question $q$, and an ordered candidate list $\mathcal{C}=(c_1,\dots,c_N)$ produced by a candidate generator before the question is seen. Objev computes
\begin{equation}
f_\theta(V, q, \mathcal{C}) = (p_1,\dots,p_N), \qquad p_i = P(\text{yes}\mid i, V, q, \mathcal{C}),
\label{eq:decision}
\end{equation}
conditioned on the whole list, since every decision sees all candidates. The default answer is $S_{0.5}=\{c_i: p_i\ge 0.5\}$, empty when no candidate passes, so rejection needs no separate output; all tables use it unless stated.
\noindent\textbf{Protocol-Aware Readout.}\label{sec:readout} Because every candidate has its own probability, the answer can follow what a benchmark guarantees without retraining. With $i^\ast=\arg\max_i p_i$ ($S=\varnothing$ for an empty list),
\begin{equation}
S=\begin{cases}
\{c_{i^\ast}\} & \text{exactly one target},\\
S_{0.5}\cup\{c_{i^\ast}\} & \text{at least one target},\\
\varnothing \text{ if } p_{i^\ast}<\tau, \text{ else } S_{0.5} & \text{targets may be absent},
\end{cases}
\label{eq:readout}
\end{equation}
applied respectively to RefCOCO/+/g and FineCops-Ref, to PhraseCut, MaskGroups-HQ and ReasonSeg, and to gRefCOCO and D$^3$, with $\tau$ chosen once per model on gRefCOCO val ($\tau=0.7$ for Objev-4B). \Cref{tab:unified,tab:unified_multi} use this readout; when target count and presence are unknown we use $S_{0.5}$.
Tasks differ only in what the candidates and the question hold, as the bottom of \Cref{fig:method} shows.
In referring and reasoning, a candidate is a mask or box in the image. In video track selection it is a track $\{m_i^t\}_{t=1}^{T}$ that may be empty in some frames. In association the question refers to an earlier observation of a track, and the candidates are the detections of a later frame.
Instances may also appear in the question as references, and options may be text, as when the question asks which statement holds for a referenced instance.
Objev does not generate, refine or propagate masks and tracks. The candidate generator supplies them, and the predicted mask is the union of the selected candidates.

\subsection{Hybrid Instance Representation}
\label{sec:objtok}
Let $\{v_j\}_{j=1}^{G}$ be the visual tokens that the vision encoder and its $2{\times}2$ merger produce for $V$. They lie in the input-embedding space of the language model, and each covers $32{\times}32$ pixels.
For candidate $c_i$, the weight $w_{ij}\in[0,1]$ is the fraction of token cell $j$ covered by the candidate's box in one frame. For a video track this is the last sampled frame in which the track is visible, and for a reference in the question the first sampled frame. The object token is
\begin{equation}
o_i = \bar v_i + W \bar v_i + g(b_i), \qquad \bar v_i=\frac{\sum_j w_{ij} v_j}{\max(\sum_j w_{ij},\epsilon)},
\label{eq:objtok}
\end{equation}
where $b_i=(x_1,y_1,x_2,y_2,a)$ holds the box corners normalized by the image size and the box area normalized by the image area, $W$ is a square linear layer of the hidden size, $g$ is an MLP with one hidden layer of 256 units and GELU, and $\epsilon=10^{-6}$.
$W$ and the last layer of $g$ start at zero, so at initialization $o_i=\bar v_i$, a weighted mean of the model's own visual input embeddings.
The \emph{hybrid instance} writes the object token, through a reserved placeholder whose input embedding is replaced by $o_i$, followed by the box in text, $h_i=\big(o_i,\ \texttt{[}x_1, y_1, x_2, y_2\texttt{]}\big)$, with integer corners on a 0--1000 scale.
The token carries the appearance of the region and the text gives coordinates that the language model can compare directly. Nothing is drawn on the image. Two masks with the same box, or two tracks with the same box in their encoding frame, receive the same instance, which happens for 0, 2 and 104 candidate pairs on RefCOCO, gRefCOCO and MeViS val.

\subsection{Single-Pass Decision Readout}
\label{sec:yesno}
\label{sec:decision}
The prompt gives the frames, the question, the references as \texttt{Reference A:} $h$, and the options as \texttt{Answer option $i$:} $h_i$ or as text.
It then appends one Boolean user turn per option, ``Is answer option $i$ a correct answer to the question?'', each followed by the assistant prefix, in the decision format of Imajev~\cite{imajev2026}.
At the last token of each prefix, a linear head produces 256 code logits, and a two-class softmax over its Yes and No logits gives $p_i$.
No answer token is generated or placed in the context, so all $N$ decisions come from one prefill. Later decision positions attend to earlier options and questions, so the decisions are not independent.
The per-option questions cost 121 to 142 tokens per candidate. Placing one decision position per option after the complete list is a cheaper layout; it changes exact accuracy on Objev-Bench test by $-0.3$ [$-1.1$, 0.5] at 4B and $+0.4$ [$-0.4$, 1.2] at 9B, so the layout is a deployment choice, as \Cref{sec:exp_ablation} details.

\subsection{Multi-Task Training and Absence Supervision}
\label{sec:training}
\noindent\textbf{Multi-Task Supervision.}
Every task becomes candidate-level labels. With annotated candidates a candidate is positive if it is a target, with predicted candidates if its mask has IoU at least 0.5 with a target, and on ReasonSeg the positives are a greedy union of candidates that maximizes IoU with the target. We insert no annotated target into SAM2 lists; a question whose target no mask covers uses annotated candidates.
Every candidate gets cross-entropy on its two logits, averaged over the candidates of a question without reweighting.
Objev starts from the original Qwen3.5 weights at 0.8B, 4B or 9B~\cite{qwen35_2026} with a newly initialized readout. We train rank-64 LoRA adapters, the readout and the object adapter ($W$, $g$), only the latter two for the first 200 updates, and keep the vision encoder frozen.
One training set mixes referring with annotated and SAM2 candidates, ReasonSeg, generalized referring, Objev-Bench training groups, long descriptions, video tracks and association questions, 428,781 questions in 335,651 groups. Videos use $T=8$ frames of at most $640{\times}480$ pixels, and candidate order is shuffled per sample.

\noindent\textbf{Complete Candidate Lists.}
The first stage caps each list at 24 candidates to bound sequence length, but predicted candidate sets are longer at test time, about 30 per image for Co-DETR and 36 for SAM2. A second stage of 2,000 updates on the same questions offers every candidate of the referring sources, which reduces the mismatch between training and test list lengths.

\noindent\textbf{Counterfactual Absence.}\label{sec:absence}
Outside gRefCOCO, referring data rarely ask for an absent object. Adapting the borrowed deceptive expressions of GRES~\cite{liu2023gres} to our mixture, we add no-target questions that keep an image and its candidates and take the expression of another training image of the same source whose target belongs to a category present here.
The expression then names a kind of object in the scene but describes an instance from elsewhere, so category evidence alone cannot reject it. These labels are not verified per question, and an expression may occasionally fit an instance by chance.
We draw one such question for 35\% of the RefCOCO+ and RefCOCOg groups, 28,206 in all. RefCOCO is left out because its location expressions often hold for another instance. The variant \emph{Objev, absence} adds them to the second stage, and Objev without a qualifier denotes the checkpoint trained without them.

\section{Objev-Bench}
\label{sec:bench}
\begin{figure*}[t]
\centering
\includegraphics[width=\textwidth]{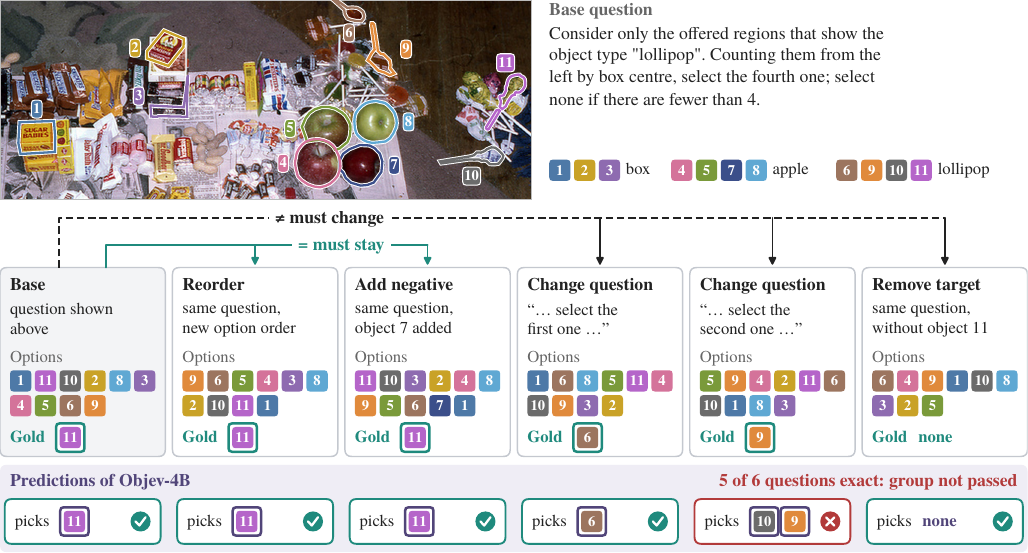}
\caption{One Objev-Bench Group of the Ordinal Image Family. Reorder and add-negative must keep the base answer, and the change and remove-target variants must change it. The bottom row shows predictions of Objev-4B, which answers five of the six questions exactly and therefore fails the group.}
\label{fig:bench_group}
\end{figure*}

\subsection{Task Coverage and Question Groups}
Objev-Bench asks image and video questions whose options are visual instances, about categories, attributes, relations, counts, order, motion and events. Instances appear in the options, in the question, or in both, and answers may hold one, several or no instances.
Every base question comes with related variants, and a model is scored on the whole group, as in \Cref{fig:bench_group}.
\emph{Reorder} permutes the options and \emph{add-negative} adds an instance checked not to match, and both must keep the answer.
\emph{Change} variants alter the question, the referenced instance or one step of the underlying program, and \emph{remove-target} deletes the correct instances from the options while the image is unchanged, so the answer must change.
Every question quantifies over the offered options. A program question states this in its text, every gold answer is the output of the program on the options actually offered, and a remove-target variant is generated only when the program returns the empty set on the remaining options. A human description refers to the scene, so removing its instances leaves no offered match.

\subsection{Data Construction and Validation}
Seven image families execute programs over LVIS~\cite{gupta2019lvis} validation annotations. Two image families reuse human answers from D$^3$ and ReasonSeg test, and four video families reuse those of Perception Test~\cite{patraucean2023perception}, ReVOS~\cite{yan2024visa} and GroundMoRe~\cite{deng2025groundmore}. No model predicts a gold answer.
\emph{Dev} has 1,590 groups and 5,783 questions over 921 source media in 13 families, and the representation and training recipe were chosen on it. An annotation-only filter drops LVIS groups whose deciding categories are not exhaustively labelled and ReVOS groups cut from MOSE videos, which may overlap training footage, leaving 1,346 groups and 4,871 questions on which dev is reported; \Cref{tab:objev_bench_filtered} gives unfiltered numbers.
\emph{Test} was built after these choices on 525 LVIS images and 1,072 Perception Test videos that no other split uses, 3,453 groups and 12,321 questions in 8 of the 13 families, and serves only reporting. Since it covers a subset of the families, it measures generalization to new media, not to new question types.
Independent annotators judged every gold answer, and both splits keep only the questions whose answer a majority of them confirms, 88.6 and 85.1\% of the built dev and test questions; three further annotators reviewed every kept question and judged none wrong or ambiguous.
Dropping questions leaves every relation intact: in the kept test groups with their base question, all 3,274 reorder and add-negative questions keep its answer and all 5,113 others change it, and the 411 groups that lost their base are scored on the questions that remain.
No training image or video appears in either split. Objev-Caption, a diagnostic set that joins all referring sentences of one COCO instance into a description of about 33 words, and the DanceTrack association questions are split by source media, and we report their test halves, disjoint in media from their dev halves.

\subsection{Evaluation Protocol and Metrics}
\emph{Exact} is exact-set accuracy per question, and \emph{Group} the fraction of groups with every question exact, with 2.8 to 4.6 questions per group by family. Group accuracy rises with exact accuracy as well as with agreement across variants, so it is not a pure consistency measure.
Shortcut baselines, namely answer priors and classifiers on box geometry or question text alone, reach 21 to 35\% exact and at most 7\% group accuracy per family.

\section{Experiments}
\begin{table*}[t]
\centering
\caption{Objev-Bench Dev and Test. Exact is exact-set accuracy, Group the share of groups with every question exact. Readout: native head of a released model, generated answer letters, question layout, or decisions after the option list. Both splits keep only questions whose gold answer a majority of annotators confirmed. The last block keeps the Objev-4B recipe and changes the input, the readout or both. Latency: median ms per dev question on one H100 during evaluation. $^\dagger$Given and reversed option order in one batched pass, 16 video frames. RAS-13B is compared in \Cref{tab:objev_ras} on the image questions with region options and no reference region; RAS accepts reference masks, but our adapter does not pass them.}
\vspace{-2mm}
\renewcommand{\arraystretch}{1.0}
\footnotesize
\begin{fittab}{\textwidth}{l|c|c|l|cc|cc|cc}
\toprule
\hdrow & & & & \multicolumn{2}{c|}{Dev} & \multicolumn{2}{c|}{Test} & \multicolumn{2}{c}{Latency} \\
\hdrow \multirow{-2}{*}{Model} & \multirow{-2}{*}{Params} & \multirow{-2}{*}{Readout} & \multirow{-2}{*}{Input} & Exact & Group & Exact & Group & Image & Video \\
\dblrule
\multicolumn{10}{l}{\emph{Zero-shot decision models}} \\
\midrule
Imajev-4B & 4B & Native & Marks & 21.9 & 4.2 & 18.2 & 4.1 & 87 & 301 \\
d1-3B & 3B & Native & Marks & 15.0 & 0.9 & 11.7 & 1.1 & 44 & 218 \\
Visual Jev-4B & 4B & Native & Marks & 5.6 & 0.7 & 3.0 & 0.5 & 66 & 275 \\
\midrule
\multicolumn{10}{l}{\emph{Zero-shot vision-language models}} \\
\midrule
Qwen3.8-27B & 27B & Generation & Text boxes & 36.2 & 7.1 & 29.7 & 4.1 & 172 & 491 \\
Qwen3-VL-32B & 32B & Generation & Text boxes & 41.4 & 12.6 & 35.6 & 7.9 & 164 & 514 \\
\midrule
\multicolumn{10}{l}{\emph{Objev, one checkpoint for all tasks}} \\
\midrule
Objev-0.8B & 0.8B & Question & Hybrid & 59.5 & 33.6 & 52.0 & 26.2 & \textbf{62} & \textbf{202} \\
Objev-4B & 4B & Question & Hybrid & 71.7 & 49.1 & 64.6 & 40.1 & 89 & 269 \\
Objev-9B & 9B & Question & Hybrid & 73.5 & 51.6 & 69.5 & 45.7 & 106 & 317 \\
Objev-4B$^\dagger$ & 4B & Question & Hybrid & 72.7 & 53.3 & 66.1 & 44.9 & 150 & 647 \\
Objev-9B$^\dagger$ & 9B & Question & Hybrid & \textbf{75.3} & \textbf{54.8} & \textbf{71.6} & \textbf{50.4} & 191 & 737 \\
\midrule
\multicolumn{10}{l}{\emph{Objev-4B recipe with one factor changed}} \\
\midrule
Qwen3.5-4B & 4B & Question & Text boxes & 68.9 & 43.8 & 61.6 & 36.3 & 86 & 267 \\
Qwen3.5-4B & 4B & Question & Tokens & 68.5 & 44.8 & 62.9 & 38.0 & 81 & 261 \\
Qwen3.5-4B & 4B & After list & Hybrid & 70.8 & 47.3 & 64.3 & 40.5 & 76 & 248 \\
Qwen3.5-4B & 4B & After list & Tokens & 67.7 & 44.1 & 62.3 & 37.7 & 72 & 231 \\
Qwen3.5-4B & 4B & Generation & Hybrid & 70.0 & 46.5 & 68.1 & 43.3 & 206 & 428 \\
\bottomrule
\end{fittab}
\label{tab:objev_bench}
\end{table*}

\begin{table*}[t]
\centering
\renewcommand{\arraystretch}{1.05}
\footnotesize
\caption{Single-Target Referring, Acc@0.5. One checkpoint per size serves this table and \Cref{tab:objev_bench,tab:unified_multi,tab:unified_video}. Candidates are SAM2 masks, and recall is the share of targets covered by a candidate at box IoU 0.5, as the scores are box-based. Imajev-4B answers zero-shot with its native readout on marked candidates; RAS-13B, TF-Verify and ChatRex-7B use the same candidates. $^\S$As reported, with its own UPN, GLEE and SAM candidates, and not ranked. FineCops-Ref: Precision@1 on expressions with a target. RefCOCO val also served recipe selection; \Cref{tab:provenance} confirms that no split shares media with training.}
\label{tab:unified}
\vspace{-2mm}
\begin{fittab}{\textwidth}{l|>{\centering\arraybackslash}p{1.1cm}>{\centering\arraybackslash}p{1.1cm}>{\centering\arraybackslash}p{1.1cm}|>{\centering\arraybackslash}p{1.1cm}>{\centering\arraybackslash}p{1.1cm}>{\centering\arraybackslash}p{1.1cm}|>{\centering\arraybackslash}p{1.1cm}>{\centering\arraybackslash}p{1.1cm}|>{\centering\arraybackslash}p{1.1cm}|>{\centering\arraybackslash}p{1.1cm}}
\toprule
\hdrow & \multicolumn{3}{c|}{RefCOCO} & \multicolumn{3}{c|}{RefCOCO+} & \multicolumn{2}{c|}{RefCOCOg} & Ref-L4 & FineCops \\
\hdrow & val & testA & testB & val & testA & testB & val & test & all & test \\
\midrule
\emph{Candidate recall} & 83.3 & 86.4 & 77.9 & 83.3 & 86.4 & 78.0 & 79.5 & 80.0 & 76.6 & 77.3 \\
\midrule
Imajev-4B, zero-shot & 17.4 & 12.1 & 21.6 & 15.7 & 12.1 & 17.5 & 20.7 & 18.8 & 18.3 & 19.6 \\
RAS-13B & -- & 80.7 & 69.9 & -- & -- & -- & -- & -- & -- & -- \\
TF-Verify, Qwen3-VL-4B & 40.4 & 37.5 & 39.9 & 35.6 & 35.5 & 33.2 & 41.0 & 40.1 & 38.3 & 48.8 \\
ChatRex-7B & 78.7 & 82.5 & 72.1 & 75.4 & 80.7 & 67.3 & 74.8 & 74.7 & 64.1 & 57.2 \\
VGent$^\S$ & 92.4 & 94.7 & 89.8 & 88.1 & 92.2 & 83.3 & 90.4 & 90.1 & -- & -- \\
\midrule
Objev-0.8B & 78.0 & 82.3 & 71.7 & 73.9 & 79.3 & 66.4 & 73.6 & 74.1 & 67.3 & 65.9 \\
Objev-4B & \textbf{79.7} & \textbf{83.5} & 73.9 & 77.2 & \textbf{81.7} & 69.6 & \textbf{75.4} & 76.0 & 69.8 & 69.8 \\
Objev-9B & 79.6 & 83.4 & \textbf{74.1} & \textbf{77.3} & 81.6 & \textbf{70.5} & \textbf{75.4} & \textbf{76.5} & \textbf{70.2} & \textbf{70.7} \\
\bottomrule
\end{fittab}
\vspace{2mm}
\caption{Multiple, Absent or Reasoning Targets, gIoU unless noted. Candidates are the Co-DETR masks released with RAS for gRefCOCO, SAM2 masks for ReasonSeg and PhraseCut, given boxes for D$^3$ and the released SAM masks for MaskGroups-HQ; recall is at mask IoU 0.5. Objev uses \Cref{eq:readout}, RAS-13B its released 0.5, and \Cref{tab:readout_rules} applies one rule to both; Sa2VA-4B uses its own masks, and Imajev-4B is not run on MaskGroups-HQ (up to 875 candidates). Objev, absence adds the questions of \Cref{sec:absence}. MG-HQ: MaskGroups-HQ, the 2,724 prompts without reference mask. gRefCOCO val and ReasonSeg val also served recipe selection, and gRefCOCO val set $\tau$.}
\label{tab:unified_multi}
\vspace{-2mm}
\begin{fittab}{\textwidth}{l|>{\centering\arraybackslash}p{1.1cm}>{\centering\arraybackslash}p{1.1cm}>{\centering\arraybackslash}p{1.1cm}|>{\centering\arraybackslash}p{1.1cm}>{\centering\arraybackslash}p{1.1cm}|>{\centering\arraybackslash}p{1.1cm}>{\centering\arraybackslash}p{1.1cm}|>{\centering\arraybackslash}p{1.1cm}|>{\centering\arraybackslash}p{1.1cm}|>{\centering\arraybackslash}p{1.1cm}}
\toprule
\hdrow & \multicolumn{3}{c|}{gRefCOCO} & \multicolumn{2}{c|}{gRefCOCO N-acc} & \multicolumn{2}{c|}{ReasonSeg} & D$^3$ & PhraseCut & MG-HQ \\
\hdrow & val & testA & testB & testA & testB & val & test & intra & test & val \\
\midrule
\emph{Candidate recall} & 98.3 & 95.0 & 94.3 & 95.0 & 94.3 & 60.5 & 61.9 & 100 & 53.7 & 74.1 \\
\midrule
Imajev-4B, zero-shot & 44.6 & 37.7 & 43.7 & 53.9 & 48.0 & 18.1 & 15.7 & 76.6 & 19.6 & -- \\
RAS-13B & 68.9 & 74.8 & 66.7 & 54.9 & 54.1 & 40.8 & 39.5 & 62.4 & -- & 55.3 \\
TF-Verify, Qwen3-VL-4B & 56.9 & 52.4 & 48.4 & 79.8 & 75.6 & 27.4 & 24.7 & \textbf{83.7} & 30.4 & -- \\
ChatRex-7B & 32.7 & 44.0 & 39.6 & 0.0 & 0.0 & 35.4 & 31.2 & 57.6 & 39.8 & -- \\
Sa2VA-4B, own masks & -- & -- & -- & -- & -- & \textbf{62.6} & 59.2 & -- & -- & -- \\
VGent$^\S$ & 77.1 & -- & -- & -- & -- & -- & 62.2 & -- & -- & -- \\
\midrule
Objev-0.8B & 75.6 & 77.4 & 65.8 & 75.7 & 75.6 & 53.6 & 52.6 & 73.0 & 45.3 & 57.5 \\
Objev-4B & 79.0 & 80.7 & 70.9 & 75.6 & 72.0 & 61.3 & 62.7 & 73.5 & 47.2 & 64.1 \\
Objev-9B & 79.5 & 81.0 & 70.5 & 78.5 & 72.6 & 61.4 & 63.5 & 76.5 & \textbf{48.1} & \textbf{64.9} \\
Objev-4B, absence & 81.6 & 81.7 & 72.4 & 84.2 & \textbf{79.9} & 60.9 & 62.8 & 81.8 & 47.2 & 63.2 \\
Objev-9B, absence & \textbf{82.5} & \textbf{82.1} & \textbf{73.3} & \textbf{85.6} & 79.7 & 61.7 & \textbf{64.4} & 81.9 & \textbf{48.1} & 64.0 \\
\bottomrule
\end{fittab}
\vspace{-3pt}
\end{table*}

\label{sec:exp}

\subsection{Experimental Setup}
\label{sec:setup}

\noindent\textbf{Models and Training.}
Objev is trained for 13,400 updates at effective batch 32 on capped candidate lists and 2,000 more on complete lists as in \Cref{sec:training}, and we report the last checkpoint at every size. \Cref{tab:provenance} shows that no evaluation split shares media with Objev training data. Seven development splits selected the design: RefCOCO, gRefCOCO and ReasonSeg val, MeViS valid\_u, Ref-DAVIS17 valid, the association dev half and Objev-Bench dev, and gRefCOCO val also set $\tau$.
Other trained models, e.g.\ selector A, are \emph{task-tuned} on one task family, listed in \Cref{tab:registry}.
A comparison is \emph{matched} when two models share initialization, data, candidates, optimizer and budget and differ in one factor. Released models (RAS-13B, ChatRex-7B, Groma-7B, Sa2VA-4B) are \emph{unmatched references}.

\noindent\textbf{Evaluation Levels.}
\emph{Given candidates} (Objev-Bench, Objev-Caption, association) test the decision alone.
\emph{Predicted candidates} test downstream results with an external generator: the Co-DETR~\cite{zong2023codetr} masks released with RAS (about 30 per image), SAM~2.1~\cite{ravi2024sam2} automatic masks (at most 64) and SAM2.1 tracks for video. We report the recall of every candidate set.
\emph{Oracle candidates}, all non-crowd COCO instances of the image, remove generation errors and serve as a diagnostic only.

\noindent\textbf{Benchmarks and Metrics.}
RefCOCO~\cite{kazemzadeh2014referitgame,yu2016refcoco} uses Acc@0.5 of the selected box. gRefCOCO~\cite{liu2023gres}, as released with RAS, and ReasonSeg use gIoU, the mean IoU between the unions of selected and target masks with 1 when both are empty, and gRefCOCO also N-acc, the share of no-target expressions answered with the empty set. Video uses J\&F and tracking HOTA.
Differences carry paired bootstrap 95\% intervals over images, media or sequences.

\subsection{Decision Accuracy on Objev-Bench}
\label{sec:exp_bench}
Objev-4B reaches 71.7 and 64.6\% exact and 49.1 and 40.1\% group accuracy on dev and test, and Objev-9B 73.5 and 69.5\%. Released zero-shot models reach at most 21.9 and 18.2\% (decision models) and 41.4 and 35.6\% (vision-language models up to 32B); they never trained on these questions, so only the matched controls of the last block of \Cref{tab:objev_bench} test our design. On test, hybrid instances lead text boxes by 3.0 [2.1, 3.9] and object tokens by 1.8 [0.9, 2.7] exact, and a RAS-style selector, object tokens read after the option list, by 2.3 [1.3, 3.2].
Generating the answer letters is 1.7 lower on dev but 3.5 [2.5, 4.5] higher on test. In \Cref{tab:latency_readout}, it takes 146 against 65\,ms per image and 282 against 197\,ms per video question.
Per-option probabilities let orders be averaged in one batched pass: the given and reversed order with 16 frames, chosen on dev, raise Objev-4B on test to 66.1 and 44.9\%, 2.0 [1.1, 3.1] below generation in exact and 1.6 [0.1, 3.1] above in group, at 103 and 466\,ms (Objev-9B: 0.7 [$-0.3$, 1.8] below 9B generation).

\subsection{One Model across Visual Tasks}
\label{sec:exp_general}
\label{sec:exp_gref}
\noindent\textbf{Image Instance Selection.}
With SAM2 candidates, Objev-4B reaches 83.5 and 73.9 Acc@0.5 on RefCOCO testA and testB in \Cref{tab:unified}; a candidate covers the target for 85.3 and 76.7\% of the expressions, on which it reaches 96.3 and 92.9 (9 and 11\% on the rest), so most errors are missed targets.
On gRefCOCO with the Co-DETR candidates released with RAS and the fixed 0.5 threshold of RAS, where \Cref{tab:unified_multi} uses \Cref{eq:readout}, it reaches 80.2 and 71.7 gIoU on testA and testB, 5.4 and 5.0 above the released RAS-13B and 2.7 and 2.3 above the published RAS-13B fine-tuned on gRefCOCO~\cite{cao2025ras}. With one rule for both and thresholds chosen on val per system, Objev-4B leads by 4.7 to 7.8 gIoU in \Cref{tab:readout_rules}, all intervals above zero, with N-acc within three points. Our RAS-style selector, trained with the backbone and data of Objev-4B, scores 0.5, 0.1 [$-0.2$, 0.4] and 0.4 [0.0, 0.9] gIoU above Objev-4B on gRefCOCO val, testA and testB, so most of the lead over RAS-13B comes from backbone, data and training.
It differs from our task-tuned selector A by $-0.4$ [$-0.8$, 0.0] and $+1.7$ [0.9, 2.5] gIoU on testA and testB, with 8.3 and 9.9 points lower N-acc, a gap that absence supervision in \Cref{sec:exp_ablation} mostly closes: Objev-4B, absence reaches 80.7, 81.5 and 72.9 gIoU on val, testA and testB at 0.5, above every published segmentation model in \Cref{tab:reported_gres} on val and testA.
On ReasonSeg test Objev-4B reaches 62.7 gIoU with SAM2 candidates, against 39.5 for RAS-13B with the same candidates and 59.2 for Sa2VA-4B with its own masks. On the MaskGroups-HQ prompts that place reference masks in the question, it reaches 35.5 gIoU against 35.7 for RAS-13B.

\begin{table}[t]
\centering
\caption{Video and Association Questions. Candidates are SAM2.1 tracks generated without the expression; recall is at mask IoU 0.5. MeViS: expressions with a target. Ref-DAVIS17 valid also served recipe selection. Objev-Bench is in \Cref{tab:objev_bench}.}
\vspace{-2mm}
\renewcommand{\arraystretch}{1.05}
\footnotesize
\setlength{\tabcolsep}{2pt}
\begin{fittab}{0.7\linewidth}{l|c|c|cc|cc}
\toprule
\hdrow & MeViS & Ref-DAVIS & \multicolumn{2}{c|}{Association} & \multicolumn{2}{c}{Objev-Caption} \\
\hdrow & J\&F & J\&F & Exact & Group & Exact & Group \\
\midrule
\emph{Candidate recall} & 72.3 & 73.8 & -- & -- & -- & -- \\
\midrule
Imajev-4B, zero-shot & 24.5 & 28.6 & 5.4 & 0.0 & 30.8 & 21.0 \\
Sa2VA-4B, own masks & 47.1 & -- & -- & -- & -- & -- \\
\midrule
Objev-0.8B & 41.6 & 59.8 & 57.5 & 28.8 & 94.0 & 86.9 \\
Objev-4B & 48.2 & \textbf{62.5} & 71.4 & 49.0 & 97.2 & 93.9 \\
Objev-9B & \textbf{50.2} & 62.3 & \textbf{73.8} & \textbf{51.9} & \textbf{99.2} & \textbf{97.7} \\
\bottomrule
\end{fittab}
\label{tab:unified_video}
\end{table}

\noindent\textbf{Video Track Selection.}
In \Cref{tab:unified_video}, Objev-4B reaches 48.2 J\&F on MeViS valid~\cite{ding2023mevis,ding2025mevisv2} with SAM2.1 tracks built without the expression, against 47.1 for Sa2VA-4B and 49.6 for ReferDINO on their own masks in \Cref{tab:video}, with 69.3 for the best track per target. Replacing every shown frame by the last, with candidate tokens and boxes unchanged, costs 4.2 [1.7, 6.7] J\&F on MeViS and 10.0 [8.4, 11.6] exact on Objev-Bench video, so decisions use the other frames.

\noindent\textbf{Track Association.}
\label{sec:exp_track}
Objev-4B answers 71.4\% of the eight-frame association questions in \Cref{tab:unified_video} exactly and 66.0\% of the two-frame questions a tracker poses in \Cref{tab:assoc_bench}. Inside ByteTrack~\cite{zhang2022bytetrack} on DanceTrack~\cite{sun2022dancetrack}, it is asked only when geometry is ambiguous. On the 13 validation sequences unused in selection it gains 5.3 HOTA [0.5, 11.4] over ByteTrack with the same box output and $+1.1$ [$-1.4$, 4.5] over BoT-SORT~\cite{aharon2022botsort} with re-identification (3.4 and 0.7 on all 25), a feasibility demonstration.

\subsection{Inference Efficiency and Model Scaling}
\label{sec:exp_fast}
\noindent\textbf{Runtime and Candidate Count.}
Timed in one job on one H100 with the same Co-DETR candidates on 500 gRefCOCO val images, Objev-4B takes a median 114.8\,ms per query and Objev-0.8B 60.5\,ms, against 254.8\,ms for RAS-13B in \Cref{tab:latency_suite}, at 77.8, 74.0 and 68.9 gIoU with the 0.5 readout. 
With UPN~\cite{jiang2024chatrex} boxes as SAM2-L prompts (109\,ms per image), Objev-4B takes end to end a median 216\,ms at 91.8 Acc@0.5 on RefCOCO val in \Cref{tab:speed}.

\noindent\textbf{Model Scaling.}
In \Cref{tab:objev_bench,tab:unified,tab:unified_multi,tab:unified_video}, from 0.8B to 4B, Objev-Bench test exact grows by 12.6 and association by 13.9; from 4B to 9B, RefCOCO Acc and gRefCOCO gIoU move at most 0.5 and Objev-Bench test exact 4.9 [3.9, 5.8].

\subsection{Ablation Studies and Generalization}
\label{sec:exp_ablation}
\label{sec:exp_acc}
\noindent\textbf{Instance Representation.}
Beyond Objev-Bench, \Cref{tab:alltask_controls} shows that the representations differ by at most 0.4 in referring accuracy with oracle candidates at 4B; object tokens give the highest gRefCOCO N-acc, and hybrid instances lead on association.
Trained only on Objev-Bench, the lead over text boxes is 6.3 [5.3, 7.2] exact on test and holds over three seeds, two initializations, d1-3B and generation. Under the all-task recipe it is 3.0 to 3.8 exact at 4B over three seeds, but at 9B text boxes are 0.4 [$-0.5$, 1.3] above Objev-9B on test.

\noindent\textbf{Readout.}
Deciding after the option list stays within 1.8 of Objev-4B on every benchmark of \Cref{tab:alltask_controls}, and the RAS-style selector within 0.5 in gRefCOCO gIoU but 2.0 and 4.4 lower on ReasonSeg and association. Generation is 3.3 lower in gRefCOCO N-acc, 4.2 higher on association.

\noindent\textbf{Complete Candidate Lists.}
The 2,000 complete-list updates add 9.8 [8.7, 11.0] gIoU on gRefCOCO val over the capped first stage at 4B and beat an equally long, unstable capped continuation at every checkpoint in \Cref{tab:continuation_diag}.

\noindent\textbf{Absence Supervision.}
Counterfactual no-target questions in the same 2,000 updates raise gRefCOCO N-acc at 0.5 by 8.1 [7.1, 9.1] and 6.3 [5.4, 7.3] on testA and testB and gIoU by 1.3 and 1.2, while T-acc falls by 1.0 and 0.6. In \Cref{tab:absence}, RefCOCO, RefCOCO+ and MeViS move by $-0.4$ to $+0.8$, and Objev-Bench test exact by $-1.1$.

\noindent\textbf{Joint Training.}
Against specialists with each family's share of the updates, Objev-4B loses at most 2.6 points and gains 8.9 exact on association and 12.2 and 7.5 J\&F on MeViS and Ref-DAVIS17.

\noindent\textbf{Held-Out Question Families.}
Retrained on Objev-Bench alone with six families removed, a hybrid model from the Imajev initialization falls from about 82 to 56\% exact on those families, and its lead over text boxes there shrinks to 1.1 [$-1.6$, 3.6]; in \Cref{tab:objev_heldout}, the full Objev recipe without them reaches 61.9 against 85.1\% for Objev-4B.

\section{Conclusion and Limitations}
\label{sec:conclusion}

\noindent\textbf{Conclusion.}
Objev turns referring, reasoning, video track selection and association into one decision over given candidates, made by one checkpoint per size in a single forward pass.
Each candidate enters the model as a hybrid instance, a pooled visual token followed by its box as text, and a Yes/No readout scores all candidates at once, so the model selects one, several or no instances without generating an answer.
On Objev-Bench, whose related questions require an answer to stay fixed or to change, Objev-4B reaches 64.6\% and Objev-9B 69.5\% exact-set accuracy, against at most 18.2\% for released decision models.
On gRefCOCO val Objev-4B reaches 77.8 gIoU against 68.9 for RAS-13B with the same candidates, but a RAS-style selector trained with the same backbone and data matches it, so this lead comes mostly from backbone and data.
Under one training recipe, hybrid instances exceed text boxes and object tokens by 3.0 and 1.8 points on Objev-Bench test, and generating the answer is more accurate there at more than twice the latency per image question on one H100.

\noindent\textbf{Limitations.}
Objev can only select what the candidate generator offers, whose recall ranges from 53.7 to 100\% on the reported splits, and the question layout adds about 140 tokens per candidate. Masks with the same box share one instance, since both its token and its text come from the box. A video track enters as one token pooled from the last sampled frame in which it is visible, so the token itself carries no motion. At 9B, text boxes are 0.4 points above hybrid instances on Objev-Bench test, so the gain over text boxes holds at 4B only. Without training on a question family, Objev-4B loses 23 points on it, so task coverage need not imply transfer to new question types. Objev-Bench test covers 8 of the 13 families and so measures generalization to new media only.

\clearpage
\beginappendix
\crefalias{section}{appendix}\crefalias{subsection}{appendix}\crefalias{subsubsection}{appendix}
\crefname{appendix}{Appendix}{Appendices}\Crefname{appendix}{Appendix}{Appendices}
\section{Implementation Details}
\label{sec:supp_impl}

\noindent\textbf{Prompts.}
The question layout starts with one user turn that contains the image or frames and the text
\texttt{Expression: "<e>"}, a line \texttt{Judge every candidate separately. Zero, one, or several candidates may match.}, and one line \texttt{<label>: <object token>} per candidate.
It then appends, for every candidate, a user turn with the question \texttt{Does candidate <label> match the expression "<e>"?} and the three Boolean option codes of the decision model (yes, no, unknown), followed by the assistant prefix; the readout, the loss and the prediction use only the yes and no logits, so unknown is listed in the prompt as in the decision model's pretraining format but never scored.
The decision is read at the last token of each assistant prefix.
The compact and branch layouts use one user turn with the expression, the line \texttt{Each candidate object below is judged separately. Zero, one, or several candidates may match.}, the generic question \texttt{Does the candidate object match the expression "<e>"?} and the option codes; the assistant prefix is followed directly by the $N$ object tokens, and the decision for a candidate is read at its object token.
The choice readout asks \texttt{Each option is one candidate object in the image. Which candidate does "<e>" refer to?} and lists the candidates as options.
For the marks baseline, each candidate is outlined and labelled with a letter on the image, the option text is \texttt{the object marked <label>}, and no object token is used.
d1-3B and Visual Jev-4B use the question templates of their own releases with yes and no as answers, read at the language-model head rows of those two tokens.

\noindent\textbf{Objev-Bench Prompts.}
An Objev-Bench question is one user turn with the image or frames, the line \texttt{Question: <q>}, one line \texttt{Reference <label>: <object token>} per instance that the question mentions, and one line \texttt{Answer option <k>: <object token>} or \texttt{Answer option <k>: <text>} per option; for videos the frame times are listed, references describe the first sampled frame and visual options the last sampled frame in which they are visible.
It is followed, for every option, by a user turn with the Boolean question \texttt{Is answer option <k> a correct answer to the question?} and the option codes, and the decision is read at each assistant prefix as in the question layout, with the two-logit loss of the main text for instance and text options alike.
The marks variant writes \texttt{the object with the orange label 'ref <label>'} and \texttt{the object with the purple label '<label>'} for marks drawn on the frames, and the text-box variant \texttt{the object in the box [x1, y1, x2, y2]} on a 0--1000 scale; the hybrid variant keeps the object token and appends \texttt{[x1, y1, x2, y2]} on the same scale.
Each question of a group is processed independently.

\noindent\textbf{Model Registry.}
\Cref{tab:registry} lists every model we trained and the tables that use it.
Names are reused across tables only as listed there: ``A'' is the compact binary selector trained on one referring set.
Two differences between families matter when reading the tables.
The Q models start from Imajev-4B and are trained with oracle candidates (the gRefCOCO ones on the dataset authors' export), whereas A--E start from Qwen3.5-4B and are trained with SAM2 candidates on the RAS-release split; both are evaluated on Co-DETR candidates in \Cref{tab:grefcoco_full}, which neither saw in training.
Bootstrap intervals use 1,000 draws in the three gRefCOCO threshold tables of selector A and in the Objev-Bench and Objev-Caption analyses, 10,000 for FineCops-Ref and 2,000 elsewhere.
\begin{table*}[t]
\centering
\caption{Model Registry. Every trained model with the tables and figures that use it. Clean splits exclude every image of a RefCOCO-family or gRefCOCO evaluation split, and native is the yes and no rows of the 256-code readout.}
\vspace{-2mm}
\renewcommand{\arraystretch}{1.1}
\footnotesize
\begin{fittab}{\linewidth}{>{\raggedright\arraybackslash}m{0.15\linewidth}|>{\raggedright\arraybackslash}m{0.1\linewidth}|>{\raggedright\arraybackslash}m{0.07\linewidth}|>{\raggedright\arraybackslash}m{0.07\linewidth}|>{\raggedright\arraybackslash}m{0.3\linewidth}|c|>{\raggedright\arraybackslash}m{0.14\linewidth}}
\toprule
\hdrow Name & Initialization & Layout & Head & Training Data and Candidates & Updates & Used in \\
\dblrule
Marks-Q, Tokens-Q, text boxes, hybrid, single target & Imajev-4B & Q & native, choice or yes/no & clean train split of RefCOCO, RefCOCO+ or RefCOCOg, one model per set; oracle & 2,000 & \Cref{tab:main_image,tab:ablation,tab:detector}, \Cref{fig:scaling} \\
Marks-Q, Tokens-Q, text boxes, hybrid, gRefCOCO & Imajev-4B & Q & native yes/no & clean gRefCOCO train, dataset authors' export; oracle & 2,000 & \Cref{tab:grefcoco_full,tab:broad,tab:reasonseg_full} \\
Video-only marks, tokens & Imajev-4B & Q & native yes/no & MeViS train; annotated tracks & 2,000 & \Cref{tab:video,tab:video_predicted} \\
Backbone pairs & Qwen3.5-4B, d1-3B, Visual Jev-4B & Q & yes/no of each release & clean train split of each set; oracle & 2,000 & \Cref{tab:backbone_transfer_full} \\
ReasonSeg-adapted Q & Marks-Q, Tokens-Q, gRefCOCO & Q & native yes/no & ReasonSeg train, 239 images; SAM2, greedy-union labels & $+300$ & \Cref{tab:reasonseg,tab:reasonseg_full} \\
\midrule
A--E, RefCOCO & Qwen3.5-4B & compact, question or branches & binary or native & clean RefCOCO train; SAM2, IoU labels & 2,000 & \Cref{tab:selector_controls,tab:selector_scaling}, \Cref{fig:selector_controls} \\
A--E, gRefCOCO & Qwen3.5-4B & as above & binary or native & clean gRefCOCO train, RAS release, 186,625 expressions; SAM2, IoU labels & 2,000 & \Cref{tab:grefcoco_full,tab:selector_controls,tab:grefcoco_sam2,tab:grefcoco_threshold,tab:target_counts,tab:maskgroups_hq,tab:latency_suite,tab:latency_scaling} \\
A--E, ReasonSeg & A--E, gRefCOCO & as above & as above & ReasonSeg train; SAM2, greedy-union labels unless noted & $+300$ & \Cref{tab:selector_controls,tab:label_controls} \\
A, E at 9B and 27B & Qwen3.5-9B, Qwen3.8-27B & compact, branches & binary & clean RefCOCO train; SAM2, IoU labels & 2,000 & \Cref{tab:selector_scaling} \\
Token components & Qwen3.5-4B & compact & binary & as A on RefCOCO, one GPU with 32 accumulation steps & 2,000 & \Cref{tab:adapter_ablation} \\
\midrule
Objev-Bench controls: marks, text boxes, tokens, hybrid & Imajev-4B & Q & native & Objev-Bench train, 85,870 questions & 2,500 & \Cref{tab:objev_bench,tab:objev_bench_filtered,tab:caption,tab:fresh_holdout} \\
Objev-Bench controls: marks, text boxes, hybrid & Qwen3.5-4B & Q & yes/no & as above & 2,500 & \Cref{tab:objev_bench,tab:objev_bench_filtered} \\
Objev-Bench at 9B: text boxes, hybrid & Qwen3.5-9B & Q & yes/no & as above & 2,500 & \Cref{tab:objev_bench,tab:caption} \\
Representation variants & Imajev-4B & Q & native & Objev-Bench train and Objev-Caption train, 112,847 questions & 3,500 & \Cref{tab:objtoken_variants,tab:latency_readout} \\
Generation controls: marks, text boxes, hybrid & Qwen3.5-4B & generated letters & LM head & Objev-Bench train; rank-64 LoRA of the same shape & 2,500 & \Cref{tab:objev_bench,tab:objev_bench_filtered,tab:fresh_holdout} \\
Association-trained marks, text boxes, tokens, hybrid & Imajev-4B Objev-Bench controls & Q & native & association questions on two frames from DanceTrack train, without the five calibration sequences & $+1{,}500$ & \Cref{tab:assoc_bench,tab:tracking} \\
\midrule
Objev-0.8B, 4B, 9B & Qwen3.5-0.8B, 4B, 9B & Q & yes/no & all-task training set, 428,781 questions with capped candidate lists, then the same questions with complete lists; hybrid instances & 13,400 $+$ 2,000 & \Cref{tab:unified,tab:grefcoco_full,tab:objev_bench,tab:objev_bench_filtered,tab:fresh_holdout,tab:generalist_all,tab:alltask_latency,tab:latency_suite,tab:latency_scaling,tab:reported_gres,tab:reported_video,tab:broad,tab:reasonseg,tab:caption,tab:assoc_bench,tab:video,tab:video_predicted}, \Cref{fig:teaser,fig:qualitative} \\
\bottomrule
\end{fittab}
\label{tab:registry}
\end{table*}

\noindent\textbf{Model and Optimization.}
The object adapter is a linear layer of the hidden size and an MLP $5\rightarrow256\rightarrow d$ with GELU.
Training uses AdamW without weight decay, gradient clipping at 1.0, BF16 autocast with a float32 readout, linear warmup over the first 5\% of updates and cosine decay to 10\% of the peak learning rate, and the backbone's native dynamic image resolution.
The peak learning rate is $2{\times}10^{-5}$ for LoRA and the readout and $10^{-4}$ for the object adapter in every run; grouped-question models (Objev-Bench and Objev) see images and video frames resized to fit $640{\times}480$, eight frames per video, and train on 8 GPUs with one question per GPU and four accumulation steps (effective batch 32).
LoRA has rank 64 and scale 128 without dropout on the query, key, value and output projections, the MLP projections, and the input and output projections of the gated delta layers of the language model.
For runs that start from original Qwen weights, LoRA uses the same configuration with fresh weights and the 256-code readout is newly initialized; the ``native'' head of such a run is this readout restricted to the yes and no rows, and the ``binary'' head is a separate two-way linear layer without bias.
Each GPU processes one expression per step and gradients are accumulated to the effective batch.
Runs use four or eight 80\,GB GPUs, except the token-component models of \Cref{tab:adapter_ablation}, which use one GPU with 32 accumulation steps.
Training from Imajev-4B on a single dataset uses the image-level exclusion described in the main text; it removes about 1.9k images per training set.

\noindent\textbf{Candidates.}
Oracle image candidates are the non-crowd COCO instances.
SAM2 candidates come from SAM~2.1 Hiera-L automatic mask generation with stability threshold 0.90, mask NMS at IoU 0.8 and at most 64 masks per image.
\emph{Training candidates.} Every training question of an image referring source uses one of two pools, fixed per question. A source with instance annotations (RefCOCO, RefCOCO+, RefCOCOg, gRefCOCO, LVIS) assigns each question to its annotated instances or its SAM2 masks by a fixed hash, half each; FineCops-Ref, PhraseCut and ReasonSeg use SAM2 masks only. A SAM2 pool contains the SAM2 masks of the image and nothing else: no annotated target is inserted, and overlapping masks are kept. A SAM2 candidate is positive when its mask IoU with a target is at least 0.5, so a target may have several positive candidates; a target that no single mask covers is labelled with the greedy union of masks that maximizes its IoU if that union reaches 0.5. A question whose target is covered neither way uses its annotated instances when the source has them and is dropped otherwise. In the final training set 142,134 of the 269,273 image referring questions (52.8\%) use SAM2 pools (42 to 44\% for the annotated sources), 25.5\% of these have more than one positive candidate and 12.7\% have no target. Pools with the targets inserted (SAM2+targets, \Cref{sec:supp_sam2gt}) are evaluation diagnostics only and were never used for training.
Video candidates in the predicted regime start from SAM~2.1 automatic masks at three evenly spaced keyframes; masks that overlap an existing track at IoU 0.5 or more are dropped and the rest are propagated in both temporal directions, up to 32 tracks per video.
RAS-13B is the released RAS-13B General checkpoint, run with its official inference and evaluation code on the listed candidates; the task-fine-tuned checkpoints of its paper are not released.

\noindent\textbf{Released Selectors.}
Generative selectors are Set-of-Mark prompting~\cite{yang2023som} with Qwen3-VL-4B~\cite{qwen3vl2025}, Groma-7B~\cite{ma2024groma} and ChatRex-7B~\cite{jiang2024chatrex}, and the region models receive our candidates in place of their own proposals.
TF-Verify~\cite{liu2025tfverify} verifies each marked candidate separately and uses Set-of-Mark to resolve ambiguous single-target cases. Zero-shot Imajev-4B sees marks and uses its choice interface. On Objev-Bench every zero-shot decision model instead answers each marked option with its own native yes/no readout in the question layout and selects the options where yes is more likely, so any subset, including the empty set, can be expressed.

\section{Related Selection Methods}
\label{sec:supp_related}
\begin{table*}[t]
\centering
\providecommand{\cmark}{\checkmark}
\providecommand{\xmark}{$\times$}
\providecommand{\pmark}{$\circ$}
\caption{Decision Models that Score Given Candidates in One Pass. Given means the candidates come from outside the model, Form is how they reach the model, 0/N that zero and several targets are both evaluated, InQ that the question can refer to regions, and 1 ckpt that one checkpoint covers three or more task types. \cmark\ yes, \xmark\ no, $\circ$ partial, -- not stated.}
\vspace{-2mm}
\footnotesize
\begin{fittab}{\textwidth}{l|c|c|ccccc|c}
\toprule
\hdrow Method & Given & Form & 0/N & InQ & Video & Assoc. & 1 ckpt & LLM \\
\dblrule
Imajev-4B~\cite{imajev2026} & \pmark & Marks & \xmark & \xmark & -- & \xmark & -- & 4B \\
Visual Jev-4B~\cite{visualjev2026} & \pmark & Marks & \xmark & \xmark & -- & \xmark & -- & 4B \\
d1-3B~\cite{d12026} & \pmark & Marks & \xmark & \xmark & -- & \xmark & -- & 3B \\
JEV-27B~\cite{jev27b2026} & \pmark & Marks & \xmark & \xmark & -- & \xmark & -- & 27B \\
\midrule
MAttNet~\cite{yu2018mattnet} & \cmark & Feature & \xmark & \xmark & \xmark & \xmark & \xmark & none \\
ReCLIP~\cite{subramanian2022reclip} & \cmark & Crop & \xmark & \xmark & \xmark & \xmark & -- & none \\
LLM-Seg~\cite{wang2024llmseg} & \cmark & Feature & \pmark & \xmark & \xmark & \xmark & \xmark & 7B \\
PSALM~\cite{zhang2024psalm} & \pmark & Token & \pmark & \cmark & \cmark & \xmark & \cmark & 1.3B \\
PANORAMA~\cite{pieri2026panorama} & \pmark & none & \cmark & \xmark & \xmark & \xmark & \cmark & 4B \\
GROUNDHOG~\cite{zhang2024groundhog} & \cmark & Token & \cmark & \cmark & \xmark & \xmark & \cmark & 7B \\
VGent~\cite{kang2025vgent} & \cmark & Query & \cmark & \cmark & \xmark & \xmark & \xmark & 7B \\
RAS~\cite{cao2025ras} & \cmark & Token & \cmark & \cmark & \xmark & \xmark & \cmark & 13B \\
SOLA~\cite{kim2024sola} & \cmark & Feature & \pmark & \xmark & \cmark & \pmark & \xmark & none \\
\midrule
Objev & \cmark & Hybrid & \cmark & \cmark & \cmark & \cmark & \cmark & 0.8/4/9B \\
\bottomrule
\end{fittab}
\label{tab:related_methods}
\end{table*}

\begin{table*}[t]
\centering
\caption{Functions of Related Selection Methods. Entries follow the papers and, where they are silent, the official code. Targets lists support for one, several and no targets, and One checkpoint whether one set of weights is reported across tasks.}
\vspace{-2mm}
\renewcommand{\arraystretch}{1.1}
\small
\begin{fittab}{\textwidth}{l|>{\raggedright\arraybackslash}p{2.2cm}|>{\raggedright\arraybackslash}p{3.7cm}|>{\raggedright\arraybackslash}p{2.5cm}|c|c|>{\raggedright\arraybackslash}p{1.9cm}}
\toprule
\hdrow Method & Candidates & Candidates in the model & Readout & Targets & Video & One checkpoint \\
\dblrule
RAS~\cite{cao2025ras} & SAM or Co-DETR masks & tokens mask-pooled from a separate frozen four-encoder ensemble & one pass, binary per candidate & yes / yes / yes & no & yes, best rows task-tuned \\
Ferret~\cite{you2024ferret} & none, boxes are generated & coordinates and sampled features, for regions in the question only & generated coordinates & yes / yes / not evaluated & no & yes \\
TF-Verify~\cite{liu2025tfverify} & YOLO-World boxes & boxes drawn on the image & True/False per box, then an index & yes / no / abstains & no & training-free \\
ChatRex~\cite{jiang2024chatrex} & UPN or user boxes & RoIAlign tokens with box encodings and index tokens & generated indices & yes / yes / not stated & no & yes \\
VGent~\cite{kang2025vgent} & UPN, GLEE and SAM boxes & box queries of a decoder that cross-attends to a frozen MLLM & one pass, binary per box & yes / yes / yes & no & no, one per benchmark \\
\midrule
Objev & masks, boxes or tracks from any source & coordinates as text with tokens pooled from the backbone's own visual tokens & one pass, yes probability per candidate & yes / yes / yes & yes & yes \\
\bottomrule
\end{fittab}
\label{tab:related_functions}
\end{table*}

\Cref{tab:related_functions} compares Objev with the closest selection methods. RAS and VGent also classify every candidate in one pass, and RAS and ChatRex also feed candidates to the language model as pooled tokens. Pairing coordinates with pooled features follows Ferret, which uses it for regions in the question.
Objev differs in pooling the backbone's own visual tokens, in taking tracks as candidates, and in reporting one checkpoint per size across referring, video, association, descriptions and Objev-Bench.

\section{gRefCOCO Exports and Thresholds}
\label{sec:supp_gref}
\begin{table}[t]
\centering
\caption{gRefCOCO Validation Split of the RAS Release at Threshold 0.5. Pos.\ is gIoU on expressions with targets. RAS-13B is our run of the released General checkpoint, GRES-FT the published RAS-13B fine-tuned on gRefCOCO, and Co-DETR candidates cover 98.3\% of targets.}
\vspace{-2mm}
\renewcommand{\arraystretch}{1.1}
\small
\begin{fittab}{\linewidth}{c|l|ccccc}
\toprule
\hdrow & Selector & gIoU & cIoU & N-acc & T-acc & Pos. \\
\dblrule
 & RAS-13B & 68.86 & 64.46 & 57.19 & 99.39 & 77.07 \\
 & GRES-FT~\cite{cao2025ras} & 74.64 & 70.48 & 69.05 & -- & -- \\
 & Marks, question & 71.47 & 63.84 & 81.58 & 88.33 & 64.36 \\
 & Text boxes, question & 78.66 & 73.98 & 76.95 & 97.69 & 79.87 \\
 & Tokens, question & 78.30 & 72.35 & 78.28 & 96.89 & 78.31 \\
 & Hybrid, question & 78.76 & 73.67 & 77.59 & 97.53 & 79.58 \\
 & Selector A & 80.31 & 74.36 & 84.61 & 94.49 & 77.29 \\
 & Objev-0.8B & 74.00 & 70.34 & 69.32 & 97.00 & 77.29 \\
 & Objev-4B & 77.82 & 73.76 & 73.94 & 98.14 & 80.54 \\
\multirow{-10}{*}{\rotatebox{90}{Co-DETR}} & Objev-9B & 78.14 & 74.25 & 74.65 & 98.03 & 80.59 \\
\midrule
 & RAS-13B & 76.80 & 75.28 & 56.59 & 99.75 & 91.01 \\
 & Marks, question & 84.29 & 82.02 & 77.30 & 97.16 & 89.20 \\
 & Text boxes, question & 86.81 & 84.82 & 76.64 & 98.96 & 93.97 \\
 & Tokens, question & 87.00 & 85.46 & 76.84 & 98.81 & 94.15 \\
 & Hybrid, question & 87.14 & 85.55 & 76.87 & 98.92 & 94.37 \\
 & Selector A & 87.47 & 84.79 & 85.70 & 94.18 & 88.71 \\
 & Objev-0.8B & 81.18 & 80.27 & 67.18 & 98.58 & 91.03 \\
 & Objev-4B & 85.20 & 84.15 & 72.57 & 99.04 & 94.08 \\
\multirow{-9}{*}{\rotatebox{90}{Oracle}} & Objev-9B & 85.53 & 84.49 & 73.69 & 98.95 & 93.86 \\
\midrule
\multicolumn{2}{l|}{Always empty} & 41.29 & 0.00 & 100.0 & 0.00 & 0.00 \\
\bottomrule
\end{fittab}
\label{tab:grefcoco_full}
\end{table}

\begin{table*}[t]
\centering
\caption{Five Matched Qwen3.5-4B Selectors on the Complete gRefCOCO Validation Split. SAM2 candidates have 80.0\% mask recall over target instances.}
\vspace{-2mm}
\renewcommand{\arraystretch}{1.1}
\small
\begin{fittab}{0.8\textwidth}{c|l|ccccc|cc}
\toprule
\hdrow & & & & & & & \multicolumn{2}{c}{gIoU} \\
\hdrow \multirow{-2}{*}{Candidates} & \multirow{-2}{*}{Selector} & \multirow{-2}{*}{gIoU} & \multirow{-2}{*}{cIoU} & \multirow{-2}{*}{N-acc} & \multirow{-2}{*}{T-acc} & \multirow{-2}{*}{Pos.} & Single & Multi \\
\dblrule
 & A, compact, binary & 73.26 & 62.75 & 86.42 & 82.23 & 64.00 & 57.31 & 68.53 \\
 & B, compact, native & 73.65 & 63.14 & 86.64 & 83.36 & 64.52 & 57.65 & 69.17 \\
 & C, question, native & 72.49 & 62.75 & 83.18 & 84.18 & 64.98 & 58.46 & 69.39 \\
 & D, branches, native & 73.02 & 62.57 & 85.79 & 82.25 & 64.04 & 57.14 & 68.72 \\
\multirow{-5}{*}{SAM2} & E, branches, binary & 73.57 & 62.88 & 86.91 & 82.66 & 64.19 & 57.37 & 68.81 \\
\midrule
 & A, compact, binary & 87.47 & 84.79 & 85.70 & 94.18 & 88.71 & 86.39 & 90.28 \\
 & B, compact, native & 88.22 & 85.65 & 86.02 & 95.15 & 89.78 & 87.76 & 91.14 \\
 & C, question, native & 87.10 & 84.59 & 82.59 & 95.72 & 90.28 & 88.77 & 91.30 \\
 & D, branches, native & 87.05 & 84.43 & 84.44 & 94.28 & 88.89 & 86.80 & 90.30 \\
\multirow{-5}{*}{Oracle} & E, branches, binary & 87.64 & 84.62 & 85.49 & 94.54 & 89.15 & 86.78 & 90.76 \\
\bottomrule
\end{fittab}
\label{tab:grefcoco_sam2}
\end{table*}

Two public exports contain different gRefCOCO validation expression sets, neither a subset of the other.
The JSON currently distributed by the dataset authors contains 14,229 validation expressions, 5,324 with several targets and 8,905 with none, and no single-target expression.
The split released with RAS contains 16,870 expressions: 3,999 single-target, 5,905 multi-target and 6,966 no-target.
Sample identifiers differ between the two, so we do not join them.
For the RAS release we matched every ground-truth mask to a COCO annotation at pixel IoU 1.
The main text uses only the RAS release. Our run of the released RAS-13B on its validation split gives 68.86 gIoU, 64.46 cIoU and 57.19 N-acc, against 68.86, 64.44 and 57.19 published.
\Cref{tab:grefcoco_sam2} gives all five matched selectors on the complete split with SAM2 and oracle candidates; its Single and Multi columns are the gIoU on the 3,999 single-target and 5,905 multi-target expressions.
All rows of \Cref{tab:grefcoco_full,tab:grefcoco_sam2} follow the convention of the official script (an expression without target scores 1 if the prediction is empty and 0 otherwise); rescoring the stored predictions of A--E from masks reproduces the logged values exactly.
With SAM2 candidates, B exceeds A by 0.39 gIoU [0.15, 0.64], D minus B is $-0.63$ [$-0.90$, $-0.37$] and E exceeds A by 0.31 [0.05, 0.57].
These differences are below one point and of mixed sign.

\noindent\textbf{Instance-Level Metrics.}
\begin{table*}[t]
\centering
\caption{Instance-Level Metrics on testA and testB. gRefCOCO uses the Co-DETR candidates released with RAS at threshold 0.5, and selections are matched to targets one to one at mask IoU 0.5. Count error is in instances, $N$ is the candidate tercile within the split, and RefCOCO uses oracle candidates.}
\vspace{-2mm}
\renewcommand{\arraystretch}{1.1}
\small
\begin{fittab}{\textwidth}{c|l|cccc|c|cccc|c}
\toprule
\hdrow & & \multicolumn{5}{c|}{testA} & \multicolumn{5}{c}{testB} \\
\hdrow & Metric & RAS-13B & A & 0.8B & 4B & 4B $-$ RAS & RAS-13B & A & 0.8B & 4B & 4B $-$ RAS \\
\dblrule
 & Precision & 64.3 & 86.5 & 75.5 & 77.0 & $+12.7$ [$11.5$, $14.1$] & 53.2 & 72.4 & 63.4 & 65.3 & $+12.1$ [$9.8$, $14.4$] \\
 & Recall & 90.7 & 82.4 & 85.5 & 89.1 & $-1.6$ [$-2.3$, $-0.9$] & 83.5 & 69.4 & 75.2 & 79.7 & $-3.8$ [$-5.1$, $-2.5$] \\
 & F1 & 75.3 & 84.4 & 80.2 & 82.6 & $+7.4$ [$6.6$, $8.1$] & 65.0 & 70.8 & 68.8 & 71.8 & $+6.8$ [$5.3$, $8.3$] \\
 & Exact set & 64.8 & 74.6 & 71.2 & 76.3 & $+11.5$ [$10.6$, $12.4$] & 50.0 & 57.1 & 58.8 & 62.1 & $+12.0$ [$10.9$, $13.2$] \\
 & Exact count & 67.4 & 77.1 & 74.9 & 79.2 & $+11.8$ [$10.8$, $12.6$] & 55.0 & 60.8 & 65.6 & 66.8 & $+11.8$ [$10.5$, $13.2$] \\
\multirow{-6}{*}{\rotatebox{90}{Instances}} & Count error & 0.77 & 0.36 & 0.49 & 0.45 & $-0.32$ [$-0.36$, $-0.28$] & 0.96 & 0.61 & 0.68 & 0.66 & $-0.30$ [$-0.37$, $-0.23$] \\
\midrule
 & All & 74.8 & 80.6 & 77.2 & 80.2 & $+5.4$ [$4.9$, $5.8$] & 66.7 & 70.0 & 68.5 & 71.7 & $+5.0$ [$4.3$, $5.7$] \\
 & No target & 54.9 & 78.4 & 64.3 & 70.2 & $+15.3$ [$14.0$, $16.6$] & 54.1 & 75.0 & 63.2 & 65.1 & $+11.0$ [$9.7$, $12.2$] \\
 & 1 target & 82.0 & 82.0 & 82.0 & 83.9 & $+1.9$ [$1.4$, $2.4$] & 67.5 & 63.0 & 66.8 & 70.2 & $+2.7$ [$1.5$, $4.0$] \\
 & 2 targets & 82.9 & 85.6 & 84.1 & 86.0 & $+3.1$ [$2.6$, $3.6$] & 76.6 & 76.2 & 76.8 & 80.6 & $+4.0$ [$2.9$, $5.1$] \\
 & 3+ targets & 73.1 & 70.5 & 72.1 & 75.7 & $+2.6$ [$1.5$, $3.6$] & 72.5 & 63.9 & 67.1 & 71.6 & $-0.8$ [$-2.9$, $1.3$] \\
 & Low $N$ & 77.5 & 82.9 & 79.6 & 81.9 & $+4.4$ [$3.8$, $5.1$] & 73.1 & 77.5 & 74.2 & 76.6 & $+3.5$ [$2.5$, $4.5$] \\
 & Mid $N$ & 74.7 & 80.8 & 76.6 & 79.9 & $+5.2$ [$4.4$, $6.0$] & 65.5 & 69.2 & 67.4 & 70.7 & $+5.2$ [$4.1$, $6.3$] \\
\multirow{-8}{*}{\rotatebox{90}{gIoU}} & High $N$ & 72.1 & 77.8 & 75.2 & 78.6 & $+6.6$ [$5.8$, $7.3$] & 61.2 & 62.8 & 63.5 & 67.6 & $+6.4$ [$5.0$, $7.7$] \\
\midrule
\multicolumn{2}{l|}{RefCOCO Acc@0.5} & -- & -- & 95.5 & 97.3 & -- & -- & -- & 93.6 & 95.9 & -- \\
\multicolumn{2}{l|}{RefCOCO exact ID} & -- & -- & 95.1 & 97.2 & -- & -- & -- & 91.8 & 94.5 & -- \\
\bottomrule
\end{fittab}
\label{tab:instance_metrics}
\end{table*}

\Cref{tab:instance_metrics} matches selected candidates to targets one to one at mask IoU 0.5. On testA and testB, Objev-4B exceeds RAS-13B by 7.4 [6.6, 8.1] and 6.8 [5.3, 8.3] points of instance F1 and by 11.5 [10.6, 12.4] and 12.0 [10.9, 13.2] points of exact-set accuracy. RAS-13B recalls more targets, 90.7 and 83.5\% against 89.1 and 79.7\%, at 64.3 and 53.2\% precision against 77.0 and 65.3\%.
The gIoU lead is largest on no-target expressions, 15.3 and 11.0, and grows with the number of candidates, from 4.4 and 3.5 in the lowest tercile to 6.6 and 6.4 in the highest. With three or more targets it is 2.6 [1.5, 3.6] on testA and $-0.8$ [$-2.9$, 1.3] on testB.
With oracle candidates on RefCOCO, Objev-4B selects the exact target instance for 97.2 and 94.5\% of the expressions.

\noindent\textbf{One Rule for Both Systems.}
\begin{table*}[t]
\centering
\caption{One Set Rule for Both Systems on gRefCOCO. Objev-4B and RAS-13B score the same Co-DETR candidates released with RAS; each rule is applied to the stored per-candidate scores of both. \emph{Single} keeps every candidate scoring at least $t$; \emph{Gate} is \Cref{eq:readout} (no target if the top score is below $a$, else every candidate at 0.5 or more and the top one; with $a\ge0.5$, as for every selected gate, this equals $S_{0.5}$). $t$ and $a$ maximize gIoU on the complete validation split, per system, so validation columns are in-sample; testA and testB use them unchanged. Pos.\ is gIoU on expressions with targets. Difference: Objev-4B minus RAS-13B, paired bootstrap 95\% interval over images.}
\vspace{-2mm}
\small
\begin{fittab}{\textwidth}{l|l|c|cccc|cccc|cccc}
\toprule
\hdrow & & & \multicolumn{4}{c|}{val} & \multicolumn{4}{c|}{testA} & \multicolumn{4}{c}{testB} \\
\hdrow \multirow{-2}{*}{Rule} & \multirow{-2}{*}{System} & \multirow{-2}{*}{$t$ / $a$} & gIoU & Pos. & N-acc & T-acc & gIoU & Pos. & N-acc & T-acc & gIoU & Pos. & N-acc & T-acc \\
\dblrule
Fixed 0.5 & Objev-4B & 0.50 & 77.8 & 80.5 & 73.9 & 98.1 & 80.2 & 83.1 & 70.2 & 98.7 & 71.7 & 74.3 & 65.1 & 92.3 \\
Fixed 0.5 & RAS-13B & 0.50 & 68.9 & 77.1 & 57.2 & 99.4 & 74.8 & 80.6 & 54.9 & 99.5 & 66.7 & 71.7 & 54.1 & 96.8 \\
 & Difference &  & \multicolumn{4}{c|}{gIoU $+9.0$ [8.4, 9.5]} & \multicolumn{4}{c|}{gIoU $+5.4$ [4.9, 5.8]} & \multicolumn{4}{c}{gIoU $+5.0$ [4.4, 5.8]} \\
\midrule
Single $t$ & Objev-4B & 0.70 & 78.4 & 77.5 & 79.7 & 94.4 & 80.0 & 81.3 & 75.6 & 96.9 & 69.8 & 69.0 & 72.0 & 85.3 \\
Single $t$ & RAS-13B & 0.92 & 73.9 & 69.9 & 79.5 & 88.0 & 75.0 & 75.1 & 74.6 & 93.2 & 62.7 & 58.3 & 73.7 & 76.6 \\
 & Difference &  & \multicolumn{4}{c|}{gIoU $+4.6$ [4.0, 5.2]} & \multicolumn{4}{c|}{gIoU $+5.0$ [4.4, 5.6]} & \multicolumn{4}{c}{gIoU $+7.2$ [6.2, 8.1]} \\
\midrule
Gate $a$, Eq.~\eqref{eq:readout} & Objev-4B & 0.72 & 79.0 & 78.1 & 80.4 & 93.7 & 80.7 & 82.0 & 76.3 & 96.5 & 70.7 & 69.9 & 72.9 & 84.3 \\
Gate $a$, Eq.~\eqref{eq:readout} & RAS-13B & 0.94 & 74.5 & 69.4 & 81.8 & 85.3 & 76.0 & 75.8 & 76.6 & 91.1 & 63.0 & 57.9 & 75.8 & 72.3 \\
 & Difference &  & \multicolumn{4}{c|}{gIoU $+4.5$ [3.9, 5.1]} & \multicolumn{4}{c|}{gIoU $+4.7$ [4.2, 5.3]} & \multicolumn{4}{c}{gIoU $+7.8$ [6.8, 8.8]} \\
\bottomrule
\end{fittab}
\label{tab:readout_rules}
\end{table*}

\Cref{tab:unified_multi} reads Objev with \Cref{eq:readout} and RAS-13B at its released 0.5. \Cref{tab:readout_rules} instead applies each of three rules to both systems' stored scores, with the free threshold chosen on validation per system (the finer grid gives $a=0.72$ for Objev-4B, against $\tau=0.7$ on the grid of \Cref{tab:unified_multi}).
At 0.5 most of the lead comes from rejection: N-acc is 15.3 and 11.0 points higher on testA and testB.
With a validation-selected single threshold or gate, RAS-13B rejects as often as Objev-4B (N-acc within 3 points), and Objev-4B still leads by 5.0 [4.4, 5.6] and 4.7 [4.2, 5.3] gIoU on testA and by 7.2 [6.2, 8.1] and 7.8 [6.8, 8.8] on testB, now through higher T-acc and positive-only gIoU (6.2 to 12.0 points).

\noindent\textbf{Encoding Collisions.}\label{sec:supp_collisions}
A hybrid instance depends only on a candidate's box and on the frame it is pooled from; the frame index is not written in the text, but the object token is pooled from that frame's visual tokens. Two candidates therefore collide only when they share a box in the same frame. Among the 1,098,311 candidate pairs of the RefCOCO val images with SAM2 candidates, none has the same 0--1000 text box or box IoU of 0.9 or more. Among the 1,332,416 Co-DETR candidate pairs of gRefCOCO val, 2 share the text box and 22 overlap at box IoU 0.9, and for 5 of the 8,314 covered expressions every covering candidate has such a near-duplicate among the non-covering ones. Among 672,829 pairs of MeViS valid SAM2.1 tracks encoded in the same frame, 104 share the box and 1,307 (0.19\%) overlap at box IoU 0.9. Collisions are thus rare with these generators, but a generator that emits nested masks with one box, or tracks that coincide in their last visible frame, would expose the limitation.

\noindent\textbf{Held-Out Thresholds.}
\begin{table*}[t]
\centering
\caption{Held-Out Rejection Thresholds on gRefCOCO Validation. RAS release with 16,870 expressions, with thresholds cross-fitted over two halves of the validation images.}
\vspace{-2mm}
\renewcommand{\arraystretch}{1.1}
\small
\begin{fittab}{0.9\textwidth}{c|c|l|c|ccccc}
\toprule
\hdrow Cand. & Rule & Selector & $t$ & gIoU & cIoU & N-acc & T-acc & Pos. \\
\dblrule
 & & RAS-13B & 0.92 / 0.92 & 73.85 & 67.09 & 79.47 & 87.95 & 69.90 \\
 & & A, compact, binary & 0.54 / 0.60 & 80.36 & 74.39 & 86.16 & 93.10 & 76.28 \\
 & & B, compact, native & 0.68 / 0.68 & 81.26 & 74.80 & 89.35 & 92.14 & 75.58 \\
 & & E, branches, binary & 0.62 / 0.66 & 80.85 & 74.13 & 88.16 & 92.35 & 75.70 \\
 & & A $-$ RAS-13B & & $+6.51$ & $+7.29$ & $+6.69$ & $+5.15$ & $+6.38$ \\
 & \multirow{-6}{*}{\rotatebox{90}{Max gIoU}} & \footnotesize 95\% interval & & \footnotesize [$+5.9$, $+7.1$] & \footnotesize [$+6.2$, $+8.3$] & \footnotesize [$+5.7$, $+7.6$] & \footnotesize [$+4.2$, $+6.2$] & \footnotesize [$+5.5$, $+7.2$] \\
\cmidrule{2-9}
 & & RAS-13B & 0.50 & 68.86 & 64.46 & 57.19 & 99.39 & 77.07 \\
 & & A, compact, binary & 0.13 / 0.07 & 72.82 & 66.25 & 64.63 & 99.33 & 78.58 \\
 & & B, compact, native & 0.15 / 0.05 & 72.85 & 65.56 & 65.35 & 99.33 & 78.13 \\
 & & E, branches, binary & 0.15 / 0.09 & 73.62 & 67.00 & 66.65 & 99.40 & 78.52 \\
 & & A $-$ RAS-13B & & $+3.96$ & $+1.79$ & $+7.44$ & $-0.06$ & $+1.51$ \\
\multirow{-12}{*}{\rotatebox{90}{Co-DETR}} & \multirow{-6}{*}{\rotatebox{90}{T-acc}} & \footnotesize 95\% interval & & \footnotesize [$+3.4$, $+4.5$] & \footnotesize [$+1.0$, $+2.6$] & \footnotesize [$+6.5$, $+8.4$] & \footnotesize [$-0.4$, $+0.2$] & \footnotesize [$+1.0$, $+2.0$] \\
\midrule
 & & RAS-13B & 0.92 / 0.94 & 81.22 & 77.59 & 77.42 & 91.42 & 83.90 \\
 & & A, compact, binary & 0.52 / 0.50 & 87.44 & 84.76 & 85.95 & 93.98 & 88.50 \\
 & & B, compact, native & 0.56 / 0.50 & 88.12 & 85.48 & 86.66 & 94.49 & 89.15 \\
 & & E, branches, binary & 0.54 / 0.48 & 87.65 & 84.55 & 85.66 & 94.48 & 89.05 \\
 & & A $-$ RAS-13B & & $+6.22$ & $+7.17$ & $+8.53$ & $+2.56$ & $+4.60$ \\
 & \multirow{-6}{*}{\rotatebox{90}{Max gIoU}} & \footnotesize 95\% interval & & \footnotesize [$+5.5$, $+6.8$] & \footnotesize [$+6.0$, $+8.3$] & \footnotesize [$+7.5$, $+9.5$] & \footnotesize [$+1.7$, $+3.5$] & \footnotesize [$+3.6$, $+5.6$] \\
\cmidrule{2-9}
 & & RAS-13B & 0.50 & 76.80 & 75.28 & 56.59 & 99.75 & 91.01 \\
 & & A, compact, binary & 0.04 / 0.03 & 77.13 & 71.73 & 59.23 & 99.70 & 89.73 \\
 & & B, compact, native & 0.03 / 0.03 & 76.15 & 70.48 & 58.47 & 99.72 & 88.59 \\
 & & E, branches, binary & 0.03 / 0.03 & 74.97 & 69.34 & 55.96 & 99.75 & 88.33 \\
 & & A $-$ RAS-13B & & $+0.34$ & $-3.55$ & $+2.64$ & $-0.05$ & $-1.29$ \\
\multirow{-12}{*}{\rotatebox{90}{Oracle}} & \multirow{-6}{*}{\rotatebox{90}{T-acc}} & \footnotesize 95\% interval & & \footnotesize [$-0.2$, $+0.9$] & \footnotesize [$-4.5$, $-2.7$] & \footnotesize [$+1.6$, $+3.8$] & \footnotesize [$-0.2$, $+0.1$] & \footnotesize [$-1.9$, $-0.7$] \\
\bottomrule
\end{fittab}
\label{tab:grefcoco_heldout}
\end{table*}

In the held-out analysis of \Cref{tab:grefcoco_heldout}, the task-tuned selector A leads RAS-13B by 6.51 [5.91, 7.12] gIoU on val with cross-fitted thresholds.
The 1,500 validation images of the RAS release (the dataset authors' export counted in \Cref{tab:provenance} has 1,501) are split at random into two halves of 750 images (8,430 and 8,440 expressions); a threshold is chosen on one half from the grid 0.02 to 0.98 in steps of 0.02, or by matching T-acc, and applied to the other, and the two halves are pooled.
This is cross-fitting within the validation split.
A, B and E are Qwen3.5-4B selectors trained on the RAS-release train split with SAM2 candidates, and RAS-13B is the released General checkpoint, an unmatched reference.
One threshold $t$ decides existence and membership, and the $t$ column lists the two fold thresholds.
Under Max gIoU every system takes the threshold in $\{0.02, \dots, 0.98\}$ with the highest gIoU on the selection half.
Under T-acc, RAS-13B keeps 0.5 and ours take the threshold whose T-acc on the selection half is the closest value not below that of RAS-13B.
In \Cref{tab:grefcoco_heldout,tab:grefcoco_test,tab:grefcoco_threshold}, Pos.\ is gIoU on expressions with targets and intervals are paired bootstrap intervals over images with 1,000 draws.
Intervals hold the fold thresholds fixed and do not cover the uncertainty of threshold selection. On testA and testB (\Cref{tab:grefcoco_test}) thresholds chosen on the whole val split are applied unchanged: A leads RAS-13B by 5.3 [4.8, 5.9] and 6.1 [5.2, 7.0] gIoU at each system's val-best threshold and by 2.4 [2.0, 2.9] and 1.2 [0.6, 1.8] when its T-acc is matched to RAS-13B on val; the matching does not transfer exactly (A's test T-acc stays 0.4 and 1.2 points lower), and existence AUROC is 0.951 against 0.906 and 0.879 against 0.832. \Cref{tab:objev_threshold} applies the same max-gIoU rule to Objev, whose val thresholds are 0.70 at 4B and 0.68 at 0.8B. At these thresholds Objev-4B loses 0.2 and 1.9 test gIoU against 0.5, and RAS-13B gains 0.2 on testA and loses 4.0 on testB.
In \Cref{tab:grefcoco_test}, RAS-13B is the released General checkpoint, not the one fine-tuned on GRES, and both systems score the Co-DETR candidates released with RAS.
At 0.5 both systems keep the released operating point.
Under Max gIoU each system takes the threshold of the same grid with the highest gIoU on the complete validation split.
Under T-acc, RAS-13B keeps 0.5 and A takes the threshold whose validation T-acc is the closest value not below that of RAS-13B at 0.5.
Existence AUROC uses the maximum candidate score, and A minus RAS-13B is $+0.045$ [$+0.041$, $+0.050$] on testA and $+0.046$ [$+0.038$, $+0.054$] on testB.
\begin{table}[t]
\centering
\caption{gRefCOCO testA and testB with Validation-Selected Thresholds. RAS release and the Co-DETR candidates released with RAS, with every threshold chosen on the complete validation split.}
\vspace{-2mm}
\renewcommand{\arraystretch}{1.1}
\small
\begin{fittab}{0.9\linewidth}{c|c|l|c|ccccc}
\toprule
\hdrow Split & Rule & Selector & $t$ & gIoU & cIoU & N-acc & T-acc & Pos. \\
\dblrule
 & & A & 0.50 & 80.57 & 79.96 & 78.44 & 96.30 & 81.18 \\
 & & RAS-13B & 0.50 & 74.81 & 74.39 & 54.88 & 99.46 & 80.56 \\
 & & A $-$ RAS-13B & & $+5.76$ & $+5.57$ & $+23.56$ & $-3.16$ & $+0.62$ \\
 & \multirow{-4}{*}{\rotatebox{90}{At 0.5}} & \footnotesize 95\% interval & & \footnotesize [$+5.3$, $+6.2$] & \footnotesize [$+5.0$, $+6.1$] & \footnotesize [$+22.2$, $+25.1$] & \footnotesize [$-3.6$, $-2.8$] & \footnotesize [$+0.2$, $+1.0$] \\
\cmidrule{2-9}
 & & A & 0.64 & 80.30 & 79.40 & 82.31 & 94.82 & 79.72 \\
 & & RAS-13B & 0.92 & 75.00 & 73.28 & 74.58 & 93.17 & 75.12 \\
 & & A $-$ RAS-13B & & $+5.30$ & $+6.12$ & $+7.73$ & $+1.65$ & $+4.60$ \\
 & \multirow{-4}{*}{\rotatebox{90}{Max gIoU}} & \footnotesize 95\% interval & & \footnotesize [$+4.8$, $+5.9$] & \footnotesize [$+5.4$, $+6.9$] & \footnotesize [$+6.6$, $+9.0$] & \footnotesize [$+1.0$, $+2.3$] & \footnotesize [$+4.0$, $+5.2$] \\
\cmidrule{2-9}
 & & A & 0.11 & 77.25 & 75.93 & 60.83 & 99.11 & 81.99 \\
 & & RAS-13B & 0.50 & 74.81 & 74.39 & 54.88 & 99.46 & 80.56 \\
 & & A $-$ RAS-13B & & $+2.44$ & $+1.54$ & $+5.94$ & $-0.35$ & $+1.43$ \\
\multirow{-12}{*}{\rotatebox{90}{testA}} & \multirow{-4}{*}{\rotatebox{90}{T-acc}} & \footnotesize 95\% interval & & \footnotesize [$+2.0$, $+2.9$] & \footnotesize [$+1.0$, $+2.2$] & \footnotesize [$+4.6$, $+7.4$] & \footnotesize [$-0.5$, $-0.2$] & \footnotesize [$+1.0$, $+1.8$] \\
\midrule
 & & A & 0.50 & 69.99 & 68.63 & 74.96 & 85.60 & 68.02 \\
 & & RAS-13B & 0.50 & 66.72 & 64.44 & 54.13 & 96.82 & 71.71 \\
 & & A $-$ RAS-13B & & $+3.28$ & $+4.19$ & $+20.84$ & $-11.22$ & $-3.69$ \\
 & \multirow{-4}{*}{\rotatebox{90}{At 0.5}} & \footnotesize 95\% interval & & \footnotesize [$+2.5$, $+4.1$] & \footnotesize [$+2.9$, $+5.4$] & \footnotesize [$+19.5$, $+22.2$] & \footnotesize [$-12.9$, $-9.5$] & \footnotesize [$-4.7$, $-2.6$] \\
\cmidrule{2-9}
 & & A & 0.64 & 68.73 & 66.93 & 79.42 & 80.59 & 64.48 \\
 & & RAS-13B & 0.92 & 62.67 & 58.62 & 73.74 & 76.63 & 58.28 \\
 & & A $-$ RAS-13B & & $+6.05$ & $+8.31$ & $+5.68$ & $+3.97$ & $+6.20$ \\
 & \multirow{-4}{*}{\rotatebox{90}{Max gIoU}} & \footnotesize 95\% interval & & \footnotesize [$+5.2$, $+7.0$] & \footnotesize [$+6.8$, $+9.8$] & \footnotesize [$+4.3$, $+7.1$] & \footnotesize [$+2.3$, $+5.9$] & \footnotesize [$+4.9$, $+7.5$] \\
\cmidrule{2-9}
 & & A & 0.11 & 67.94 & 64.53 & 56.81 & 95.59 & 72.36 \\
 & & RAS-13B & 0.50 & 66.72 & 64.44 & 54.13 & 96.82 & 71.71 \\
 & & A $-$ RAS-13B & & $+1.22$ & $+0.08$ & $+2.69$ & $-1.23$ & $+0.64$ \\
\multirow{-12}{*}{\rotatebox{90}{testB}} & \multirow{-4}{*}{\rotatebox{90}{T-acc}} & \footnotesize 95\% interval & & \footnotesize [$+0.6$, $+1.8$] & \footnotesize [$-0.9$, $+1.1$] & \footnotesize [$+1.5$, $+3.8$] & \footnotesize [$-1.9$, $-0.6$] & \footnotesize [$-0.1$, $+1.3$] \\
\bottomrule
\end{fittab}
\label{tab:grefcoco_test}
\end{table}

\begin{table}[t]
\centering
\caption{Objev and RAS-13B on gRefCOCO testA and testB. gIoU with the Co-DETR candidates released with RAS, with intervals paired over images.}
\vspace{-2mm}
\renewcommand{\arraystretch}{1.1}
\small
\begin{fittab}{0.6\linewidth}{c|l|c|cc}
\toprule
\hdrow & & & \multicolumn{2}{c}{gIoU} \\
\hdrow \multirow{-2}{*}{Rule} & \multirow{-2}{*}{System} & \multirow{-2}{*}{$t$} & testA & testB \\
\dblrule
 & Objev-9B & 0.50 & 80.3 & 71.5 \\
 & Objev-4B & 0.50 & 80.2 & 71.7 \\
 & Objev-0.8B & 0.50 & 77.2 & 68.5 \\
 & RAS-13B & 0.50 & 74.8 & 66.7 \\
 & 9B $-$ RAS & & $+5.5$ [5.1, 6.0] & $+4.8$ [4.2, 5.5] \\
 & 4B $-$ RAS & & $+5.4$ [4.9, 5.8] & $+5.0$ [4.3, 5.7] \\
\multirow{-7}{*}{\rotatebox{90}{At 0.5}} & 0.8B $-$ RAS & & $+2.4$ [2.0, 2.8] & $+1.8$ [1.1, 2.4] \\
\midrule
 & Objev-9B & 0.70 & 80.4 & 69.9 \\
 & Objev-4B & 0.70 & 80.0 & 69.8 \\
 & Objev-0.8B & 0.68 & 76.9 & 66.4 \\
 & RAS-13B & 0.92 & 75.0 & 62.7 \\
 & 9B $-$ RAS & & $+5.4$ [4.8, 6.0] & $+7.3$ [6.4, 8.2] \\
 & 4B $-$ RAS & & $+5.0$ [4.4, 5.6] & $+7.2$ [6.2, 8.1] \\
\multirow{-7}{*}{\rotatebox{90}{Max gIoU}} & 0.8B $-$ RAS & & $+1.9$ [1.4, 2.5] & $+3.7$ [2.9, 4.6] \\
\bottomrule
\end{fittab}
\label{tab:objev_threshold}
\end{table}

With Co-DETR candidates the max-gIoU thresholds of A are 0.54 and 0.60, close to 0.5, and those of RAS-13B 0.92 in both folds: at 0.5 the released checkpoint is far from its best gIoU (68.86 against 73.85), whereas A is close to its own.
B and E behave like A with Co-DETR candidates and under Max gIoU. At the T-acc of RAS-13B with oracle candidates they are below RAS-13B, by $-0.64$ [$-1.20$, $-0.08$] and $-1.83$ [$-2.34$, $-1.27$] gIoU.
At the T-acc of RAS-13B with oracle candidates, A has no significant gIoU difference ($+0.34$ [$-$0.17, 0.90]), 3.55 lower cIoU [$-$4.5, $-$2.7] and 1.29 lower gIoU on expressions with targets [$-$1.9, $-$0.7], so with perfect candidates and an equal rate of non-empty answers RAS-13B selects instances at least as well.
For the Imajev-4B question-layout models, existence AUROC with Co-DETR candidates is 0.933 for marks [0.928, 0.937] and 0.955 for tokens [0.952, 0.958]; with oracle candidates 0.960 and 0.972.

\noindent\textbf{In-Sample Operating Points.}
\begin{table*}[t]
\centering
\caption{In-Sample Operating Points on gRefCOCO Validation. RAS release, from the stored per-candidate scores of the released RAS-13B General checkpoint and of our selectors. Thresholds other than 0.5 are read off this split.}
\vspace{-2mm}
\renewcommand{\arraystretch}{1.1}
\small
\begin{fittab}{0.9\textwidth}{c|c|l|c|ccccc}
\toprule
\hdrow Cand. & Rule & Selector & $t$ & gIoU & cIoU & N-acc & T-acc & Pos. \\
\dblrule
 & & RAS-13B & 0.5 & 68.86 & 64.46 & 57.19 & 99.39 & 77.07 \\
 & & A, compact, binary & 0.5 & 80.31 & 74.36 & 84.61 & 94.49 & 77.29 \\
 & & B, compact, native & 0.5 & 80.72 & 74.69 & 84.86 & 95.38 & 77.82 \\
 & \multirow{-4}{*}{\rotatebox{90}{Fixed}} & E, branches, binary & 0.5 & 80.51 & 74.27 & 84.50 & 95.19 & 77.71 \\
\cmidrule{2-9}
 & & RAS-13B & 0.1 & 60.58 & 52.83 & 42.97 & 99.94 & 72.97 \\
 & & RAS-13B & 0.3 & 65.90 & 60.24 & 51.48 & 99.86 & 76.05 \\
 & & RAS-13B & 0.7 & 71.65 & 67.43 & 64.40 & 97.79 & 76.74 \\
 & & RAS-13B & 0.9 & 73.80 & 67.70 & 77.33 & 89.96 & 71.32 \\
 & & A & 0.1 & 73.34 & 66.98 & 65.53 & 99.42 & 78.83 \\
 & & A & 0.3 & 78.60 & 73.00 & 78.17 & 97.27 & 78.91 \\
 & & A & 0.7 & 80.28 & 73.95 & 89.29 & 90.18 & 73.95 \\
 & \multirow{-8}{*}{\rotatebox{90}{Sweep}} & A & 0.9 & 76.65 & 67.54 & 94.56 & 78.63 & 64.06 \\
\cmidrule{2-9}
 & & A, same T-acc & 0.106 & 73.59 & 67.27 & 66.02 & 99.39 & 78.92 \\
 & & A $-$ RAS-13B & & $+4.74$ &  & $+8.83$ &  & $+1.86$ \\
 & & \footnotesize 95\% interval & & \footnotesize [$+4.24$, $+5.27$] &  & \footnotesize [$+7.82$, $+9.84$] &  & \footnotesize [$+1.35$, $+2.37$] \\
 & & A, same N-acc & 0.044 & 68.91 & 61.11 & 57.19 & 99.75 & 77.15 \\
 & & A $-$ RAS-13B & & $+0.05$ &  &  & $+0.35$ & $+0.08$ \\
 & \multirow{-6}{*}{\rotatebox{90}{A moved}} & \footnotesize 95\% interval & & \footnotesize [$-0.45$, $+0.57$] &  &  & \footnotesize [$+0.14$, $+0.56$] & \footnotesize [$-0.45$, $+0.59$] \\
\cmidrule{2-9}
 & & RAS-13B, same T-acc & 0.828 & 73.19 & 68.38 & 71.23 & 94.53 & 74.56 \\
 & & RAS-13B $-$ A & & $-7.12$ &  & $-13.38$ &  & $-2.72$ \\
 & & \footnotesize 95\% interval & & \footnotesize [$-7.65$, $-6.54$] &  & \footnotesize [$-14.35$, $-12.30$] &  & \footnotesize [$-3.41$, $-2.01$] \\
 & & RAS-13B, same N-acc & 0.961 & 72.88 & 63.92 & 84.86 & 80.67 & 64.46 \\
 & & RAS-13B $-$ A & & $-7.43$ &  &  & $-13.81$ & $-12.83$ \\
\multirow{-24}{*}{\rotatebox{90}{Co-DETR}} & \multirow{-6}{*}{\rotatebox{90}{RAS-13B moved}} & \footnotesize 95\% interval & & \footnotesize [$-8.04$, $-6.81$] &  &  & \footnotesize [$-15.10$, $-12.67$] & \footnotesize [$-13.81$, $-11.88$] \\
\midrule
 & & RAS-13B & 0.5 & 76.80 & 75.28 & 56.59 & 99.75 & 91.01 \\
 & \multirow{-2}{*}{\rotatebox{90}{Fixed}} & A, compact, binary & 0.5 & 87.47 & 84.79 & 85.70 & 94.18 & 88.71 \\
\cmidrule{2-9}
 & & A, same T-acc & 0.035 & 76.72 & 71.18 & 58.63 & 99.75 & 89.44 \\
 & & A $-$ RAS-13B & & $-0.08$ &  & $+2.04$ &  & $-1.57$ \\
 & & \footnotesize 95\% interval & & \footnotesize [$-0.61$, $+0.48$] &  & \footnotesize [$+1.04$, $+3.15$] &  & \footnotesize [$-2.15$, $-1.02$] \\
 & & A, same N-acc & 0.029 & 75.51 & 69.40 & 56.59 & 99.78 & 88.82 \\
 & & A $-$ RAS-13B & & $-1.29$ &  &  & $+0.03$ & $-2.19$ \\
 & \multirow{-6}{*}{\rotatebox{90}{A moved}} & \footnotesize 95\% interval & & \footnotesize [$-1.82$, $-0.75$] &  &  & \footnotesize [$-0.12$, $+0.17$] & \footnotesize [$-2.79$, $-1.63$] \\
\cmidrule{2-9}
 & & RAS-13B, same T-acc & 0.895 & 81.20 & 78.57 & 73.82 & 94.31 & 86.39 \\
 & & RAS-13B $-$ A & & $-6.27$ &  & $-11.89$ &  & $-2.32$ \\
 & & \footnotesize 95\% interval & & \footnotesize [$-6.87$, $-5.57$] &  & \footnotesize [$-12.89$, $-10.84$] &  & \footnotesize [$-3.21$, $-1.36$] \\
 & & RAS-13B, same N-acc & 0.980 & 79.61 & 72.18 & 86.52 & 81.62 & 74.75 \\
 & & RAS-13B $-$ A & & $-7.86$ &  &  & $-12.56$ & $-13.97$ \\
\multirow{-14}{*}{\rotatebox{90}{Oracle}} & \multirow{-6}{*}{\rotatebox{90}{RAS-13B moved}} & \footnotesize 95\% interval & & \footnotesize [$-8.60$, $-7.11$] &  &  & \footnotesize [$-13.86$, $-11.38$] & \footnotesize [$-15.18$, $-12.74$] \\
\bottomrule
\end{fittab}
\label{tab:grefcoco_threshold}
\end{table*}

\Cref{tab:grefcoco_threshold} sweeps one threshold $t$ over the stored scores on the whole split; at 0.5 this reproduces the stored predictions of all six systems exactly.
The prediction is the set of candidates scoring at least $t$, so one threshold decides both existence and membership.
Moved rows take the threshold whose T-acc or N-acc is the closest value not below that of the reference, and Pos.\ covers the 9,904 expressions with targets.
With the maximum candidate score as the has-target score and Co-DETR candidates, existence AUROC is 0.916 for RAS-13B, 0.961 for A, 0.965 for B, 0.961 for C, 0.960 for D and 0.965 for E, and A minus RAS-13B is $+0.044$ [$+0.040$, $+0.049$].
With oracle candidates it is 0.924 for RAS-13B and 0.963 for A, a difference of $+0.039$ [$+0.035$, $+0.043$].
The intervals of \Cref{tab:grefcoco_test,tab:grefcoco_threshold} also hold their thresholds fixed.
All thresholds of \Cref{tab:grefcoco_threshold} other than 0.5 are chosen on the evaluation split, so no row is a result that could be reported as tuned performance; \Cref{tab:grefcoco_heldout} is the held-out counterpart.
RAS-13B peaks at 73.80 gIoU on the grid of 0.1 to 0.9 (at 0.9) and A at 80.41 (at 0.6).
After adjusting A's threshold to match RAS-13B's T-acc, its gIoU advantage decreases from 11.45 to 4.74 points with Co-DETR candidates and disappears with oracle candidates, where its cIoU is 4.10 lower; moved to the N-acc of RAS-13B it keeps 0.05; RAS-13B moved to the T-acc of A is 7.12 and 6.27 gIoU behind.
T-acc is the rate of non-empty answers on expressions with targets and counts wrong answers, so matching it does not match target recall.
The table has no row for the GRES-fine-tuned RAS (74.64 gIoU, 70.48 cIoU and 69.05 N-acc on val in its paper), because neither that checkpoint nor its scores are available.

\section{Oracle-Candidate Ablations and Training Budget}
\label{sec:supp_budget}
\begin{table}[t]
\centering
\caption{Single-Target Selection with Shared Oracle Candidates. Validation Acc@0.5 of released systems as unmatched references and of matched Imajev-4B fine-tuning with the question layout.}
\vspace{-2mm}
\renewcommand{\arraystretch}{1.1}
\small
\begin{fittab}{0.7\linewidth}{c|l|c|ccc}
\toprule
\hdrow & Method & Size & RefC & RefC+ & RefCg \\
\dblrule
 & TF-Verify, Qwen3-VL~\cite{liu2025tfverify} & 4B & 76.9 & 69.5 & 76.8 \\
 & Imajev, marks, zero-shot~\cite{imajev2026} & 4B & 71.6 & -- & -- \\
 & Groma~\cite{ma2024groma} & 7B & 92.6 & 86.2 & 89.8 \\
 & ChatRex~\cite{jiang2024chatrex} & 7B & 94.6 & 89.6 & 92.7 \\
\multirow{-5}{*}{\rotatebox{90}{Released}} & RAS~\cite{cao2025ras} & 13B & 94.7 & -- & -- \\
\midrule
 & Marks, question, choice & 4B & 93.9 & 90.4 & 92.8 \\
 & Marks, question, Yes-No & 4B & 93.5 & 88.8 & 92.3 \\
 & Text boxes, question, choice & 4B & 97.3 & 94.3 & 96.1 \\
 & Object tokens, question, choice & 4B & 97.2 & 94.4 & 96.0 \\
 & Object tokens, question, Yes-No & 4B & 97.3 & 94.6 & 95.8 \\
\multirow{-6}{*}{\rotatebox{90}{Matched}} & Hybrid, question, choice & 4B & 97.4 & 94.7 & 96.1 \\
\bottomrule
\end{fittab}
\label{tab:main_image}
\end{table}

\begin{table}[t]
\centering
\caption{Ablations with the Yes/No Readout. All rows use oracle candidates and 2,000 updates, with Acc@0.5 on the RefCOCO sets and cIoU and N-acc on gRefCOCO.}
\vspace{-2mm}
\renewcommand{\arraystretch}{1.1}
\small
\begin{fittab}{0.6\linewidth}{l|ccc|cc}
\toprule
\hdrow & \multicolumn{3}{c|}{Acc@0.5} & \multicolumn{2}{c}{gRefCOCO} \\
\hdrow \multirow{-2}{*}{Variant} & RefC & RefC+ & RefCg & cIoU & N-acc \\
\dblrule
Tokens-Q & 97.3 & 94.6 & 95.8 & 81.7 & 78.3 \\
Box pooling & 96.9 & 94.1 & 95.6 & 80.7 & 77.8 \\
No decision pretrain. & 97.1 & 94.5 & 96.1 & 81.3 & 78.2 \\
Two-class head & 97.1 & 94.5 & 95.8 & 82.3 & 78.7 \\
\midrule
Tinted mask marks & 92.8 & 86.7 & 90.4 & 78.3 & 76.5 \\
Outline marks & 93.5 & 88.8 & 92.3 & 79.8 & 79.0 \\
\bottomrule
\end{fittab}
\label{tab:ablation}
\end{table}

\begin{table}[t]
\centering
\caption{Object Tokens Against Marks on Three Further Backbones. Validation Acc@0.5 with oracle candidates and paired image-bootstrap 95\% intervals.}
\vspace{-2mm}
\renewcommand{\arraystretch}{1.1}
\small
\begin{fittab}{0.7\linewidth}{l|l|cc|cc}
\toprule
\hdrow Backbone & Data & Marks & Tokens & Gain & 95\% CI \\
\dblrule
 & RefC & 93.42 & 97.13 & $+3.71$ & $[3.11, 4.35]$ \\
 & RefC+ & 89.11 & 94.46 & $+5.35$ & $[4.62, 6.12]$ \\
\multirow{-3}{*}{Qwen3.5-4B} & RefCg & 92.20 & 96.14 & $+3.94$ & $[3.14, 4.77]$ \\
\midrule
 & RefC & 86.23 & 95.90 & $+9.67$ & $[8.73, 10.66]$ \\
 & RefC+ & 80.38 & 92.05 & $+11.68$ & $[10.65, 12.76]$ \\
\multirow{-3}{*}{d1-3B} & RefCg & 84.87 & 94.85 & $+9.99$ & $[8.80, 11.20]$ \\
\midrule
 & RefC & 89.39 & 95.63 & $+6.25$ & $[5.45, 7.02]$ \\
 & RefC+ & 83.98 & 92.09 & $+8.11$ & $[7.27, 8.96]$ \\
\multirow{-3}{*}{Visual Jev-4B} & RefCg & 88.54 & 94.14 & $+5.60$ & $[4.51, 6.75]$ \\
\bottomrule
\end{fittab}
\label{tab:backbone_transfer_full}
\end{table}

\begin{figure*}[t]
\centering
\includegraphics[width=\textwidth]{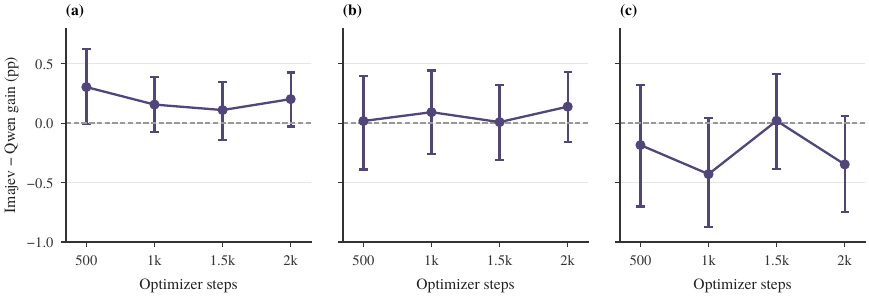}
\vspace{-2mm}
\caption{Decision Pretraining at Matched Checkpoints. Validation Acc@0.5 of Imajev-4B minus the original Qwen3.5-4B with oracle candidates, with paired-image 95\% bootstrap intervals.}
\label{fig:budget_calibration}
\end{figure*}
\Cref{tab:main_image} gives the single-target comparison of the main text with shared oracle candidates.
Its matched rows fine-tune Imajev-4B on the clean training split of each set with oracle candidates for 2,000 updates, with the choice or the yes/no readout. Text boxes and hybrid were trained with the choice readout only, and RAS is the General checkpoint.
With the choice readout, marks, text boxes, object tokens and hybrid reach 94.63, 97.65, 97.74 and 97.70 on RefCOCO testA and 93.90, 96.17, 96.04 and 96.02 on testB; 92.19, 96.49, 96.84 and 96.70 on RefCOCO+ testA and 88.18, 91.14, 90.61 and 91.29 on testB; and 92.96, 96.28, 95.95 and 96.23 on RefCOCOg test.
Object tokens minus text boxes has an interval that includes zero on seven of the eight splits and is $-0.33$ [$-$0.65, $-$0.06] on RefCOCOg test. Hybrid differs from text boxes and from object tokens by at most 0.67 points on every split, so the three are comparable on single-target referring.
On gRefCOCO (\Cref{tab:grefcoco_full}), with Co-DETR candidates object tokens are below text boxes by 0.37 gIoU [$-$0.70, $-$0.03], 1.64 cIoU [$-$2.28, $-$0.95] and 1.56 gIoU on expressions with targets [$-$1.98, $-$1.13], and above them by 1.34 N-acc [0.78, 1.95]; hybrid minus tokens is $+0.46$ gIoU [0.15, 0.75] and $-0.69$ N-acc [$-$1.24, $-$0.16], and hybrid minus text boxes $+0.10$ gIoU [$-$0.20, 0.40].
With oracle candidates tokens minus text boxes is $+0.19$ gIoU [$-$0.09, 0.50] and $+0.64$ cIoU [0.08, 1.27], hybrid minus tokens $+0.14$ gIoU [$-$0.10, 0.37] and hybrid minus text boxes $+0.33$ gIoU [0.07, 0.60].
\Cref{tab:ablation} varies one component of the question-layout model at a time.
No decision pretraining starts from Qwen3.5-4B, and the two-class head replaces the native readout. The gRefCOCO columns are computed on the 14,229-expression export. Marks rows draw labelled outlines or tinted masks on the image.
Showing the masks as tinted marks costs 4.5, 7.9 and 5.4 points on RefCOCO, RefCOCO+ and RefCOCOg, and is slightly below outline marks.
Pooling over boxes instead of masks costs at most 0.5 points and 1.0 cIoU.
Starting from Qwen3.5-4B without decision pretraining changes accuracy by $-0.2$, $-0.1$ and $+0.3$, and a new two-way head by $-0.2$, $-0.1$ and $0.0$.
\Cref{fig:budget_calibration} checks whether decision pretraining helps earlier in training, at matched intermediate checkpoints of the same 2,000-update schedule.
At no sampled checkpoint is the difference significant; at 2,000 updates it is $+0.20$ [$-$0.03, 0.43], $+0.14$ [$-$0.16, 0.43] and $-0.35$ [$-$0.75, 0.06] on RefCOCO, RefCOCO+ and RefCOCOg.
These are intermediate checkpoints of one schedule, so they do not test training on less data.
The only setting in which a decision model is ahead is without any fine-tuning: with marks and oracle candidates, zero-shot Imajev-4B reaches 71.6 on RefCOCO and greedy generation from Qwen3.5-4B reaches 63.1 (\Cref{tab:main_image,tab:native_generation}); the two use different interfaces.
Candidate-weighted Brier scores at 2,000 updates are slightly better for Imajev on RefCOCO and RefCOCO+, class-balanced Brier differences have intervals that include zero on all four sets, and expected calibration error differs by less than 0.0005.

\Cref{tab:backbone_transfer_full} gives the paired intervals for the backbone comparison of the main text.
Each backbone is trained for 2,000 matched updates on the clean train split of each set with the question layout and oracle candidates in training and evaluation. Qwen3.5-4B starts from the original weights without decision pretraining.
On RefCOCO+ testA, testB and RefCOCOg test, object tokens from Qwen3.5-4B reach 96.51, 90.45 and 95.44 against 90.80, 87.58 and 91.91 for marks.

\section{More Candidates}
\label{sec:supp_scaling}
\begin{table}[t]
\centering
\caption{RefCOCO Val with the Co-DETR Candidates Released by RAS. About 30 candidates per image with 98.5\% box recall, and Drop is relative to oracle candidates.}
\vspace{-2mm}
\renewcommand{\arraystretch}{1.1}
\small
\begin{fittab}{0.6\linewidth}{l|cc|cc}
\toprule
\hdrow Method & Acc@0.5 & Drop & gIoU & cIoU \\
\dblrule
ChatRex-7B & 90.3 & $-4.3$ & 81.0 & 78.5 \\
RAS-13B & -- & -- & 81.5 & 79.3 \\
\midrule
Marks-Q, Yes/No & 77.5 & $-16.0$ & 70.4 & 68.3 \\
Tokens-Q, Yes/No & 92.7 & $-4.6$ & 83.5 & 81.8 \\
\bottomrule
\end{fittab}
\label{tab:detector}
\end{table}

\begin{figure}[t]
\centering
\includegraphics[width=0.6\linewidth]{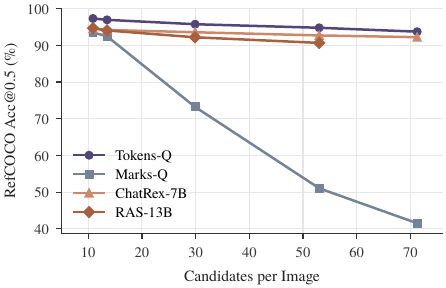}
\caption{RefCOCO Accuracy with Added Distractors. SAM2 masks are added to the oracle candidates, and accuracy is validation Acc@0.5.}
\label{fig:scaling}
\end{figure}
\Cref{tab:detector} gives the RefCOCO val results with Co-DETR candidates and \Cref{fig:scaling} the distractor study, where at a mean of 71.3 candidates Tokens-Q keeps 93.7 and Marks-Q falls to 41.5.
The image-only token model reaches 92.7 Acc@0.5 and 81.8 cIoU, RAS-13B 79.3 cIoU and ChatRex-7B 90.3 and 78.5.
The matched Qwen3.5-4B selectors A and E reach 93.16 and 93.45 Acc@0.5 on the same candidates (\Cref{tab:selector_scaling}).
In \Cref{tab:detector}, gIoU and cIoU are mask statistics of the selected mask against the target mask, and RAS-13B is scored with its official script, which does not report Acc@0.5.
The rows below the rule are question-layout models.

\section{SAM2+targets Candidates}
\label{sec:supp_sam2gt}
\begin{table*}[t]
\centering
\caption{SAM2+targets Candidates. Every system receives the same files, the SAM2 masks that overlap no target plus the target masks, 33 to 39 per image and 29 to 30 tracks per video, at threshold 0.5. Recall is the share of targets offered, and ReasonSeg is scored at the original resolution as in \Cref{tab:reasonseg}. Selector A is trained for gRefCOCO only, and the video selectors are not run on these files.}
\vspace{-2mm}
\renewcommand{\arraystretch}{1.1}
\small
\begin{fittab}{0.92\textwidth}{l|cc|cccc|c|cc}
\toprule
\hdrow & \multicolumn{2}{c|}{RefCOCO Acc} & \multicolumn{2}{c}{gRefCOCO gIoU} & \multicolumn{2}{c|}{gRefCOCO N-acc} & ReasonSeg & MeViS & Ref-DAVIS17 \\
\hdrow \multirow{-2}{*}{Selector} & testA & testB & testA & testB & testA & testB & test gIoU & valid J\&F & valid J\&F \\
\dblrule
Recall & 100 & 100 & 99.3 & 99.5 & -- & -- & 99.6 & 98.9 & 100 \\
\midrule
RAS-13B & 94.0 & 89.4 & 81.6 & 72.5 & 52.9 & 52.0 & 58.3 & -- & -- \\
Selector A & -- & -- & 88.5 & 76.9 & 78.1 & 74.4 & -- & -- & -- \\
Objev-0.8B & 94.4 & 91.3 & 84.8 & 76.4 & 64.0 & 61.9 & 69.6 & 51.0 & 78.5 \\
Objev-4B & 96.5 & 94.6 & 88.5 & 80.1 & 70.6 & 65.2 & 81.6 & 63.8 & 85.6 \\
Objev-9B & 96.7 & 94.2 & 88.7 & 79.7 & 70.9 & 63.2 & 84.2 & 66.2 & 85.1 \\
\bottomrule
\end{fittab}
\label{tab:sam2gt}
\end{table*}

For an image, SAM2+targets takes the SAM~2.1 automatic masks, drops every mask whose mask IoU with any target of the split's expressions on that image is at least 0.5, adds the target masks with their mask bounds as boxes, and shuffles the list in a fixed order.
For a video it drops every predicted SAM2.1 track with J of at least 0.5 against an annotated track that an expression of the video refers to, adds the annotated tracks, and encodes each track by its box in the last of the eight sampled frames where it has a mask; 685 of the 3,979 MeViS valid tracks are dropped.
Recall is below 100 only where a target is not offered. Crowd regions are not added, and 0.7 and 0.5\% of the gRefCOCO testA and testB targets are crowd regions that no remaining SAM2 mask covers. Two ReasonSeg test targets have empty masks, one ReasonSeg test image is annotated in its EXIF-rotated frame so that its target mask does not fit the image, and 8 of the 745 MeViS target tracks have no mask in any sampled frame.
Compared with SAM2 candidates the setting changes three things at once: every target is offered, target masks have annotation quality, and the SAM2 masks that overlap a target are removed. Two controls separate them, with every system on the same files at threshold 0.5. \emph{Keep-all} adds the target masks without removing any SAM2 mask, so overlapping distractors remain. Plain \emph{SAM2} masks offer no target mask and cover 66.6 and 67.6\% of the gRefCOCO testA and testB targets.
With keep-all candidates Objev-4B leads RAS-13B by 5.1 [4.6, 5.6] and 5.0 [4.2, 5.8] gIoU on gRefCOCO testA and testB, 2.4 [1.7, 3.2] and 4.2 [3.1, 5.3] accuracy on RefCOCO and 20.3 [17.1, 23.4] gIoU on ReasonSeg test, and is $-1.5$ [$-1.9$, $-1.1$] and $+0.8$ [$-0.2$, 1.8] against selector A. Removing the overlapping masks thus adds about 2 points to the lead over RAS-13B.
With plain SAM2 masks Objev-4B reaches 74.4 and 65.0 gIoU, 6.8 [6.3, 7.3] and 6.6 [6.0, 7.2] above RAS-13B and 1.2 [0.7, 1.8] and 2.6 [1.8, 3.4] above selector A, and Objev-0.8B is 3.5 and 3.5 above RAS-13B. The leads with Co-DETR candidates therefore hold without detector masks in the COCO annotation style and without target masks.
Objev-4B leads RAS-13B at 0.5 by 6.9 [6.4, 7.4] and 7.7 [6.9, 8.4] gIoU on gRefCOCO testA and testB and by 2.6 [1.9, 3.2] and 5.2 [4.1, 6.2] accuracy on RefCOCO. On testA it differs from selector A by 0.0 [$-0.4$, 0.5] gIoU and on testB it is 3.2 [2.3, 4.2] above it, although selector A is trained on gRefCOCO with SAM2 candidates.
Against SAM2 candidates, Objev-4B rises from 83.5 and 73.9 to 96.5 and 94.6 on RefCOCO, from 62.6 to 81.6 gIoU on ReasonSeg and from 48.2 to 63.8 J\&F on MeViS.

\section{Independent Branches}
\label{sec:branches}
\begin{figure*}[t]
\centering
\includegraphics[width=\textwidth]{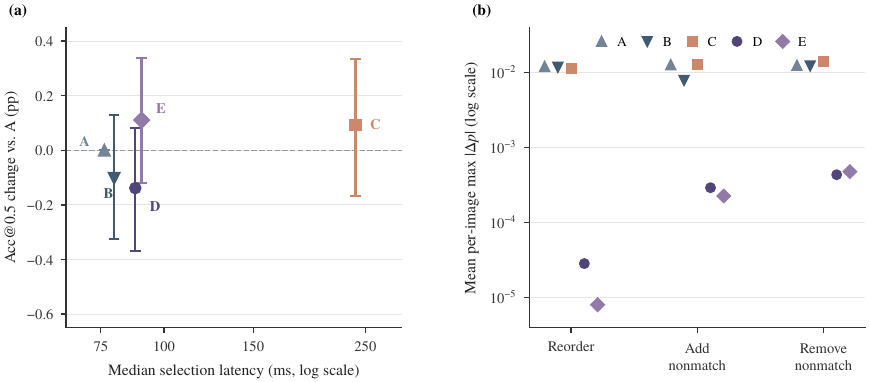}
\vspace{-2mm}
\caption{Five Matched Qwen3.5-4B Selectors. (a) RefCOCO accuracy difference from A with paired-image 95\% intervals against median latency. (b) Largest probability change of a shared candidate when candidates are reordered, added or removed.}
\label{fig:selector_controls}
\end{figure*}
\begin{table}[t]
\centering
\caption{Matched Layouts and Heads. Selectors from the original Qwen3.5-4B initialization, trained and evaluated with SAM2 candidates.}
\vspace{-2mm}
\renewcommand{\arraystretch}{1.1}
\small
\begin{fittab}{0.75\linewidth}{c|l|l|c|cc|c|c}
\toprule
\hdrow & & & RefC & \multicolumn{2}{c|}{gRefCOCO} & RS & \\
\hdrow \multirow{-2}{*}{Selector} & \multirow{-2}{*}{Layout} & \multirow{-2}{*}{Head} & Acc & gIoU & N-acc & gIoU & \multirow{-2}{*}{ms} \\
\dblrule
A & Compact & Binary & 80.00 & 73.26 & 86.42 & 59.24 & 76.2 \\
B & Compact & Native & 79.90 & 73.65 & 86.64 & 58.92 & 79.7 \\
C & Question & Native & 80.09 & 72.49 & 83.18 & 60.12 & 239.0 \\
D & Branches & Native & 79.86 & 73.02 & 85.79 & 58.45 & 87.7 \\
E & Branches & Binary & 80.11 & 73.57 & 86.91 & 58.64 & 90.3 \\
\bottomrule
\end{fittab}
\label{tab:selector_controls}
\end{table}

\Cref{tab:selector_controls} compares the five selectors; in this layout study A matches the others in accuracy at the lowest latency.
RefC is RefCOCO val Acc@0.5 at 81.2\% candidate recall, gRefCOCO is the RAS-release validation split at 80.0\% recall, and RS is ReasonSeg test gIoU after 300 updates.
Native heads use the yes and no rows of a newly initialized 256-code readout, not a pretrained head.
The ms column is the median selection latency on an H100 over 20 images with 41 candidates on average, without candidate generation.
C pools masks on the CPU and the others on the GPU, so this column confounds layout and implementation; it follows an earlier protocol.

The branch layout places the visual tokens, the expression and the generic Boolean question in a shared prefix of length $L$.
Each candidate contributes only its object token after the prefix, at the same text position, and attends to the prefix and to itself.
In exact arithmetic its score is $f_\theta(V,e,o_i)$ and does not depend on the other candidates.
The Qwen3.5 backbone alternates full attention with gated delta layers.
Full-attention layers share the prefix keys and values and mask attention between candidates; gated delta layers process the prefix once and advance each candidate by one step from the same recurrent state.
Our implementation builds a dense $(L+N)\times(L+N)$ attention mask, so it keeps a term quadratic in $N$.

\noindent\textbf{Accuracy.}
On RefCOCO every difference from A is within $\pm0.14$ points and every interval includes zero (\Cref{fig:selector_controls,tab:selector_controls}), at median latencies of 76.2, 79.7, 239.0, 87.7 and 90.3\,ms for A--E on 20 images with their real SAM2 candidates.
On the complete gRefCOCO split with Co-DETR candidates C and D reach 79.32 and 80.08 gIoU, and B and E 80.72 and 80.51 gIoU, 74.69 and 74.27 cIoU, 84.86 and 84.50 N-acc, 95.38 and 95.19 T-acc, and 77.82 and 77.71 gIoU on expressions with targets.
After ReasonSeg adaptation D and E are 0.79 and 0.60 gIoU below A, with intervals [$-$2.15, 0.62] and [$-$1.90, 0.74], and 1.68 and 1.48 below C, with intervals that exclude zero.
Before adaptation, test gIoU is 26.66, 30.28, 26.54, 24.63 and 26.22 for A--E.
Branching does not consistently improve accuracy.

\noindent\textbf{Stability.}
On 128 RefCOCO validation images we reorder the candidates, add non-matching candidates, or remove non-matching candidates, and record the largest absolute probability change among candidates present before and after.
The image means are 0.0120, 0.0127 and 0.0124 for A and 0.0114, 0.0130 and 0.0139 for C.
For D they are 0.00003, 0.0003 and 0.0004, and for E 0.00001, 0.0002 and 0.0005; paired intervals against A and C are below zero.
Execution in BF16 is not exactly invariant: D changes by up to 0.009 and one of its decisions crosses the threshold after distractors are added; E changes by up to 0.007 with no crossing.

\section{Efficiency}
\label{sec:exp_speed}
\begin{figure*}[t]
\centering
\includegraphics[width=\textwidth]{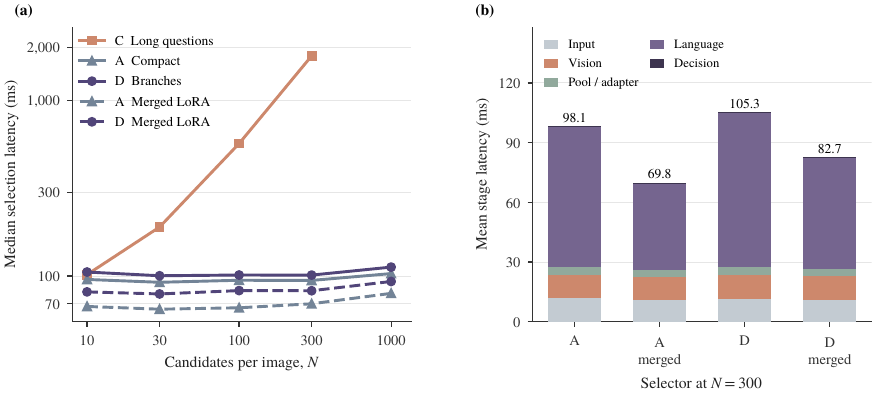}
\vspace{-2mm}
\caption{Selection Latency of Three Qwen3.5-4B Layouts. (a) Median latency against the number of candidates, obtained by repeating SAM2 masks. (b) Mean stage costs at 300 candidates.}
\label{fig:latency}
\end{figure*}
\begin{table*}[t]
\centering
\caption{Matched Selection Latency. Median ms per query on one H100 for 500 gRefCOCO val images, batch 1, all systems in one job. Objev computes its box-coverage weights on the CPU within Prep, so its Region is empty.}
\vspace{-2mm}
\renewcommand{\arraystretch}{1.1}
\small
\begin{fittab}{0.85\textwidth}{c|l|cccccc|cc|c}
\toprule
\hdrow & & \multicolumn{6}{c|}{Stage} & \multicolumn{2}{c|}{Total} & \\
\hdrow \multirow{-2}{*}{Candidates} & \multirow{-2}{*}{System} & Prep & Region & Vision & LM & Read & GPU & median & p90 & \multirow{-2}{*}{Tokens} \\
\dblrule
 & A, compact & 10.1 & 1.1 & 11.7 & 39.4 & 0.1 & 52.4 & 62.8 & 66.1 & 455 \\
 & C, questions & 19.7 & 1.1 & 11.3 & 75.5 & 0.2 & 88.0 & 108.3 & 305.3 & 3939 \\
 & Objev-0.8B & 16.9 & -- & 6.0 & 37.4 & 0.2 & 43.8 & 60.5 & 146.2 & 4549 \\
 & Objev-4B & 16.9 & -- & 10.9 & 87.9 & 0.2 & 99.4 & 114.8 & 340.4 & 4549 \\
\multirow{-5}{*}{\rotatebox{90}{Co-DETR}} & RAS-13B & 68.2 & 65.4 & 48.5 & 72.5 & -- & 121.1 & 254.8 & 504.2 & 701 \\
\midrule
 & A, compact & 10.2 & 1.2 & 12.0 & 40.2 & 0.1 & 53.4 & 63.8 & 66.5 & 460 \\
 & C, questions & 25.3 & 1.1 & 10.8 & 115.5 & 0.2 & 127.7 & 152.9 & 267.6 & 4454 \\
 & Objev-0.8B & 21.0 & -- & 6.0 & 48.0 & 0.2 & 54.0 & 75.2 & 128.3 & 5168 \\
 & Objev-4B & 23.1 & -- & 10.6 & 133.0 & 0.2 & 143.7 & 167.6 & 306.1 & 5168 \\
\multirow{-5}{*}{\rotatebox{90}{SAM2}} & RAS-13B & 69.9 & 118.3 & 48.6 & 75.2 & -- & 123.9 & 313.5 & 458.7 & 710 \\
\bottomrule
\end{fittab}
\label{tab:latency_suite}
\end{table*}

\begin{table}[t]
\centering
\caption{Selection Latency against the Number of Candidates $N$. The first $N$ Co-DETR and then SAM2 masks of 100 gRefCOCO val images in the matched job, with generation excluded.}
\vspace{-2mm}
\renewcommand{\arraystretch}{1.1}
\small
\begin{fittab}{0.75\linewidth}{c|l|ccccc}
\toprule
\hdrow & $N$ & 5 & 10 & 20 & 40 & 80 \\
\dblrule
 & A, compact & 63.4 & 63.4 & 63.4 & 62.4 & 64.7 \\
 & C, questions & 58.6 & 70.5 & 107.0 & 180.5 & 337.2 \\
 & Objev-0.8B & 47.1 & 48.4 & 58.4 & 91.0 & 162.0 \\
 & Objev-4B & 61.5 & 75.1 & 116.8 & 201.9 & 384.6 \\
\multirow{-5}{*}{\rotatebox{90}{Median ms}} & RAS-13B & 208.0 & 221.7 & 299.9 & 351.1 & 536.5 \\
\midrule
 & A, compact & 442 & 447 & 457 & 477 & 517 \\
 & C, questions & 929 & 1534 & 2743 & 5162 & 10004 \\
 & Objev & 1018 & 1713 & 3119 & 5930 & 11548 \\
\multirow{-4}{*}{\rotatebox{90}{Tokens}} & RAS-13B & 653 & 663 & 683 & 723 & 803 \\
\bottomrule
\end{fittab}
\label{tab:latency_scaling}
\end{table}

\begin{table*}[t]
\centering
\caption{Candidate Sources for the Frozen Selector A. Milliseconds per image for one expression on 500 gRefCOCO val images with one H100, batch 1 and half precision, and accuracy on all expressions of these images.}
\vspace{-2mm}
\renewcommand{\arraystretch}{1.1}
\small
\begin{fittab}{0.9\textwidth}{l|cc|cc|cc|ccc}
\toprule
\hdrow & & & \multicolumn{2}{c|}{Total} & & & & & \\
\hdrow \multirow{-2}{*}{Candidates} & \multirow{-2}{*}{Gen} & \multirow{-2}{*}{Sel} & median & p90 & \multirow{-2}{*}{$N$} & \multirow{-2}{*}{Recall} & \multirow{-2}{*}{gIoU} & \multirow{-2}{*}{cIoU} & \multirow{-2}{*}{N-acc} \\
\dblrule
SAM2-B+, 16$^2$ points & 116 & 56 & 172 & 209 & 34.7 & 63.7 & 65.5 & 51.9 & 89.9 \\
SAM2-B+, 32$^2$ points & 402 & 55 & 459 & 613 & 49.9 & 66.4 & 66.1 & 53.4 & 89.4 \\
SAM2-L, 12$^2$ points & 75 & 56 & 131 & 151 & 18.4 & 74.5 & 72.4 & 61.6 & 87.5 \\
SAM2-L, 16$^2$ points & 118 & 56 & 174 & 212 & 23.5 & 77.3 & 72.9 & 61.9 & 87.0 \\
SAM2-L, 16$^2$ points, compiled & 127 & 54 & 181 & 242 & 23.5 & 77.3 & 72.9 & 62.0 & 87.0 \\
SAM2-L, 16$^2$ points, 768 px & 81 & 56 & 137 & 173 & 24.5 & 64.0 & 66.5 & 52.4 & 89.6 \\
SAM2-L, 24$^2$ points & 230 & 58 & 288 & 371 & 31.0 & 80.2 & 73.0 & 63.0 & 86.3 \\
SAM2-L, 24$^2$ points, 768 px & 160 & 55 & 215 & 294 & 32.7 & 66.9 & 67.4 & 54.1 & 89.2 \\
SAM2-L, 32$^2$ points & 388 & 57 & 445 & 596 & 34.7 & 80.4 & 72.9 & 63.0 & 86.1 \\
SAM2-L, 32$^2$ points, 64/batch (original) & 420 & 56 & 477 & 621 & 34.7 & 80.4 & 72.9 & 63.0 & 86.1 \\
SAM2-S, 16$^2$ points & 99 & 55 & 154 & 190 & 24.1 & 55.9 & 63.2 & 46.4 & 90.6 \\
SAM2-S, 32$^2$ points & 346 & 54 & 401 & 552 & 37.8 & 61.2 & 64.2 & 48.5 & 90.3 \\
SAM2-T, 12$^2$ points & 59 & 57 & 116 & 135 & 17.5 & 44.5 & 57.6 & 36.3 & 92.1 \\
SAM2-T, 16$^2$ points & 94 & 55 & 149 & 181 & 23.3 & 47.3 & 58.1 & 37.0 & 91.6 \\
SAM2-T, 16$^2$ points, compiled & 102 & 54 & 157 & 209 & 23.2 & 47.4 & 58.3 & 36.9 & 91.9 \\
SAM2-T, 24$^2$ points & 193 & 57 & 250 & 324 & 32.6 & 50.6 & 59.0 & 39.1 & 91.1 \\
SAM2-T, 24$^2$ points, 768 px & 140 & 56 & 196 & 257 & 38.9 & 42.2 & 55.0 & 31.4 & 93.2 \\
SAM2-T, 32$^2$ points & 332 & 56 & 388 & 519 & 38.0 & 50.6 & 59.2 & 39.5 & 91.2 \\
Sa2VA-4B, end to end & -- & -- & 205 & 211 & -- & -- & 39.5 & 41.2 & 12.4 \\
\midrule
SAM2-T, 16$^2$ points & 94 & 56 & 151 & 182 & 23.3 & 47.3 & 58.1 & 37.0 & 91.6 \\
UPN boxes & 70 & 57 & 128 & 136 & 20.3 & 61.2 & 62.9 & 48.0 & 86.2 \\
UPN + SAM2-L box prompts & 108 & 55 & 163 & 214 & 20.3 & 91.4 & 78.3 & 72.1 & 84.7 \\
UPN + SAM2-T box prompts & 97 & 56 & 153 & 205 & 20.3 & 91.0 & 77.5 & 70.9 & 84.7 \\
Sa2VA-4B, end to end & -- & -- & 204 & 211 & -- & -- & 39.5 & 41.2 & 12.4 \\
\bottomrule
\end{fittab}
\label{tab:latency_e2e}
\end{table*}

\begin{table}[t]
\centering
\caption{End to End with Candidate Generation. Milliseconds per image on one H100 with batch 1, and accuracy on the complete validation splits. Each block is one timing job, and the second uses UPN + SAM2-L candidates for every selector. The RefCOCO columns of the A rows use selector A trained on RefCOCO (\Cref{tab:selector_controls}), and its gRefCOCO columns selector A trained on gRefCOCO.}
\vspace{-2mm}
\renewcommand{\arraystretch}{1.1}
\small
\begin{fittab}{0.8\linewidth}{l|cc|ccc|cc}
\toprule
\hdrow & & & \multicolumn{3}{c|}{gRefCOCO} & \multicolumn{2}{c}{RefCOCO} \\
\hdrow \multirow{-2}{*}{System} & \multirow{-2}{*}{ms} & \multirow{-2}{*}{10\,q} & gIoU & N-acc & Rec. & Acc & Rec. \\
\dblrule
A, SAM2-L, $32^2$ pts & 477 / 621 & 878 & 73.3 & 86.4 & 80.0 & 80.0 & 81.2 \\
A, UPN + SAM2-L & 163 / 214 & 558 & 78.6 & 85.0 & 91.1 & 91.6 & 92.9 \\
Sa2VA-4B & 204 / 211 & 2037 & -- & -- & -- & 93.1 & -- \\
\midrule
A & 179 / 216 & -- & 78.6 & 85.0 & 91.1 & 91.6 & 92.9 \\
Objev-0.8B & 177 / 255 & -- & 71.6 & 67.4 & 91.1 & 89.5 & 92.9 \\
Objev-4B & 216 / 390 & -- & 75.5 & 72.6 & 91.1 & 91.8 & 92.9 \\
\bottomrule
\end{fittab}
\label{tab:speed}
\end{table}

\noindent\textbf{Inference Runtime.}
The question layout spends 141 tokens on a gRefCOCO candidate, 37 on its option line and 104 on its question turn, of which only the option number changes between candidates.
Its language model is also bound by kernel launches: on Qwen3.5-4B, 512 and 1,352 tokens take about the same 40\,ms, and matrix products are 13 of the 37\,ms of GPU time.
A fast runtime keeps the computation and removes this overhead. It decodes and patches the image on the GPU, fuses the norm and gating arithmetic, runs the short convolution of the linear-attention layers as a Triton kernel and replays the vision encoder and the language model as CUDA graphs, one per grid shape and padded length.
On the same checkpoints it lowers the median from 130.3 to 94.4\,ms for Objev-4B and from 82.3 to 42.0\,ms for Objev-0.8B (\Cref{tab:latency_runtime}), and decisions change by 0.001 in mean $P(\text{yes})$.
The \emph{dense} layout writes the instruction once, each option as its number, object token and box, and after the list each object token once more followed by the decision mark, 24 tokens per candidate.
With the fast runtime it takes 27.9\,ms at 4B and 13.2\,ms at 0.8B; it is timed as an architecture, and its checkpoints are trained by continuing the stage-one models for 2,000 updates, as for Objev.

\noindent\textbf{End to End with Candidate Generation.}
Candidate generation dominates the complete system: SAM2-L automatic masks take about 420\,ms of the 477 (\Cref{tab:speed}).
With UPN~\cite{jiang2024chatrex} boxes as SAM2-L box prompts, generation takes 108\,ms for about 20 candidates per image and target recall on gRefCOCO rises from 80.0 to 91.1\%; the frozen selector then reaches 78.6 gIoU against 73.3 with its training pool.
End to end this is a median 163\,ms per image against 204\,ms for Sa2VA-4B in the same job.
On RefCOCO val it reaches 91.6 Acc@0.5 against 93.1 for Sa2VA-4B, so it is faster and 1.5 points less accurate on single-target referring.
In \Cref{tab:speed}, ms is the median / p90 per image for one expression and 10\,q the time per image for ten expressions.
gRefCOCO is the RAS release, Rec.\ is the share of targets covered by a candidate at mask IoU 0.5 (RefCOCO Acc@0.5 is box-based and can exceed it), and the frozen selector A is trained on SAM2-L $32^2$ masks and not retrained.
The timings come from two jobs on 500 gRefCOCO val images, each with its own Sa2VA-4B measurement (204 and 205\,ms), and \Cref{tab:latency_e2e} lists all candidate sources we timed.
A third job times Objev with the UPN + SAM2-L candidates and repeats selector A, which takes 179\,ms there. Objev-4B takes a median 216\,ms and Objev-0.8B 177\,ms, of which image decoding takes 4\,ms, generation 109\,ms, preprocessing 16 and 15\,ms and selection 87 and 49\,ms, and generation and selection together peak at 13.6 and 6.0\,GiB of GPU memory. The p90 of Objev-4B is 390\,ms, as its question layout grows with the number of candidates (\Cref{tab:latency_scaling}). With these candidates on the complete gRefCOCO val, Objev-4B reaches 75.5 gIoU and 72.6 N-acc against 78.6 and 85.0 for selector A.

\begin{table}[t]
\centering
\caption{Inference Runtime. Median ms per query on one H100, batch 1, for the first 200 gRefCOCO val expressions after 20 warm-up rows with the Co-DETR candidates of \Cref{tab:latency_suite}. Reference is the evaluation code, and fast adds GPU preparation, fused norms, the Triton short convolution and CUDA graphs. Tok.\ is the median input length.}
\vspace{-2mm}
\renewcommand{\arraystretch}{1.1}
\small
\begin{fittab}{\linewidth}{l|l|c|cccc|c}
\toprule
\hdrow Model & Layout, runtime & Tok. & Prep & Vision & LM & Other & Median / p90 \\
\dblrule
 & Question, reference & 3307 & 21.7 & 12.7 & 93.1 & 2.2 & 130.3 / 384.0 \\
 & Question, fast & 3307 & 18.1 & 5.8 & 68.3 & 2.5 & 94.4 / 393.3 \\
\multirow{-3}{*}{Objev-4B} & Dense, fast & 803 & 3.7 & 5.7 & 16.7 & 1.7 & 27.9 / 59.5 \\
\midrule
 & Question, reference & 3307 & 21.1 & 8.0 & 48.2 & 2.3 & 82.3 / 167.5 \\
 & Question, fast & 3307 & 17.0 & 2.6 & 20.7 & 2.3 & 42.0 / 145.2 \\
\multirow{-3}{*}{Objev-0.8B} & Dense, fast & 803 & 3.5 & 2.6 & 5.7 & 1.4 & 13.2 / 23.5 \\
\bottomrule
\end{fittab}
\label{tab:latency_runtime}
\end{table}

\begin{table*}[t]
\centering
\caption{Operator-Level Switches. One switch at a time on one H100 with batch 1 and BF16, in median ms of input preparation plus model.}
\vspace{-2mm}
\renewcommand{\arraystretch}{1.1}
\small
\begin{fittab}{\textwidth}{l|cc|cc|cc|c}
\toprule
\hdrow & \multicolumn{2}{c|}{Selector A, image} & \multicolumn{2}{c|}{Decision, image} & \multicolumn{2}{c|}{Decision, video} & \\
\hdrow \multirow{-2}{*}{Switch} & ms & $\times$ & ms & $\times$ & ms & $\times$ & \multirow{-2}{*}{$\Delta p$} \\
\dblrule
Reference: merged LoRA, SDPA attention & 74.3 & 0.97 & 86.7 & 0.99 & 295.7 & 1.00 & 0 \\
\midrule
LoRA not merged & 96.9 & 0.74 & 106.5 & 0.81 & 330.9 & 0.90 & 6.6e-2 (4) \\
causal\_conv1d CUDA kernel & 71.8 & 1.00 & 79.1 & 1.09 & 280.3 & 1.06 & 4.4e-2 (4) \\
Eager attention & 76.0 & 0.95 & 93.4 & 0.92 & 343.6 & 0.86 & 1.2e-1 (6) \\
Batched vision attention over frames & 74.5 & 0.97 & 85.0 & 1.01 & 291.8 & 1.02 & 0 \\
channels\_last vision encoder & 72.2 & 1.00 & 86.3 & 1.00 & 298.3 & 0.99 & 0 \\
Image processor on GPU & 69.9 & 1.03 & 83.7 & 1.03 & 277.6 & 1.07 & 1.1e-1 (9) \\
Normalization on GPU & 69.9 & 1.03 & 83.9 & 1.03 & 281.6 & 1.05 & 0 \\
Pooling weights on GPU & -- & -- & 85.2 & 1.01 & 300.4 & 0.99 & 2.3e-2 \\
\midrule
torch.compile, vision encoder & 76.4 & 0.94 & 89.5 & 0.96 & 293.2 & 1.01 & 1.4e-1 (7) \\
torch.compile, language model (dynamic) & \multicolumn{2}{c|}{$>$30 min} & \multicolumn{2}{c|}{$>$30 min} & \multicolumn{2}{c|}{$>$30 min} & -- \\
torch.compile, both (dynamic LM) & \multicolumn{2}{c|}{$>$30 min} & \multicolumn{2}{c|}{$>$30 min} & \multicolumn{2}{c|}{$>$30 min} & -- \\
\midrule
Stack: kernel + batched vision + GPU norm. + GPU weights & 68.9 & 1.04 & 80.4 & 1.07 & 268.9 & 1.10 & 4.4e-2 (3) \\
Stack with GPU image processor & 69.7 & 1.03 & 80.2 & 1.07 & 261.1 & 1.14 & 1.3e-1 (9) \\
Stack + torch.compile, both & \multicolumn{2}{c|}{$>$30 min} & \multicolumn{2}{c|}{$>$30 min} & \multicolumn{2}{c|}{$>$30 min} & -- \\
Reference, repeated at the end of the job & 71.7 & 1.00 & 85.7 & 1.00 & 297.4 & 1.00 & 0 \\
\bottomrule
\end{fittab}
\label{tab:latency_kernels}
\end{table*}

\begin{table*}[t]
\centering
\caption{Cost of the Object Representation in the Question Layout. Imajev-4B on one H100 with batch 1, BF16 and merged LoRA, in median ms of input preparation plus model where no other unit applies.}
\vspace{-2mm}
\renewcommand{\arraystretch}{1.1}
\small
\begin{fittab}{\textwidth}{l|ccc|ccccc|c|cc|ccc|c}
\toprule
\hdrow & \multicolumn{9}{c|}{Image} & \multicolumn{6}{c}{Video} \\
\hdrow \multirow{-2}{*}{Representation} & Tok/obj & Len$_{5}$ & Len$_{80}$ & $N$=5 & $N$=10 & $N$=20 & $N$=40 & $N$=80 & p90$_{80}$ & Tok/obj & Len & 2--4 & 5--8 & 9--12 & p90 \\
\dblrule
Marks & 121.0 & 929 & 10006 & 141 & 148 & 185 & 259 & 413 & 444 & 117.0 & 3023 & 269 & 277 & 287 & 293 \\
Text boxes & 141.5 & 1062 & 11674 & 76 & 85 & 126 & 213 & 396 & 410 & 132.9 & 3020 & 266 & 270 & 280 & 286 \\
Object tokens & 121.0 & 929 & 10004 & 72 & 80 & 122 & 226 & 410 & 438 & 112.0 & 2822 & 259 & 267 & 274 & 281 \\
Hybrid & 141.5 & 1062 & 11674 & 78 & 89 & 135 & 245 & 492 & 523 & 137.9 & 3061 & 266 & 271 & 281 & 288 \\
\bottomrule
\end{fittab}
\label{tab:repr_cost}
\end{table*}

\noindent\textbf{Matched Latency.}
\Cref{tab:latency_suite} is the latency reference of the main text and \Cref{tab:latency_scaling} its scaling study: all systems run in one job on one H100 with merged LoRA, synchronized stage timers and the same images and candidates.
With the Co-DETR candidates, 30.2 per image on average, A takes 62.8\,ms, C 108.3\,ms, Objev-0.8B 60.5\,ms, Objev-4B 114.8\,ms and RAS-13B 254.8\,ms.
Objev computes the box-coverage weights of its object tokens on the CPU during preprocessing, so its Region column is empty and its GPU column sums Vision and LM, as for RAS-13B. For A and C it also includes Region.
The GPU stages take 52.4\,ms for A, 99.4\,ms for Objev-4B and 121.1\,ms for RAS-13B, whose Region stage of 65.4\,ms includes mask processing on the CPU and is left out.
With the 34.7 SAM2 candidates per image, A takes 63.8\,ms, Objev-0.8B 75.2\,ms, C 152.9\,ms, Objev-4B 167.6\,ms and RAS-13B 313.5\,ms.
From 5 to 80 candidates Objev-4B grows from 61.5 to 384.6\,ms and Objev-0.8B from 47.1 to 162.0\,ms, or 4.6 and 1.8\,ms per added candidate above 40, while A stays between 62.4 and 64.7\,ms.
In an earlier job with the same protocol, reusing the vision-encoder output and the object features of A for ten questions on each of 50 images lowers the mean time per image from 663 to 532\,ms with a largest probability difference of 0.
An engine that keeps native precision reproduces all 510,305 decisions of Objev-4B on gRefCOCO val and is 1.1 times as fast.

\noindent\textbf{Candidate Sources.}
\Cref{tab:latency_e2e} replaces the SAM2 automatic masks of the selector's training pool by faster sources, without retraining selector A.
Smaller SAM2 models and sparser point grids cut generation time but lose recall and accuracy: SAM2-T with $16^2$ points takes 149\,ms end to end at 58.1 gIoU.
UPN~\cite{jiang2024chatrex} proposal boxes take 70\,ms but, scored as rectangles, reach only 62.9 gIoU; prompting SAM2-L with them as boxes adds 38\,ms and raises recall on the 500 timed images to 91.4\% and gIoU to 78.3, at 163\,ms median and 214\,ms p90 end to end against 204 and 211\,ms for Sa2VA-4B.
On the complete splits (\Cref{tab:speed}) this source gives 78.6 gIoU, 71.9 cIoU and 85.0 N-acc on gRefCOCO (recall 91.1\%) and 91.6 Acc@0.5, 80.0 gIoU and 76.1 cIoU on RefCOCO val (recall 92.9\%), against 82.4 gIoU, 82.4 cIoU and 93.1 Acc@0.5 for Sa2VA-4B on RefCOCO.
With ten expressions per image, candidates and visual features are computed once, and the time per image is 558\,ms against 2037\,ms for ten Sa2VA-4B forwards.
On the 500 timed images Sa2VA-4B rarely returns an empty mask (N-acc 12.4), so its gRefCOCO gIoU there is 39.5.
UPN is trained on COCO-derived data, which can include the COCO train2014 images of RefCOCO and gRefCOCO, and RAS retrained Co-DETR without their validation and test images.
Compiling SAM2 does not help (181 against 174\,ms for SAM2-L with $16^2$ points), and a 768-pixel input lowers recall by about 13 points for SAM2-L.
In \Cref{tab:latency_e2e}, Gen and Sel are medians and Total is the per-image sum, while accuracy uses all 5{,}698 expressions of the 500 images.
Recall is the share of targets covered by a candidate at mask IoU $\geq$ 0.5.
The two blocks of the table are two jobs, each with its own Sa2VA-4B measurement on the same GPU.

\noindent\textbf{Operator-Level Switches.}
\Cref{tab:latency_kernels} switches one implementation detail at a time against merged LoRA with SDPA attention.
Selector A runs on 100 gRefCOCO val images, and the decision model is the hybrid Objev-Bench model on 100 image and 100 eight-frame video questions.
The $\times$ columns give the speedup over the median of all reference runs of the same job, measured at its start, middle and end.
$\Delta p$ is the largest change of any output probability against the reference, with the number of changed decisions in parentheses.
Unmerged LoRA and eager attention are the only large effects (0.74, 0.81 and 0.90, and 0.95, 0.92 and 0.86 times the speed of the reference for selector A, image and video decision questions); the causal-convolution kernel, GPU preprocessing and batched vision attention change medians by at most 9\%, against a spread of up to 4\% between reference runs of one job.
\texttt{torch.compile} of the vision encoder does not help, and compiling the language model with dynamic shapes does not finish within 30 minutes.
The stack without the GPU image processor changes some probabilities by up to 0.044, and with it up to 0.13. On Objev-Bench dev, the stacked configuration with merged LoRA keeps the exact accuracy of the evaluator's unmerged default, 78.42 against 78.37\% on images and 66.03 against 66.03\% on videos, and lowers the median latency from 89 to 63\,ms per image and from 249 to 185\,ms per video question.

\begin{table}[t]
\centering
\caption{Latency with Several Expressions per Image. Mean ms per expression over 1, 5 or 20 queries on the same image, including the first query.}
\vspace{-2mm}
\renewcommand{\arraystretch}{1.1}
\small
\begin{fittab}{0.55\linewidth}{l|c|ccc}
\toprule
\hdrow & & \multicolumn{3}{c}{Queries} \\
\hdrow \multirow{-2}{*}{Selector} & \multirow{-2}{*}{Vision cache} & 1 & 5 & 20 \\
\dblrule
 & No & 59.91 & 63.07 & 61.30 \\
\multirow{-2}{*}{A, compact} & Yes & 60.96 & 51.03 & 48.60 \\
\midrule
 & No & 73.10 & 73.96 & 73.47 \\
\multirow{-2}{*}{E, branches} & Yes & 73.37 & 63.55 & 60.87 \\
\bottomrule
\end{fittab}
\label{tab:scene_latency}
\end{table}

\noindent\textbf{Representation Cost.}
\Cref{tab:repr_cost} times the four representations of the question layout on 100 gRefCOCO val images and on 150 Objev-Bench video groups.
Image rows use $N$ candidates per image, and video rows use the visual-option questions with eight frames, bucketed by the number of offered objects.
Tok/obj is the number of sequence tokens added per object, Len the mean sequence length, and p90 the 90th percentile latency.
Every candidate adds one Boolean question, so the sequence grows by 121 tokens per object for marks and object tokens and by 141.5 for text boxes and hybrid; at 80 candidates a query takes 413, 396, 410 and 492\,ms for marks, text boxes, tokens and hybrid, and marks spend 118\,ms of it on drawing and preprocessing.
The object token therefore saves nothing in this layout, and hybrid costs about 20\% more than tokens at 80 candidates; on video questions with up to twelve objects the four differ by at most 13\,ms.
The compact readout after the option list (\Cref{tab:objtoken_variants}) removes most of this cost: 766 instead of 1,497 tokens and 76 instead of 87\,ms per image question, at $-1.1$ [$-$2.4, 0.0] exact accuracy, whereas reading the decisions at the option tokens themselves costs 6.8 points with a new head and 7.3 with the native codes.

\noindent\textbf{Other Latency Measurements.}
Besides the 62.8\,ms of \Cref{tab:latency_suite}, selector A appears with three other latencies, measured under different conditions.
76.2\,ms (\Cref{tab:selector_controls}) is the median over 20 images with their real SAM2 candidates, 41 on average, for the final checkpoint with merged LoRA; its mean is 86.0\,ms.
61.3\,ms (\Cref{tab:scene_latency}) is the mean per expression over 15 other images with 20 expressions each, also with merged LoRA, and 59.9\,ms for the first expression of an image.
94.5\,ms (\Cref{fig:latency}) is the median at 300 candidates obtained by repeating masks, for a four-update checkpoint with unmerged LoRA.
None of them includes candidate generation, and none is an end-to-end latency.
Likewise, Sa2VA-4B takes 207\,ms in \Cref{tab:e2e} and 204 and 205\,ms in the candidate-source jobs of \Cref{tab:latency_e2e}.

\noindent\textbf{Scaling with the Number of Candidates.}
\Cref{fig:latency} times layouts A, C and D at 10 to 1000 candidates on 20 RefCOCO images, batch size one, with four H100 GPUs that each process a fixed disjoint subset of the images and candidate generation excluded.
At 300 candidates A takes 94.5\,ms, C 1785.5\,ms and D 101.3\,ms, and at 1000 candidates A takes 103.3\,ms and D 112.4\,ms. With merged LoRA, A and D take 69.6 and 82.5\,ms at 300 candidates, and language-model computation dominates both.
Accuracy is irrelevant for this test, so the checkpoints are trained for four updates only.
Repeating masks controls the count; it does not test capacity for distinct objects.
Both A and D use a median prefix of 395 tokens and one token per candidate, 695 tokens at 300 candidates against 33,251 for C.
C also pools masks on the CPU while A and D pool on the GPU, here and in \Cref{tab:selector_controls}, so the gap between C and the others combines a shorter prompt with faster pooling in these two measurements; \Cref{tab:latency_suite} times C with GPU pooling.
D is slower than A at every count.
C is not run at 1000 candidates.

\noindent\textbf{Real Candidates.}
The latencies in \Cref{tab:selector_controls} use the final 2,000-update checkpoints and unmodified SAM2 candidates, 7 to 59 per image, with three warmup images per GPU.
Median peak memory is 8.74\,GiB, and 9.28\,GiB for C.
The mean latency differences D$-$A and E$-$A are 16.5\,ms [10.1, 28.2] and 12.8\,ms [3.0, 26.2].
C has a long tail: its mean is 1.84\,s and its 90th percentile 8.36\,s.

\noindent\textbf{Several Expressions per Image.}
\Cref{tab:scene_latency} reuses the image-encoder output and the object features for 20 expressions on each of 15 images.
A and E share the 15 images, 20 distinct expressions per image, their actual SAM2 candidates and the merged final checkpoints.
At 20 queries, caching saves 12.7\,ms per expression for A [11.2, 14.4] and 12.6\,ms for E [11.4, 13.8], and E stays 12.3\,ms slower than A.
Caching changed no thresholded decision and no top candidate on the 300 expressions per model.

\section{Model Size}
\label{sec:supp_size}
\begin{table*}[t]
\centering
\caption{Model-Size Controls on Complete RefCOCO Splits. Scores are Acc@0.5, except exact candidate-ID accuracy in the ID column.}
\vspace{-2mm}
\renewcommand{\arraystretch}{1.1}
\small
\begin{fittab}{0.8\textwidth}{l|c|ccc|cc|c}
\toprule
\hdrow & & \multicolumn{3}{c|}{SAM2 candidates} & \multicolumn{2}{c|}{GT val} & RAS val \\
\hdrow \multirow{-2}{*}{Backbone} & \multirow{-2}{*}{Selector} & val & testA & testB & Acc@0.5 & ID & Acc@0.5 \\
\dblrule
 & A & 80.00 & 83.79 & 73.92 & 96.81 & 96.14 & 93.16 \\
\multirow{-2}{*}{Qwen3.5-4B} & E & 80.11 & 83.83 & 74.19 & 96.79 & 96.22 & 93.45 \\
\midrule
 & A & 80.14 & 83.79 & 74.47 & 96.82 & 96.20 & 93.32 \\
\multirow{-2}{*}{Qwen3.5-9B} & E & 80.21 & 83.90 & 74.47 & 96.83 & 96.28 & 93.70 \\
\midrule
 & A & 80.30 & 83.77 & 74.60 & 96.88 & 96.20 & 92.63 \\
\multirow{-2}{*}{Qwen3.8-27B} & E & 79.93 & 83.63 & 74.11 & 96.79 & 96.25 & 93.25 \\
\midrule
\multicolumn{2}{l|}{Box recall at IoU$\geq0.5$} & 83.26 & 86.38 & 77.90 & 100.00 & -- & 98.48 \\
\multicolumn{2}{l|}{Mask recall at IoU$\geq0.5$} & 81.24 & 84.96 & 76.19 & 100.00 & -- & 98.32 \\
\bottomrule
\end{fittab}
\label{tab:selector_scaling}
\end{table*}

\Cref{tab:selector_scaling} repeats selectors A and E from the original Qwen3.5-9B~\cite{qwen35_2026} and Qwen3.8-27B~\cite{qwen38_2026} weights with the same RefCOCO data, SAM2 candidates and 2,000 updates.
A is the compact layout and E the independent branches, both with learned binary heads, and recall is measured over distinct target objects.
The 27B model belongs to a newer Qwen release, so size and model version change together.
Accuracy with SAM2 candidates stays between 79.9 and 80.3 on val for all six models, and between 96.8 and 96.9 with oracle candidates.
No A-against-E difference with oracle candidates is significant.
With SAM2 candidates E is 0.37 points below A at 27B [$-$0.64, $-$0.12]; with Co-DETR candidates E is above A by 0.38 at 9B [0.02, 0.73] and by 0.62 at 27B [0.18, 1.05].
Under this fixed recipe, a larger backbone does not improve selection, and the sign of the branch effect depends on the candidate pool.
The same holds on the complete gRefCOCO validation split, where selector A on Qwen3.5-9B reaches 80.59 gIoU, 74.50 cIoU, 84.77 N-acc, 94.87 T-acc and 77.64 gIoU on expressions with targets with Co-DETR candidates, and 87.80, 84.70, 86.15, 94.39 and 88.96 with oracle candidates; no difference from the 4B selector A has an interval that excludes zero (gIoU $+0.27$ [$-$0.10, 0.66] and $+0.33$ [$-$0.16, 0.78]).
A 9B selector A with hybrid instances reaches 80.45, 75.08, 81.84, 96.55 and 79.47 with Co-DETR candidates and 88.14, 85.82, 84.04, 95.80 and 91.03 with oracle candidates.
Against the 4B selector A its gIoU differs by 0.67 [0.23, 1.14] with oracle candidates and shows no detected difference with Co-DETR candidates, 0.13 [$-0.26$, 0.53]. With oracle candidates it gains 2.32 gIoU on expressions with targets [1.75, 2.95], and against the 9B token selector its N-acc differs by $-2.11$ [$-2.66$, $-1.53$] and $-2.93$ [$-3.48$, $-2.32$], so hybrid here moves the operating point toward non-empty answers.

\section{Generation from Original Qwen Weights}
\label{sec:supp_native}
\begin{table*}[t]
\centering
\caption{Native Greedy Generation from Released Qwen Weights. All models use the same marked candidates without task-specific training. ID is exact candidate-ID accuracy under GT candidates and Format the share of well-formed gRefCOCO answers.}
\vspace{-2mm}
\renewcommand{\arraystretch}{1.1}
\small
\begin{fittab}{0.8\textwidth}{l|l|cc|cccc}
\toprule
\hdrow & & \multicolumn{2}{c|}{RefCOCO} & \multicolumn{4}{c}{Full gRefCOCO} \\
\hdrow \multirow{-2}{*}{Candidates} & \multirow{-2}{*}{Backbone} & Acc@0.5 & ID & gIoU & cIoU & N-acc & Format \\
\dblrule
 & Qwen3.5-4B & 63.11 & 61.60 & 45.45 & 43.96 & 27.78 & 98.56 \\
 & Qwen3.5-9B & 69.05 & 67.49 & 52.47 & 49.01 & 39.82 & 99.09 \\
\multirow{-3}{*}{GT} & Qwen3.8-27B & 68.44 & 66.89 & 65.61 & 52.35 & 73.97 & 99.38 \\
\midrule
 & Qwen3.5-4B & 21.23 & -- & 25.46 & 18.06 & 30.49 & 88.87 \\
 & Qwen3.5-9B & 25.62 & -- & 33.37 & 21.12 & 46.25 & 97.64 \\
\multirow{-3}{*}{SAM2} & Qwen3.8-27B & 23.53 & -- & 45.98 & 14.51 & 88.96 & 99.25 \\
\midrule
 & Qwen3.5-4B & 45.16 & -- & 35.81 & 32.46 & 29.04 & 91.78 \\
 & Qwen3.5-9B & 50.96 & -- & 43.82 & 37.63 & 43.64 & 97.74 \\
\multirow{-3}{*}{RAS Co-DETR} & Qwen3.8-27B & 49.69 & -- & 56.10 & 36.81 & 82.06 & 99.32 \\
\midrule
\multicolumn{2}{l|}{GT recall (box / mask)} & \multicolumn{2}{c|}{100.00 / 100.00} & \multicolumn{4}{c}{99.98 / 99.98} \\
\multicolumn{2}{l|}{SAM2 recall (box / mask)} & \multicolumn{2}{c|}{83.26 / 81.24} & \multicolumn{4}{c}{81.84 / 80.00} \\
\multicolumn{2}{l|}{RAS recall (box / mask)} & \multicolumn{2}{c|}{98.48 / 98.32} & \multicolumn{4}{c}{98.36 / 98.28} \\
\bottomrule
\end{fittab}
\label{tab:native_generation}
\end{table*}

\Cref{tab:native_generation} evaluates the original 4B, 9B and 27B Qwen releases by greedy generation over marked candidates, with the same candidates and order as the trained selectors, thinking disabled and a 64-token answer limit.
RefCOCO validation has 10,834 expressions and the full RAS-release gRefCOCO validation split has 16,870. A well-formed answer contains only valid unique labels or \texttt{none}.
The parser collects valid candidate letters from the answer and keeps the first for RefCOCO.
On the complete gRefCOCO split, 27B exceeds 4B by about 20 gIoU with all three pools, mostly through better rejection: with SAM2 candidates N-acc rises from 30.5 to 89.0 while cIoU falls from 18.1 to 14.5.

\noindent\textbf{Prompt Selection.}
The instruction that asks for the answer only was chosen by us on 24 validation expressions, balanced over zero, one and several targets.
These 24 expressions are part of the 16,870 on which the table is computed.
The choice matters: for the 27B model it raises the rate of well-formed answers from 14.2\% to 99.4\% and gIoU from 49.76 to 65.61, and it raises 4B and 9B gIoU by 5.24 and 1.53.
The trained selectors have no such prompt choice.

\section{Target-Count Strata}
\label{sec:supp_counts}
\begin{table*}[t]
\centering
\caption{Target-Count Strata on the Complete gRefCOCO Validation Split with Oracle Candidates. Values are percentages, and precision, recall and F1 are micro-averaged.}
\vspace{-2mm}
\renewcommand{\arraystretch}{1.1}
\small
\begin{fittab}{0.75\textwidth}{c|c|l|cc|c|cc}
\toprule
\hdrow & & & \multicolumn{2}{c|}{Compact} & Questions & \multicolumn{2}{c}{Branches} \\
\hdrow \multirow{-2}{*}{$K$} & \multirow{-2}{*}{Expressions} & \multirow{-2}{*}{Metric} & A & B & C & D & E \\
\dblrule
0 & 6,966 & N-acc & 85.70 & 86.02 & 82.59 & 84.44 & 85.49 \\
\midrule
 &  & Precision & 96.01 & 95.35 & 95.42 & 95.90 & 95.43 \\
 &  & Recall & 86.67 & 88.25 & 89.05 & 87.15 & 87.30 \\
 &  & F1 & 91.10 & 91.66 & 92.12 & 91.31 & 91.18 \\
\multirow{-4}{*}{1} & \multirow{-4}{*}{3,999} & gIoU & 86.39 & 87.76 & 88.77 & 86.80 & 86.78 \\
\midrule
 &  & Precision & 96.52 & 96.32 & 96.39 & 96.56 & 96.19 \\
 &  & Recall & 87.93 & 89.03 & 89.39 & 88.11 & 88.96 \\
 &  & F1 & 92.03 & 92.53 & 92.76 & 92.14 & 92.43 \\
\multirow{-4}{*}{2--4} & \multirow{-4}{*}{5,860} & gIoU & 90.62 & 91.46 & 91.61 & 90.62 & 91.10 \\
\midrule
 &  & Precision & 86.27 & 93.81 & 99.01 & 92.00 & 87.27 \\
 &  & Recall & 31.88 & 32.97 & 36.23 & 33.33 & 34.78 \\
 &  & F1 & 46.56 & 48.79 & 53.05 & 48.94 & 49.74 \\
\multirow{-4}{*}{5+} & \multirow{-4}{*}{45} & gIoU & 46.45 & 49.37 & 50.82 & 49.45 & 46.76 \\
\bottomrule
\end{fittab}
\label{tab:target_counts}
\end{table*}

\Cref{tab:target_counts} splits the complete gRefCOCO split by the number of targets, with oracle candidates and exact candidate identity.
The oracle candidates are the non-crowd ground-truth instances, and all selectors were trained on the same SAM2 masks.
For one to four targets all five selectors have F1 of about 91\% or higher.
Only 45 expressions on 12 images have five or more targets; recall there is 32 to 36\% and F1 47 to 53\%.
Large target sets are hard for every variant, and this stratum is too small for comparisons between them.

\section{ReasonSeg Details}
\label{sec:supp_labels}
\begin{table*}[t]
\centering
\caption{ReasonSeg Results with All Baselines. gIoU / cIoU at original resolution, with selectors on shared SAM2 candidates and adapted rows trained for 300 updates on the ReasonSeg training images.}
\vspace{-2mm}
\renewcommand{\arraystretch}{1.1}
\small
\begin{fittab}{0.8\textwidth}{l|l|cc|cc}
\toprule
\hdrow & & \multicolumn{2}{c|}{Source checkpoint} & \multicolumn{2}{c}{ReasonSeg-adapted} \\
\hdrow \multirow{-2}{*}{Group} & \multirow{-2}{*}{Method} & val & test & val & test \\
\dblrule
 & SoM, Qwen3-VL-4B & 21.7 / 11.8 & 19.6 / 15.2 & -- & -- \\
 & TF-Verify, Qwen3-VL-4B & 27.4 / 14.1 & 24.7 / 19.3 & -- & -- \\
 & ChatRex-7B & 35.4 / 18.9 & 31.2 / 21.8 & -- & -- \\
 & RAS-13B & 40.8 / 32.1 & 39.5 / 33.8 & -- & -- \\
 & Marks-Q (gRefCOCO) & 31.8 / 31.3 & 26.4 / 22.6 & 47.0 / 38.7 & 42.5 / 39.0 \\
\multirow{-6}{*}{Shared candidates} & Tokens-Q (gRefCOCO) & 46.0 / 30.3 & 44.1 / 38.2 & {61.6} / {54.3} & {63.3} / 62.0 \\
\midrule
 & Best single candidate & 60.6 / 43.0 & 61.1 / 54.9 & -- & -- \\
\multirow{-2}{*}{Ground-truth masks} & Greedy union of candidates & 73.0 / 54.2 & 74.2 / 75.5 & -- & -- \\
\midrule
 & LISA-13B-LLaVA1.5~\cite{lai2024lisa} & 57.7 / 60.3 & 53.8 / 50.8 & 65.0 / 72.9 & 61.3 / 62.2 \\
 & SAM~3~\cite{carion2025sam3} & 14.7 / 10.4 & 10.3 / 14.1 & -- & -- \\
\multirow{-3}{*}{End-to-end} & Sa2VA-Qwen3-VL-4B~\cite{yuan2025sa2va} & 62.6 / 65.0 & 59.2 / 57.3 & -- & -- \\
\bottomrule
\end{fittab}
\label{tab:reasonseg_full}
\end{table*}

\begin{table}[t]
\centering
\caption{Compact ReasonSeg Comparison with Objev. gIoU / cIoU at original resolution, with selectors on shared SAM2 candidates and end-to-end rows as unmatched references.}
\vspace{-2mm}
\renewcommand{\arraystretch}{1.1}
\small
\begin{fittab}{0.65\linewidth}{l|l|cc}
\toprule
\hdrow Group & Method & val & test \\
\dblrule
 & ChatRex-7B & 35.4 / 18.9 & 31.2 / 21.8 \\
 & RAS-13B & 40.8 / 32.1 & 39.5 / 33.8 \\
 & Marks-Q (gRefCOCO) & 31.8 / 31.3 & 26.4 / 22.6 \\
\multirow{-4}{6.8em}{No ReasonSeg training} & Tokens-Q (gRefCOCO) & 46.0 / 30.3 & 44.1 / 38.2 \\
\midrule
 & Marks-Q, 300 updates & 47.0 / 38.7 & 42.5 / 39.0 \\
 & Tokens-Q, 300 updates & 61.6 / 54.3 & 63.3 / 62.0 \\
 & Objev-0.8B (all tasks) & 51.6 / 52.0 & 51.6 / 47.7 \\
\multirow{-4}{6.8em}{ReasonSeg training} & Objev-4B (all tasks) & 60.8 / 57.2 & 62.6 / 60.6 \\
\midrule
 & Best single candidate & 60.6 / 43.0 & 61.1 / 54.9 \\
\multirow{-2}{6.8em}{Ground-truth references} & Greedy union & 73.0 / 54.2 & 74.2 / 75.5 \\
\midrule
 & LISA-13B, fine-tuned~\cite{lai2024lisa} & 65.0 / 72.9 & 61.3 / 62.2 \\
\multirow{-2}{6.8em}{End-to-end references} & Sa2VA-4B~\cite{yuan2025sa2va} & 62.6 / 65.0 & 59.2 / 57.3 \\
\bottomrule
\end{fittab}
\label{tab:reasonseg}
\end{table}

\begin{table}[t]
\centering
\caption{ReasonSeg Label Policies for Selector A. All rows share the initialization, the 239 training images with 1,326 expressions and 300 updates.}
\vspace{-2mm}
\renewcommand{\arraystretch}{1.1}
\small
\begin{fittab}{0.55\linewidth}{l|cc|cc}
\toprule
\hdrow & \multicolumn{2}{c|}{Val} & \multicolumn{2}{c}{Test} \\
\hdrow \multirow{-2}{*}{Label policy} & gIoU & cIoU & gIoU & cIoU \\
\dblrule
IoU $\geq 0.5$ & 41.08 & 40.41 & 42.01 & 38.56 \\
Greedy union & 58.00 & 52.71 & 59.24 & 56.77 \\
IoA $>0.6$ & 58.44 & 57.55 & 60.68 & 60.40 \\
\bottomrule
\end{fittab}
\label{tab:label_controls}
\end{table}

\Cref{tab:reasonseg_full} gives all ReasonSeg results; \Cref{tab:reasonseg} is a compact view that adds Objev, whose training set contains ReasonSeg train.
Both use 200 val and 779 test images with about 38 SAM2 candidates per image, and about 61\% of targets have a single candidate at mask IoU 0.5. The source checkpoints have no ReasonSeg training. Two test targets have empty masks; our readout always selects a candidate there, and LISA's metric scores any non-empty prediction of an empty target as IoU 0. The ground-truth references pick candidates using the ground-truth masks; the greedy union is a greedy reference, not a proven bound. End-to-end rows are unmatched references that use released checkpoints, except for LISA, whose numbers are published and whose adapted row is after its ReasonSeg fine-tuning. The Sa2VA rows are our evaluation of the released checkpoint.
Adaptation continues from the source checkpoints for 300 updates at effective batch 32 with the source learning rates and no adapter-only phase, on the 239 training images and their 1,326 expressions; these runs use the validation images only for evaluation, although ReasonSeg val also informed the overall recipe (\Cref{tab:provenance}).
The adapted gRefCOCO object-token model exceeds Sa2VA-4B on test by 4.1 gIoU [1.3, 6.8] and its cIoU difference has interval [$-$0.2, 9.8].
On val the adapted models are below Sa2VA-4B.
The SAM~3 row is the noun-phrase segmenter run on the raw query, which it is not designed for. The SAM~3 Agent of the same paper wraps it in an MLLM loop and reports 62.2 and 63.0 gIoU on val and test zero-shot with Qwen2.5-VL-7B, and 74.0 on test with Gemini 2.5 Pro.
VisionReasoner~\cite{liu2026visionreasoner} and Dr.~Seg~\cite{sun2026drseg}, 7B models trained with reinforcement learning on about 7K samples that exclude ReasonSeg, report 63.6 and 65.6 test gIoU. These three 7B results are above our models without ReasonSeg training and above Objev-4B at 62.6. The Objev rows of \Cref{tab:reasonseg} use threshold 0.5; with the protocol-aware readout of \Cref{tab:unified_multi}, Objev-4B reaches 61.3 on val and 62.7 on test.

\noindent\textbf{Training Labels.}
\Cref{tab:label_controls} fixes selector A and its gRefCOCO initialization and changes only how SAM2 candidates are labelled for training.
Labelling by IoU at least 0.5 leaves 93 of the 239 training images without a positive candidate, labelling by intersection over candidate area (IoA) above 0.6~\cite{kang2025vgent} leaves 17, and the greedy union leaves one.
The greedy union starts from the empty set, repeatedly adds the candidate that raises the IoU between the union and the target mask the most, and stops when no candidate raises it.
IoU labels are 17.2 test gIoU below the greedy union [$-$19.5, $-$15.0].
Intersection-over-area labels are 1.4 gIoU [0.3, 2.6] and 3.6 cIoU [1.9, 5.6] above it on test, with validation intervals that include zero.
The main-text models use the greedy-union labels.

\section{Broader Benchmarks}
\label{sec:supp_broad}
\begin{table*}[t]
\centering
\caption{Broader Image Benchmarks with Expression-Independent Candidates. Set metrics computed by us, with Acc at IoU 0.5 and Recall the share of targets covered by one candidate at IoU 0.5. $\dagger$ marks a benchmark whose training split is inside the Objev training set; no evaluated image is (\Cref{tab:provenance}). The Objev-4B column uses the default 0.5 threshold, not the protocol-aware readout of \Cref{tab:unified}.}
\vspace{-2mm}
\renewcommand{\arraystretch}{1.1}
\small
\begin{fittab}{\textwidth}{l|l|c|l|cc|c|cc}
\toprule
\hdrow & & & & \multicolumn{2}{c|}{Matched pair} & Ours & \multicolumn{2}{c}{Unmatched references} \\
\hdrow \multirow{-2}{*}{Benchmark} & \multirow{-2}{*}{Candidates} & \multirow{-2}{*}{Recall} & \multirow{-2}{*}{Metric} & Marks-Q & Tokens-Q & Objev-4B & RAS-13B & Empty \\
\dblrule
Ref-L4 & SAM2 & 76.6 & Acc & 49.5 & 65.2 & 69.8 & -- & -- \\
FineCops-Ref test$^{\dagger}$ & SAM2 & 77.3 & Acc / N-acc & 27.4 / 70.6 & 46.3 / 56.0 & 48.2 / 85.5 & -- & 0 / 100 \\
D$^3$ & annotated & 100.0 & gIoU / N-acc & 75.6 / 75.9 & 76.9 / 77.8 & 72.3 / 68.3 & 62.4 / 54.0 & 69.0 / 100 \\
PhraseCut test$^{\dagger}$ & SAM2 & 53.7 & gIoU / cIoU & 25.1 / 30.4 & 38.1 / 40.2 & 45.7 / 48.6 & -- & 0 / 0 \\
SA-Co/Gold sample & SAM2 & 51.0 & gIoU / N-acc & 68.4 / 76.6 & 68.5 / 76.2 & -- & -- & 82.2 / 100 \\
MaskGroups-HQ val & released SAM & 74.1 & gIoU / cIoU & -- & -- & 61.7 / 69.7 & 55.3 / 59.1 & 0 / 0 \\
RefCOCO / + / g val$^{\dagger}$ & SAM2 & 83 / 83 / 80 & Acc & -- & -- & 79.7 / 77.2 / 75.4 & -- & -- \\
gRefCOCO val$^{\dagger}$ & Co-DETR & 98.3 & gIoU / N-acc & 71.5 / 81.6 & 78.3 / 78.3 & 77.8 / 73.9 & 68.9 / 57.2 & 41.3 / 100 \\
ReasonSeg val$^{\dagger}$ & SAM2 & 60.5 & gIoU / cIoU & 31.8 / 31.3 & 46.0 / 30.3 & 60.8 / 57.2 & 40.8 / 32.1 & -- \\
ReasonSeg test$^{\dagger}$ & SAM2 & 61.9 & gIoU / cIoU & 26.4 / 22.6 & 44.1 / 38.2 & 62.6 / 60.6 & 39.5 / 33.8 & -- \\
\bottomrule
\end{fittab}
\label{tab:broad}
\end{table*}

\Cref{tab:broad} collects the broader image benchmarks of the main text, namely Ref-L4~\cite{chen2024refl4}, FineCops-Ref~\cite{liu2024finecops}, D$^3$~\cite{xie2023d3}, PhraseCut~\cite{wu2020phrasecut}, the SA-Co/Gold benchmark of SAM~3~\cite{carion2025sam3} and MaskGroups-HQ~\cite{cao2025ras}.
Official metrics were not run. Recall uses box IoU for Ref-L4, FineCops-Ref and the RefCOCO family and mask IoU otherwise, and RefCOCO mask recall is in \Cref{tab:selector_scaling}.
The matched pair is Marks-Q against Tokens-Q, both trained on gRefCOCO only; Objev-4B differs from them in training data and updates and is a reference.
Marks-Q and Tokens-Q are Imajev-4B question-layout models trained with oracle candidates for 2,000 updates. Objev-4B is our all-task checkpoint (\Cref{tab:unified}) read at threshold 0.5, not with the protocol-aware readout, and RAS-13B the released General checkpoint.
Empty always answers with no target, and -- marks a cell that was not evaluated. Zero-shot TF-Verify (Qwen3-VL-4B) reaches 83.7 / 91.3 on D$^3$.
On FineCops-Ref the pair trades accuracy on expressions with a target (27.4 to 46.3) against N-acc (70.6 to 56.0), and on SA-Co the two models are within 0.1 gIoU and 0.4 N-acc.
Objev-4B is highest where a benchmark's training split is in its training set (PhraseCut 45.7 against 38.1 gIoU for Tokens-Q; FineCops-Ref N-acc 85.5 against 56.0).
The SA-Co sample has 8,994 queries on 3,652 images, 7,389 of them without target; D$^3$ has 42,102 queries on 10,578 images, 29,067 without target; the intra-image questions of \Cref{tab:unified_multi} cover 7,100 of these images, the media counted in \Cref{tab:provenance}.
These benchmarks are scored with our set metrics, so the numbers are compared within this table.

\section{MaskGroups-HQ}
\label{sec:supp_maskgroups}
\begin{table*}[t]
\centering
\caption{MaskGroups-HQ without Reference-Mask Prompts. Each expression uses its released SAM pool, and values are gIoU unless marked cIoU.}
\vspace{-2mm}
\renewcommand{\arraystretch}{1.1}
\small
\begin{fittab}{0.8\textwidth}{l|ccc|cc|c}
\toprule
\hdrow & & & & \multicolumn{2}{c|}{Matched Qwen3.5-4B} & Reference \\
\hdrow \multirow{-2}{*}{Stratum} & \multirow{-2}{*}{Expressions} & \multirow{-2}{*}{Images} & \multirow{-2}{*}{Recall (\%)} & A & E & RAS-13B \\
\dblrule
All, gIoU & 2,724 & 661 & 74.08 & 49.37 & 49.88 & 55.30 \\
All, cIoU &  &  &  & 62.74 & 62.91 & 59.06 \\
\midrule
$N=4$--$30$ & 831 & 231 & 70.64 & 55.47 & 56.04 & 58.56 \\
$N=31$--$100$ & 1,755 & 399 & 74.61 & 47.42 & 47.77 & 54.70 \\
$N=101$--$300$ & 133 & 29 & 79.96 & 38.26 & 40.52 & 43.87 \\
$N=301$--$875$ & 5 & 2 & 28.57 & 12.48 & 12.48 & 30.05 \\
\midrule
$K=1$ & 477 & 410 & 86.16 & 51.58 & 51.66 & 51.79 \\
$K=2$--$4$ & 1,618 & 634 & 77.22 & 49.34 & 49.73 & 55.43 \\
$K=5$--$9$ & 440 & 317 & 73.80 & 48.62 & 49.35 & 57.35 \\
$K\geq10$ & 189 & 146 & 68.55 & 45.73 & 47.89 & 58.27 \\
\bottomrule
\end{fittab}
\label{tab:maskgroups_hq}
\end{table*}

\Cref{tab:maskgroups_hq} evaluates all 2,724 MaskGroups-HQ~\cite{cao2025ras} validation prompts that have no reference-mask input, on 661 images, with the SAM pool released for each prompt (4 to 875 candidates, 1 to 135 targets).
The pools cover 74.1\% of target occurrences at mask IoU 0.5 and all targets of 57.9\% of the prompts, and the Recall column counts covered target occurrences in the same way.
The strata by candidate count $N$ and target count $K$ are natural and observational, and only A and E share training data and budget.
Objev-4B reaches 61.7 gIoU and 69.7 cIoU on the same prompts (\Cref{tab:broad}), 6.4 gIoU above RAS-13B.
The matched difference between E and A is 0.51 gIoU [$-$0.23, 1.19].
Five prompts on two images have more than 300 candidates.
A and E in \Cref{tab:maskgroups_hq} are the gRefCOCO-trained selectors, and both are below RAS-13B (49.37 and 49.88 against 55.30 gIoU).
For these prompts the RAS paper reports 55.82 gIoU and 60.12 cIoU for the General checkpoint, which our run approaches (55.30 and 59.06), and 66.71 and 74.59 after fine-tuning on the MaskGroups-HQ training split, whose checkpoint is not released.
The evaluation set has 3,599 prompts; the other 875 contain reference masks, which exercise instances inside the question.
We pass the $k$-th reference mask to our models as the region ``ref $k$'' of the question, with the same hybrid encoding as the options, and offer the rest of the prompt's pool as options (47.4 on average), as Objev-Bench questions name instances; MaskGroups-HQ prompts are not in our training data.
On these prompts RAS-13B General reaches 35.74 gIoU and 36.52 cIoU. Objev-4B reaches 35.54 and 37.65, Objev-0.8B 21.47 and 18.87.
Pools are stored per prompt in the release, and 12 prompts have a pool that differs from the first prompt of their image.

\section{Video Details}
\label{sec:supp_video}
\begin{table}[t]
\centering
\caption{MeViS valid (140 videos): J\&F on the 2,236 expressions with targets, single- and multi-target expressions weighted by count. Annotated: annotated tracks as candidates. Predicted: SAM2.1 tracks generated without the expression, 28.4 per video, covering 72.3\% of target objects. The two video-only rows are the matched pair (no interval); the Objev rows differ from them in data and updates. Best track: each target's best predicted track, chosen with ground truth. SoM and TF-Verify run Qwen3-VL-4B zero-shot. Sa2VA-4B, SAM3 and ReferDINO are scored on their own masks. Including the 181 expressions without target (2,417), predicted-track J\&F is 39.4, 45.1, 43.8, 50.3, 44.6, 51.0, 71.6, 43.7, 41.0 and 46.1 for the rows that have it, in order, and annotated-track J\&F 55.1, 39.6, 73.8, 74.3, 63.4 and 72.4 for the six rows that have it.}
\label{tab:video}
\small
\renewcommand{\arraystretch}{1.05}
\setlength{\tabcolsep}{3pt}
\begin{tabular}{@{}lccccc@{}}
\toprule
 & & Annotated & \multicolumn{3}{c}{Predicted} \\
\cmidrule(lr){3-3}\cmidrule(l){4-6}
Method & Frames & J\&F & J & F & J\&F \\
\midrule
SoM & 4 & 55.3 & -- & -- & -- \\
TF-Verify & 4 & 35.1 & -- & -- & -- \\
Marks, video-only & 4 & 74.5 & 34.3 & 39.1 & 36.7 \\
Tokens, video-only & 4 & 74.8 & 40.1 & 44.7 & 42.4 \\
Objev-0.8B & 8 & 63.8 & 39.3 & 43.9 & 41.6 \\
Objev-4B & 8 & 72.4 & 46.1 & 50.3 & 48.2 \\
Objev-0.8B & 4 & -- & 40.3 & 44.9 & 42.6 \\
Objev-4B & 4 & -- & 46.5 & 51.0 & 48.8 \\
Best track & -- & -- & 67.3 & 71.4 & 69.3 \\
\midrule
Sa2VA-4B & -- & -- & 43.6 & 50.6 & 47.1 \\
SAM3 & -- & -- & 36.8 & 45.3 & 41.1 \\
ReferDINO~\cite{liang2025referdino} & -- & -- & 44.9 & 54.3 & 49.6 \\
\bottomrule
\end{tabular}
\end{table}

\begin{table}[t]
\centering
\caption{All-frame J\&F on predicted masks. Selectors share SAM2.1 tracks generated without expressions or ground-truth initialization. Ref-DAVIS17: 30 videos. MeViS: valid, 140 videos, 2,236 expressions with targets (\cref{tab:video}). Video-only selectors use four frames and 2,000 updates; Objev uses eight frames; every row is offered every track. The GT-assisted reference unions each target's best track.}
\label{tab:video_predicted}
\small
\renewcommand{\arraystretch}{1.1}
\setlength{\tabcolsep}{4pt}
\begin{tabular}{@{}lcc@{}}
\toprule
Method & Ref-DAVIS17 & MeViS \\
\midrule
Marks, video-only & 44.25 & 36.7 \\
Tokens, video-only (mean) & 46.75 & 42.4 \\
Tokens, video-only (per-frame) & 47.47 & -- \\
\midrule
Objev-0.8B, eight frames & 59.8 & 41.6 \\
Objev-4B, eight frames & 62.5 & 48.2 \\
\midrule
ReferDINO~\cite{liang2025referdino}, native masks & --- & 49.6 \\
\midrule
GT-assisted reference & 72.23 & 69.3 \\
\bottomrule
\end{tabular}
\end{table}

\Cref{tab:video,tab:video_predicted} give the MeViS valid results.
\paragraph{Protocol.} The control tables (\Cref{tab:alltask_controls,tab:absence}) use \emph{valid\_u} as a selection split: 50 videos with 907 expressions, 38 of them without a target, and the tracks visible in the last sampled frame. Every other MeViS number is on \emph{valid}, the 140-video validation split with 2,417 expressions, which we score offline with the local annotation files \texttt{meta\_expressions\_v2\_gt.json} and \texttt{mask\_dict.json}; their 2,236 expressions with a target are the expression set of the evaluation server, and the scores were not checked against the server. It is scored with the J (region IoU, 1 when prediction and ground truth are both empty) and F (boundary, threshold 0.008 of the diagonal) of the official evaluator, averaged over all frames of an expression and then over expressions. Main numbers use the 2,236 expressions with a target; the caption of \cref{tab:video} gives all 2,417, where an expression without target scores 1 per frame only for an empty prediction. Every row of \cref{tab:video} is offered every predicted track; Objev encodes each track by its box in the last of its eight frames where the track has a mask (14 of the 3,979 MeViS valid tracks have none).
Annotated-track candidates are the tracks of all objects that any expression of the video refers to, so this pool is small and derived from the evaluation annotations.
On MeViS valid the predicted pools average 28.4 tracks per video and cover 72.3\% of the 745 target objects; all targets of an expression are covered for 70.7\% of the 2,236 expressions with targets.
Taking the best track per target with ground truth gives 69.3 J\&F, a reference for the pool; on Ref-DAVIS17 the pools average 29.9 tracks and this reference is 72.2.
Evaluated with four frames, as the video-only rows, Objev-4B reaches 48.8 J\&F on MeViS and 58.8 on Ref-DAVIS17 with predicted tracks, against 48.2 and 62.5 with eight, and Objev-0.8B 42.6 and 60.9 against 41.6 and 59.8. At four frames each, Objev-4B leads the video-only token model by 6.4 J\&F on MeViS.
The two-order, 16-frame variant of \Cref{tab:objev_bench} raises Objev-4B by 1.5 exact on Objev-Bench test. Its parts, paired over source media: on image questions, where frames do not apply, the two orders add 1.2 [0.5, 1.9]; on video questions 16 frames alone add 1.3 [0.3, 2.4] and the two orders 0.4 more.

\noindent\textbf{Frozen Frames.}\label{sec:supp_frozen}
A candidate track is encoded by its box in one frame, so the rest of its history reaches the model only through the frames themselves. To test whether Objev-4B uses the other frames, we show the last sampled frame in all eight slots at test time and keep every question, candidate box and candidate token unchanged: the tokens are pooled from the original frames, and only the frame slots the language model attends to change. J\&F falls from 48.2 to 44.0 on MeViS valid ($-4.2$ [$-6.7$, $-1.7$], paired over videos) and from 62.5 to 58.1 on Ref-DAVIS17 valid ($-4.4$ [$-11.7$, 1.9]), and exact accuracy on the Objev-Bench test video questions, whose options all lie in the last frame, from 53.9 to 43.9\% ($-10.0$ [$-11.6$, $-8.4$]). Pooling the tokens from the frozen frames as well gives 43.4 and 58.7 J\&F. The decisions therefore depend on frames beyond the encoded one; since every other frame changes, the test does not separate motion from appearance, visibility or context, and the encoding itself does not distinguish tracks that coincide there (\Cref{sec:supp_collisions}).
With annotated tracks, SoM and TF-Verify on Qwen3-VL-4B zero-shot reach 55.3 and 35.1 J\&F, 17.1 and 37.3 below Objev-4B, and SAM3 reaches 41.1 on its own masks (\cref{tab:video}).

\section{Objev-Bench Details}
\label{sec:supp_bench}
\begin{figure*}[t]
\centering
\includegraphics[width=\textwidth]{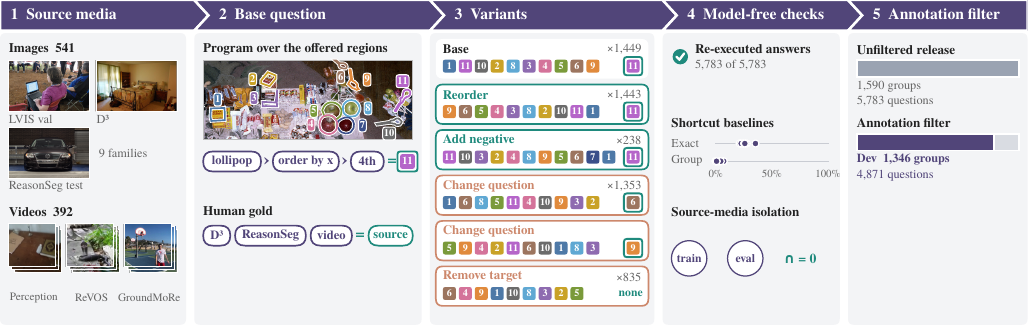}
\vspace{-2mm}
\caption{Construction of Objev-Bench. (1) Sources, (2) gold answers from annotations, (3) variants, (4) model-free checks and (5) the annotation-only filter. Test is built afterwards by the same steps on unused media. Both released splits then keep only the questions whose gold answer a majority of annotators confirmed (\Cref{sec:supp_human}).}
\label{fig:bench_pipeline}
\end{figure*}
\begin{figure*}[t]
\centering
\includegraphics[width=\textwidth]{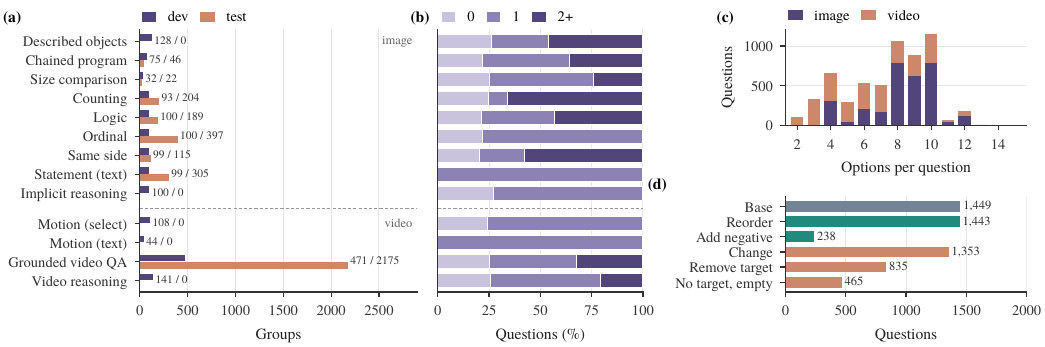}
\vspace{-2mm}
\caption{Objev-Bench Composition. (a) Groups per family in dev and test. (b) Share of each dev family's questions whose gold answer has zero, one, or two or more instances. (c) Options per question, image and video. (d) Questions per variant, where teal variants must keep the base answer and orange ones must change it.}
\label{fig:bench_stats}
\end{figure*}
\begin{table*}[t]
\centering
\caption{Objev-Bench Dev by Question Family. Unfiltered dev release with 1,590 groups and 5,783 questions, and the best shortcut baseline per family in percent.}
\vspace{-2mm}
\renewcommand{\arraystretch}{1.1}
\small
\begin{fittab}{0.9\textwidth}{c|l|l|ccc|cc}
\toprule
\hdrow & & & & & & \multicolumn{2}{c}{Shortcut} \\
\hdrow & \multirow{-2}{*}{Family} & \multirow{-2}{*}{Source} & \multirow{-2}{*}{Groups} & \multirow{-2}{*}{Media} & \multirow{-2}{*}{Questions} & Exact & Group \\
\dblrule
 & Described objects & D$^3$ & 128 & 93 & 418 & 26.1 & 3.1 \\
 & Chained program & LVIS val & 75 & 75 & 308 & 21.8 & 0.0 \\
 & Size comparison & LVIS val & 32 & 32 & 124 & 25.0 & 0.0 \\
 & Counting & LVIS val & 93 & 93 & 302 & 24.5 & 4.3 \\
 & Logic & LVIS val & 100 & 100 & 463 & 21.4 & 0.0 \\
 & Ordinal & LVIS val & 100 & 100 & 451 & 21.5 & 4.0 \\
 & Same side & LVIS val & 99 & 99 & 349 & 22.6 & 2.0 \\
 & Statement (text) & LVIS val & 99 & 99 & 282 & 27.7 & 7.1 \\
\multirow{-9}{*}{\rotatebox{90}{Image}} & Implicit reasoning & ReasonSeg test & 100 & 100 & 364 & 26.9 & 0.0 \\
\midrule
 & Motion reasoning (select) & GroundMoRe test & 108 & 54 & 406 & 25.6 & 1.9 \\
 & Motion reasoning (text) & GroundMoRe test & 44 & 44 & 127 & 35.4 & 4.5 \\
 & Grounded video QA & Perception Test val & 471 & 247 & 1,675 & 25.3 & 0.8 \\
\multirow{-4}{*}{\rotatebox{90}{Video}} & Video reasoning & ReVOS val & 141 & 74 & 514 & 25.9 & 0.7 \\
\midrule
\multicolumn{2}{l|}{Total} & & 1,590 & 921 distinct & 5,783 & & \\
\bottomrule
\end{fittab}
\label{tab:objev_bench_stats}
\end{table*}

\begin{table*}[t]
\centering
\caption{Accuracy and Latency of the Final All-Task 4B Models. One job on one H100 times every model on the same 1,000 questions of the built filtered dev (466 image, 534 video; batch 1, bf16, merged LoRA). Model latency runs from decoded frames to the answer set, as median / p90 ms; \emph{Video e2e} adds the median decoding of the eight sampled frames (sixteen for $^\dagger$, which also averages the given and reversed option order). Tokens is the mean prompt length of image questions. Every timed answer set equals the evaluation run's on 98 to 99\% of the questions. Exact and Group are on Objev-Bench test.}
\vspace{-2mm}
\renewcommand{\arraystretch}{1.1}
\small
\begin{fittab}{\textwidth}{l|l|c|c|c|c|c|cc}
\toprule
\hdrow & & \multicolumn{2}{c|}{Model ms} & Video & & Peak & \multicolumn{2}{c}{Test} \\
\hdrow \multirow{-2}{*}{Readout} & \multirow{-2}{*}{Input} & Image & Video & e2e ms & \multirow{-2}{*}{Tokens} & GB & Exact & Group \\
\dblrule
Question & Hybrid & 65 / 74 & 197 / 251 & 609 & 1,500 & 9.2 & 64.6 & 40.1 \\
Question & Text boxes & 63 / 72 & 195 / 248 & 601 & 1,455 & 9.2 & 61.6 & 36.3 \\
Question & Tokens & 61 / 69 & 191 / 243 & 599 & 1,239 & 9.2 & 62.9 & 38.0 \\
After list & Hybrid & 60 / 66 & 180 / 232 & 589 & 768 & 9.1 & 64.3 & 40.5 \\
After list & Tokens & 58 / 66 & 173 / 225 & 581 & 507 & 9.1 & 62.3 & 37.7 \\
Generation & Hybrid & 146 / 236 & 282 / 366 & 699 & 670 & 9.1 & 68.1 & 43.3 \\
Question$^\dagger$ & Hybrid & 103 / 117 & 466 / 570 & 1,304 & 1,500 & 9.9 & 66.1 & 44.9 \\
\bottomrule
\end{fittab}
\label{tab:latency_readout}
\end{table*}

\Cref{tab:latency_readout} times the final all-task 4B checkpoints of \Cref{tab:objev_bench} in one job. Generation is slower because it decodes the answer after the prefill, and its p90 comes from multi-target answers. The after-list layouts need about half the prompt tokens of the question layout and are 5 to 10\% faster; decoding eight frames, about 400\,ms, dominates the end-to-end video time of every model.
\noindent\textbf{Split Assignment.}
Objev-Caption and the association questions are halved by source media; Objev-Bench is not halved, and its dev and test splits are built from different media. A source that also appears in a reported official split (RefCOCO/+/g, gRefCOCO testA/B) goes to the test half, one that appears in a selection split (gRefCOCO and RefCOCO val, MeViS valid\_u, Ref-DAVIS17 valid) to the development half, one in both is dropped, and the rest are halved deterministically. Objev-Caption has no development half because all its images come from official RefCOCO-family splits, and the association groups lie on 12 development and 13 test DanceTrack sequences. Objev-Bench dev contains 100 ReasonSeg test groups, whose images also belong to the official ReasonSeg test. Without these images Objev-4B reaches 62.4 instead of 62.7 gIoU on ReasonSeg test.

\begin{table}[t]
\centering
\caption{Objev-Bench Exact by Question Kind. Objev-Bench dev, with paired differences and their 95\% intervals over source media.}
\vspace{-2mm}
\renewcommand{\arraystretch}{1.1}
\small
\begin{fittab}{0.75\linewidth}{l|ccccc}
\toprule
\hdrow System & Base & Reorder & Add neg. & Change & Empty \\
\dblrule
Qwen3.8-27B, zero-shot & 23.0 & 23.1 & 11.9 & 21.5 & 77.7 \\
Generation LoRA, marks & 63.8 & 65.0 & 65.3 & 67.8 & 66.3 \\
Marks & 60.4 & 61.3 & 57.5 & 61.9 & 70.5 \\
Text boxes & 63.7 & 64.9 & 61.7 & 68.5 & 73.5 \\
Tokens & 62.5 & 62.8 & 64.2 & 65.3 & 78.6 \\
Hybrid & 68.7 & 68.7 & 71.5 & 69.5 & 79.7 \\
Hybrid, 9B & 71.8 & 72.4 & 75.6 & 70.4 & 81.3 \\
Objev-0.8B & 57.5 & 57.1 & 56.5 & 60.1 & 64.2 \\
Objev-4B & 69.6 & 70.8 & 71.5 & 70.8 & 75.9 \\
\midrule
Hybrid $-$ text boxes & \makecell{$+5.0$ \\ \scriptsize[$+2.7$, $+7.0$]} & \makecell{$+3.8$ \\ \scriptsize[$+1.4$, $+6.0$]} & \makecell{$+9.8$ \\ \scriptsize[$+4.6$, $+15.5$]} & \makecell{$+1.0$ \\ \scriptsize[$-1.2$, $+3.4$]} & \makecell{$+6.3$ \\ \scriptsize[$+3.9$, $+8.7$]} \\
Hybrid $-$ marks & \makecell{$+8.3$ \\ \scriptsize[$+5.4$, $+10.9$]} & \makecell{$+7.4$ \\ \scriptsize[$+4.9$, $+10.0$]} & \makecell{$+14.0$ \\ \scriptsize[$+7.7$, $+20.3$]} & \makecell{$+7.6$ \\ \scriptsize[$+4.8$, $+10.6$]} & \makecell{$+9.2$ \\ \scriptsize[$+6.8$, $+11.7$]} \\
Hybrid $-$ generation & \makecell{$+4.9$ \\ \scriptsize[$+1.6$, $+8.2$]} & \makecell{$+3.7$ \\ \scriptsize[$+0.7$, $+6.8$]} & \makecell{$+6.2$ \\ \scriptsize[$+0.0$, $+12.8$]} & \makecell{$+1.7$ \\ \scriptsize[$-1.6$, $+5.0$]} & \makecell{$+13.4$ \\ \scriptsize[$+10.5$, $+16.3$]} \\
\bottomrule
\end{fittab}
\label{tab:objev_bench_variants}
\end{table}

\Cref{fig:bench_pipeline} shows how Objev-Bench is built, with one example of each source.
Seven LVIS families run a sampled program on the annotations of the offered regions and resample on near ties. The example group is that of \Cref{fig:bench_group}, lollipops ordered by box centre, the fourth. The other families copy the answer of the source benchmark, and no model predicts or filters a gold answer.
Panel (3) gives the options, gold answer and unfiltered dev count of each variant, and 465 further no-target and empty-program questions are not in this group.
The checks re-execute the answers, run the best shortcut baseline per family and measure source-media overlap between training and evaluation data.
\Cref{fig:bench_stats} shows the composition of dev: 50\% of the questions have one target, 27\% two or more and 22\% none, and most offer 4 to 11 options. \Cref{tab:objev_bench_stats} lists the 13 families and \Cref{tab:objev_bench_family4} gives the results per family.
In \Cref{tab:objev_bench_stats}, the Shortcut columns give the best exact-set accuracy and the best group-all-correct rate among the answer-prior and input-ablated baselines computed during the audit: random, majority answer, fixed position, always empty, select all, and cross-validated logistic regressions that see only box geometry or only the question text.
Media counts are per family. Families share source media, so the column sums to 1,210 while the benchmark has 921 distinct media, 538 images and 383 videos.
\Cref{tab:objev_bench_variants} uses five kinds of question in the filtered dev. Base is the original question (1,246) and Reorder the same question with permuted options (1,238). Add neg. adds one more non-matching option (193). Change changes the question, one program step or the referenced instance so that the answer changes (1,078). Empty removes the targets from the options or asks for something absent, so the gold answer is the empty set (1,116).
\begin{table*}[t]
\centering
\caption{Matched Imajev-4B Representations by Family. Exact-set accuracy on the Objev-Bench dev, with hybrid minus text boxes and its paired 95\% interval over source media in the last column. $^{*}$ marks families without a counterpart in the Objev-Bench training set.}
\vspace{-2mm}
\renewcommand{\arraystretch}{1.1}
\small
\begin{fittab}{\textwidth}{c|l|c|cccc|c}
\toprule
\hdrow & & & \multicolumn{4}{c|}{Exact} & \\
\hdrow & \multirow{-2}{*}{Family} & \multirow{-2}{*}{Questions} & Marks & Text boxes & Tokens & Hybrid & \multirow{-2}{*}{Hybrid $-$ text boxes} \\
\dblrule
 & Described objects (D$^3$)$^{*}$ & 418 & 47.8 & 59.1 & 50.0 & 56.9 & $-2.2$ [$-$5.8, 1.6] \\
 & Chained program & 139 & 77.7 & 81.3 & 73.4 & 83.5 & $+2.2$ [$-$6.3, 10.5] \\
 & Size comparison & 65 & 63.1 & 63.1 & 63.1 & 75.4 & $+12.3$ [0.0, 25.4] \\
 & Counting & 159 & 51.6 & 67.3 & 69.2 & 71.7 & $+4.4$ [$-$5.0, 13.5] \\
 & Logic & 334 & 72.2 & 87.4 & 80.2 & 87.7 & $+0.3$ [$-$3.9, 4.5] \\
 & Ordinal & 308 & 69.5 & 78.2 & 73.1 & 84.7 & $+6.5$ [1.6, 11.8] \\
 & Same side & 229 & 63.3 & 76.4 & 73.8 & 80.8 & $+4.4$ [$-$2.1, 11.2] \\
 & Statement (text) & 185 & 83.2 & 89.7 & 91.4 & 93.5 & $+3.8$ [0.5, 7.9] \\
\multirow{-9}{*}{\rotatebox{90}{Image}} & Implicit reasoning & 364 & 69.2 & 75.3 & 78.6 & 81.3 & $+6.0$ [1.0, 11.1] \\
\midrule
 & Motion reasoning (select) & 406 & 86.7 & 84.2 & 80.5 & 81.5 & $-2.7$ [$-$6.5, 0.8] \\
 & Motion reasoning (text) & 127 & 91.3 & 91.3 & 81.9 & 85.8 & $-5.5$ [$-$11.8, 1.0] \\
 & Grounded video QA (Perception Test)$^{*}$ & 1,675 & 50.6 & 49.0 & 53.9 & 57.3 & $+8.3$ [5.4, 11.1] \\
\multirow{-4}{*}{\rotatebox{90}{Video}} & Video reasoning (ReVOS) & 462 & 70.1 & 73.6 & 75.5 & 77.7 & $+4.1$ [0.2, 8.2] \\
\midrule
\multicolumn{2}{l|}{Image} & 2,201 & 65.3 & 75.2 & 71.7 & 78.4 & $+3.1$ [1.2, 4.9] \\
\multicolumn{2}{l|}{Video} & 2,670 & 61.4 & 60.6 & 63.0 & 65.9 & $+5.2$ [3.1, 7.3] \\
\multicolumn{2}{l|}{All} & 4,871 & 63.2 & 67.2 & 67.0 & 71.5 & $+4.3$ [2.8, 5.7] \\
\bottomrule
\end{fittab}
\label{tab:objev_bench_family4}
\end{table*}

By kind of question (\Cref{tab:objev_bench_variants}), the lead over text boxes is largest when a non-matching option is added ($+9.8$ [4.6, 15.5]) or the targets are removed ($+6.3$ [3.9, 8.7]) and is not significant when the question changes ($+1.0$ [$-$1.2, 3.4]).
Giving each option of the hybrid model the next option's token at evaluation, text box kept, costs 26.6 [23.9, 29.2] exact points on image and 28.0 [25.6, 30.5] on video questions, so the model reads the tokens and not only the coordinates.
\begin{table}[t]
\centering
\caption{Held-Out Question Families. Imajev-4B retrained on Objev-Bench without six of its families (Reduced) or with all of them (Full), and the all-task Objev recipe retrained without the same families, scored on Objev-Bench dev, Exact and Group in percent.}
\vspace{-2mm}
\renewcommand{\arraystretch}{1.1}
\small
\begin{fittab}{0.75\linewidth}{l|l|cc|c|c}
\toprule
\hdrow & & \multicolumn{2}{c|}{Held-out families} & Seen & Untrained \\
\hdrow \multirow{-2}{*}{Training} & \multirow{-2}{*}{Input} & Exact & Group & Exact & Exact \\
\dblrule
 & Hybrid & 55.8 & 30.1 & 81.8 & 52.6 \\
 & Text boxes & 54.7 & 30.6 & 79.6 & 48.2 \\
 & Object tokens & 55.0 & 27.1 & 78.7 & 51.6 \\
\multirow{-4}{*}{Reduced} & Marks & 51.4 & 23.8 & 71.6 & 49.3 \\
\midrule
 & Hybrid & 81.7 & 62.6 & 82.9 & 57.2 \\
\multirow{-2}{*}{Full} & Text boxes & 79.8 & 60.2 & 79.1 & 51.0 \\
\midrule
Objev recipe, reduced & Hybrid & 61.9 & 39.0 & 83.4 & 53.0 \\
Objev-4B & Hybrid & 85.1 & 71.3 & 82.6 & 55.6 \\
\bottomrule
\end{fittab}
\label{tab:objev_heldout}
\end{table}

For \Cref{tab:objev_heldout}, the reduced training set drops the chain, size-comparison, same-side, ReasonSeg and both GroundMoRe families from the Objev-Bench training set, keeping 70,235 of its 85,870 questions, and each model is retrained with one recipe.
Its held-out families have 1,330 questions in the filtered dev, the families still trained on (Seen) 1,448, and the two families without a training counterpart in either set (Untrained, D$^3$ and Perception Test) 2,093. The Full rows are the same systems trained on the full set. The last block retrains the complete Objev-4B recipe, all tasks and both stages, with the same families removed from its Objev-Bench questions; the other task sources stay, including the ReasonSeg training expressions of the referring data. It loses 23.2 [19.8, 26.7] exact on the held-out families against Objev-4B, while seen families change by $+0.8$ [$-1.1$, 2.8]. It stays 6.1 above the reduced benchmark-only model there, which also differs in initialization and budget, so the other tasks do not replace training on the question type.
\begin{table}[t]
\centering
\caption{FineCops-Ref Test with Matched Imajev-4B Models. Oracle candidates at threshold 0.5, with Pos.\ the exact selected set on expressions with a target.}
\vspace{-2mm}
\renewcommand{\arraystretch}{1.1}
\small
\begin{fittab}{0.55\linewidth}{l|c|cc|c}
\toprule
\hdrow & & \multicolumn{2}{c|}{N-acc} & \\
\hdrow \multirow{-2}{*}{Input} & \multirow{-2}{*}{Pos.} & Text & Image & \multirow{-2}{*}{Overall} \\
\dblrule
Marks & 80.1 & 86.0 & 74.4 & 80.4 \\
Text boxes & 80.9 & 87.4 & 77.7 & 82.2 \\
Object tokens & 79.1 & 88.0 & 78.6 & 82.1 \\
Hybrid & 80.6 & 88.0 & 77.9 & 82.4 \\
\bottomrule
\end{fittab}
\label{tab:finecops}
\end{table}

\Cref{tab:finecops} evaluates the 27,926 FineCops-Ref test expressions with matched Imajev-4B models trained for 2,000 updates on a fixed 64,000-expression subset of its training split, with the recipe of \Cref{tab:objev_bench_more}.
There are 1.86 oracle candidates per expression, and 48\% of expressions have one. N-acc is measured on text-edited and image-edited negatives, and the training split has no image negatives.
With paired 95\% intervals over 4,313 source-image clusters, hybrid minus text boxes is $-0.3$ [$-$0.7, 0.2] Pos., $+0.6$ [0.2, 0.9] text N-acc, $+0.1$ [$-$0.3, 0.6] image N-acc and $+0.2$ [$-$0.1, 0.4] overall. Hybrid minus marks is $+1.9$ [1.6, 2.3] overall.
\begin{table}[t]
\centering
\caption{Released RAS-13B on Objev-Bench Image Questions. Objev-Bench dev restricted to the region questions RAS supports, given the exact option masks, with 95\% intervals over source media.}
\vspace{-2mm}
\renewcommand{\arraystretch}{1.1}
\small
\begin{fittab}{0.7\linewidth}{l|c|c}
\toprule
\hdrow System & Exact & Group \\
\dblrule
RAS-13B, $t=0.5$ & 19.2 [16.4, 22.1] & 3.0 [1.3, 4.9] \\
RAS-13B, cross-fitted $t$ & 32.9 [30.2, 35.7] & 9.2 [6.5, 12.4] \\
Qwen3.8-27B zero-shot, text boxes & 34.5 & 7.5 \\
Imajev-4B, text boxes & 65.5 & 35.5 \\
Imajev-4B, hybrid & 68.9 & 39.8 \\
\bottomrule
\end{fittab}
\label{tab:objev_ras}
\end{table}

\begin{table}[t]
\centering
\caption{Hybrid Gain over Text Boxes by Stratum. Imajev-4B on Objev-Bench dev, exact accuracy with 95\% intervals over source media. Target-area and distractor rows cover the 3,443 region questions with a target.}
\vspace{-2mm}
\renewcommand{\arraystretch}{1.1}
\small
\begin{fittab}{0.9\linewidth}{ll|c|cc|c}
\toprule
\hdrow Stratum & & Questions & Hybrid & Text boxes & $\Delta$ [95\% CI] \\
\dblrule
\multicolumn{2}{l|}{All} & 4,871 & 71.5 & 67.2 & 4.3 [2.8, 5.7] \\
\midrule
 & 2--5 & 1,243 & 83.5 & 82.9 & 0.6 [$-$1.6, 2.9] \\
 & 6--8 & 1,832 & 65.4 & 61.1 & 4.3 [2.0, 6.6] \\
 & 9--10 & 1,592 & 69.3 & 62.8 & 6.5 [3.8, 9.2] \\
\multirow{-4}{*}{Options} & $\geq$11 & 204 & 70.1 & 60.8 & 9.3 [4.3, 15.1] \\
\midrule
 & Overlapping & 859 & 77.1 & 73.8 & 3.3 [0.2, 6.5] \\
\multirow{-2}{*}{Distractor} & Not overlapping & 2,584 & 63.9 & 59.6 & 4.3 [2.2, 6.2] \\
\midrule
 & Small & 1,148 & 68.3 & 60.8 & 7.5 [4.4, 10.5] \\
 & Medium & 1,147 & 64.8 & 62.0 & 2.8 [$-$0.5, 6.0] \\
 & Large & 1,148 & 68.4 & 66.6 & 1.8 [$-$1.3, 4.8] \\
 & Images, small / large & 593 / 388 & & & 7.8 [3.7, 11.7] / $-$1.3 [$-$5.0, 2.3] \\
\multirow{-5}{*}{Target area} & Videos, small / large & 555 / 760 & & & 7.2 [2.6, 11.9] / 3.4 [$-$0.5, 7.3] \\
\midrule
 & 0 & 1,116 & 79.7 & 73.5 & 6.3 [3.9, 8.7] \\
 & 1 & 2,201 & 72.8 & 68.7 & 4.1 [1.8, 6.2] \\
\multirow{-3}{*}{Targets} & $\geq$2 & 1,242 & 57.1 & 53.1 & 3.9 [0.9, 6.8] \\
\midrule
 & Exact & 4,869 & 67.9 & 62.8 & 5.1 [3.3, 6.8] \\
\multirow{-2}{*}{Paraphrased} & Group & 1,344 & 42.1 & 35.9 & 6.2 [3.6, 8.8] \\
\bottomrule
\end{fittab}
\label{tab:objev_strata}
\end{table}

In \Cref{tab:objev_strata}, target area is the mean box fraction of the image, in the last frame for videos, split into terciles over the 3,443 region questions with targets.
A distractor overlaps when its box IoU with a target exceeds 0.3 or, on LVIS, it has the same category as a target.
Option count is confounded with family, since questions with two to five options come mainly from GroundMoRe, ReVOS and LVIS statements.
Paraphrased questions are rewritten once by Qwen3.8-27B with names, references and numbers kept. Of the 1,302 distinct questions, 1,298 pass automatic checks, and of 30 paraphrases checked by hand, 28 keep their meaning.
Without Perception Test the family macro-average favours hybrid by 2.8 [0.8, 4.7], the paraphrased gain is 3.1 [1.3, 4.8] and the small-target gain 6.2 [2.7, 9.7].
On d1-3B, an LFM2.5-VL~\cite{lfm25vl2026} model without Qwen components, trained with the same recipe from its released weights (object tokens pooled on its own visual-token grid, its native yes/no readout), hybrid reaches 56.9/29.6 exact/group and text boxes 51.9/24.1; hybrid minus text boxes is 5.0 [3.2, 6.8] exact, 6.9 [4.2, 9.4] on images and 3.4 [1.3, 6.1] on videos, and 5.4 [3.0, 7.9] group.
Marks together with text boxes (exact/group 64.5/38.6) are 2.8 [1.2, 4.5] exact below text boxes alone, 8.7 [6.1, 11.3] lower on images and not detectably different on videos ($+2.1$ [0.0, 4.2]). Hybrid exceeds them by 7.0 [5.4, 8.6] overall, 11.8 [9.6, 14.1] on images and 3.1 [0.9, 5.4] on videos, so adding marks to text boxes does not reproduce the hybrid gain.
Starting from Imajev instead of the original Qwen3.5-4B weights changes exact accuracy by $+2.5$ [1.1, 4.1] for hybrid and $+3.0$ [1.4, 4.6] for text boxes. With video instances given as text boxes in every sampled frame, for both representations, hybrid still leads by 4.2 [2.8, 5.7]. A token that carries only box geometry, followed by the text box, is $-1.6$ [$-$2.8, $-$0.4] against text boxes alone. Object tokens are below text boxes on images ($-3.5$ [$-$5.9, $-$1.0]) and above them on videos ($+2.4$ [0.0, 4.7]). \Cref{tab:objev_strata} locates the hybrid gain: on images it is concentrated on small targets ($+7.8$ [3.7, 11.7] against $-1.3$ [$-$5.0, 2.3] on large ones), on videos small targets gain 7.2 and large ones 3.4, it is absent with two to five options, and it stays positive when a distractor overlaps a target ($+3.3$ [0.2, 6.5]). With paraphrased questions hybrid loses 3.6 and text boxes 4.4 points; the gain changes by $+0.8$ [$-$0.6, 2.3].
\Cref{tab:objev_ras} evaluates the released RAS-13B on a subset of the Objev-Bench questions: the image families whose options are regions and whose question references none. RAS accepts reference masks (\Cref{sec:supp_maskgroups}), but our adapter passes only option masks and a text query, so questions with references are left out by implementation, not by interface. The subset covers D$^3$, implicit reasoning, counting, ordinal, chain and size comparison, with 392 groups and 1,453 questions in the filtered dev. The cross-fitted threshold $t$ is chosen on the other half of the source images, and the Imajev-4B rows are the matched models of \Cref{tab:objev_bench_more} on the same questions. At threshold 0.5 it selects more regions than the gold answer on every family except D$^3$ and rarely rejects all (5 to 22\% exact on no-target questions); its top-scoring region is a target on 83\% of D$^3$ and 70\% of implicit-reasoning questions but on 29 to 51\% of the counting, ordinal, chain and comparison questions. Per family, cross-fitted RAS against hybrid: D$^3$ 39.0 / 56.9, implicit reasoning 58.8 / 81.3, counting 23.3 / 71.7, ordinal 18.5 / 84.7, chain 28.1 / 83.5, comparison 20.0 / 75.4. RAS is zero-shot here, whereas our models are trained on the Objev-Bench training set.
\Cref{tab:objev_bench_family4} breaks the matched comparison down by family. Hybrid's lead over text boxes is not uniform: it is significant on ordinal questions, statements, implicit reasoning, ReVOS and Perception Test ($+8.3$, more than the whole video gain), within its interval on the other LVIS question families, and hybrid is below text boxes on D$^3$ ($-2.2$ [$-$5.8, 1.6]) and on both GroundMoRe motion families ($-2.7$ [$-$6.5, 0.8] and $-5.5$ [$-$11.8, 1.0]).
Of the 5,783 questions, 1,449 are base, 1,443 reorder, 238 add-negative, 1,353 change, 835 remove-target and 465 no-target or empty-program.
LVIS families run a stored program on the LVIS categories and boxes of held-out validation images.
Human-gold families copy the answer of the source benchmark.
ReasonSeg groups add SAM~2.1 regions as distractors, filtered by their mask overlap with the annotated target, so a segmentation model shapes the options of that family, and a region that partly overlaps the target can be a mislabelled negative.
No model predicted an answer, and no model's answer was used to keep or drop an item.
Re-execution reproduces all 6,526 answers as built.
Three of the authors checked the dev set against its source annotations, unblinded, and found no answer that contradicts them; the filter below handles instances the source annotation misses.

\begin{figure*}[t]
\centering
\includegraphics[height=5.4cm]{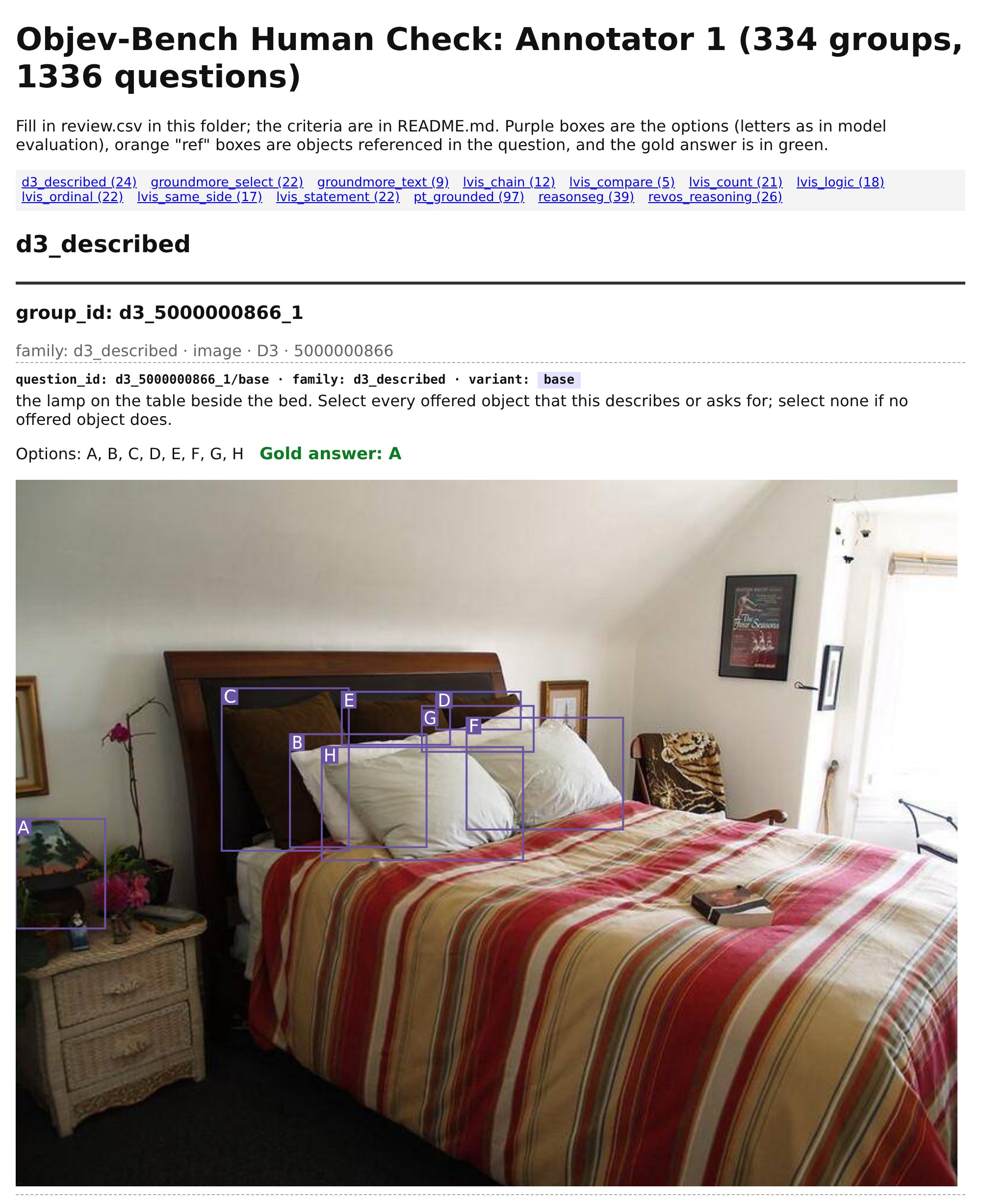}\hfill
\includegraphics[height=5.4cm]{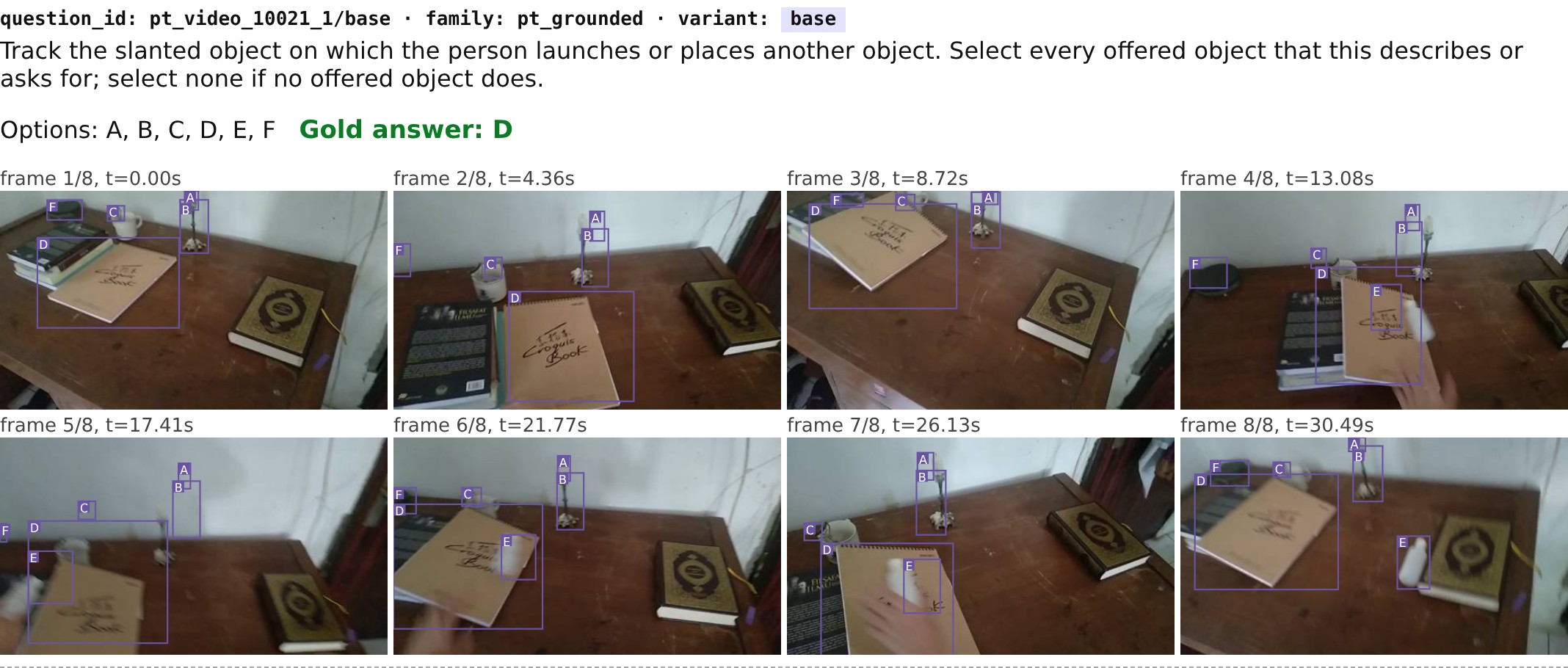}
\caption{Human-Check Review Page. (a) Top of one annotator's page, with the family index and an image question; (b) a video question shown on 8 frames sampled over the clip. Options are purple boxes labelled with the letters used in evaluation, objects referenced in the question are orange ``ref'' boxes, and the gold answer is printed in green. Interface text is shown in English (annotators used a Chinese version). Annotators record correct, wrong (with a correction) or ambiguous per question in an accompanying sheet.}
\label{fig:review_page}
\end{figure*}
\noindent\textbf{Human Check.}
\label{sec:supp_human}
Annotators who did not build the benchmark judged the gold answer of every built question from the rendered image or video frames (\Cref{fig:review_page}), as correct, wrong (with a correction) or ambiguous, following a written guide. Four of them covered all 6,526 dev and all 14,471 test questions, and two more covered 4,185 to 4,357 and 528 to 535 questions. Over the four complete annotators, raw pairwise agreement is 78.8\% and 77.3\% and Gwet's AC1 is 0.76 and 0.74.
The release keeps a question only when more than half of its annotators judge its gold answer correct: 5,783 dev (88.6\%) and 12,321 test questions (85.1\%). Of the 743 and 2,150 removed, a majority judges the answer wrong for 164 and 462, and the others have no majority verdict (568 and 1,654) or are judged ambiguous. The rejected test answers concentrate in one generator: 340 of the 462 are Perception Test questions, 238 of them remove-target variants in which annotators found that another offered object still fits the question, mostly a second identical object in an occlusion game or a second container, which the source annotation does not mark. Ordinal (56) and counting (28) questions account for most of the rest, and counting is the family with the fewest kept questions, 68 and 65\%. A group keeps its remaining questions and is dropped when none remains. Three further annotators then reviewed every kept question, including the 1,793 dev and 3,776 test questions that a first-round annotator had not judged correct, and judged no kept gold answer wrong or ambiguous. A gold answer counts as correct only when every selected option fits the question and no other offered option does, so each annotator checked every offered option, not only the selected ones. Removed questions are harder for models as well: Objev-4B answers 44.8\% of the removed test questions exactly against 64.6\% of the kept ones, so the release is easier than the built set, and absolute numbers on the two are not comparable. All results in this paper are on the release.
Quantifiers range over the offered options: a remove-target variant deletes the correct instances from the options, not from the image, and its gold answer is that no offered option is correct.
Objev-Bench train, dev and test come from the same generators and differ in source media; Perception Test and D$^3$ are the two families without a training counterpart.
Ten of the 75 ReVOS source videos come from MOSE, the footage source of MeViS; they are kept in the unfiltered results and removed in the filtered one.

\begin{table*}[t]
\centering
\caption{Objev-Bench Exact by Distance from Training. Objev-Bench dev, with paired differences and their 95\% intervals over source media.}
\vspace{-2mm}
\renewcommand{\arraystretch}{1.1}
\small
\begin{fittab}{\textwidth}{l|c|cc|cc|c|c}
\toprule
\hdrow & & \multicolumn{2}{c|}{Human-written} & \multicolumn{2}{c|}{Template} & & \\
\hdrow \multirow{-2}{*}{System} & \multirow{-2}{*}{All} & Unseen fam. & Seen fam. & Novel comb. & Seen comb. & \multirow{-2}{*}{Macro} & \multirow{-2}{*}{Cons.} \\
\dblrule
Qwen3.8-27B, zero-shot & 34.8 & 33.7 & 45.7 & 35.7 & 23.2 & 33.2 & 59.5 \\
Generation LoRA, marks & 65.6 & 51.5 & 79.9 & 76.4 & 71.8 & 70.1 & 81.4 \\
Marks & 63.2 & 50.1 & 76.8 & 73.6 & 68.2 & 69.0 & 81.9 \\
Text boxes & 67.2 & 51.0 & 78.9 & 81.1 & 79.7 & 75.1 & 85.1 \\
Tokens & 67.0 & 53.1 & 78.4 & 78.6 & 75.8 & 72.7 & 84.6 \\
Hybrid & 71.5 & 57.2 & 80.6 & 86.3 & 83.2 & 78.3 & 86.5 \\
Hybrid, 9B & 74.0 & 60.6 & 82.6 & 88.5 & 84.6 & 79.6 & 87.5 \\
Objev-0.8B & 59.5 & 40.5 & 74.2 & 77.3 & 72.1 & 67.5 & 80.1 \\
Objev-4B & 71.7 & 55.6 & 83.7 & 85.7 & 83.3 & 77.9 & 87.1 \\
\midrule
Hybrid $-$ text boxes & \makecell{$+4.3$ \\ \scriptsize[$+2.8$, $+5.7$]} & \makecell{$+6.2$ \\ \scriptsize[$+3.9$, $+8.7$]} & \makecell{$+1.7$ \\ \scriptsize[$-0.8$, $+4.1$]} & \makecell{$+5.3$ \\ \scriptsize[$+0.2$, $+10.4$]} & \makecell{$+3.6$ \\ \scriptsize[$+0.9$, $+6.1$]} & \makecell{$+3.2$ \\ \scriptsize[$+1.4$, $+5.0$]} & \makecell{$+1.3$ \\ \scriptsize[$-0.1$, $+2.9$]} \\
Hybrid $-$ marks & \makecell{$+8.4$ \\ \scriptsize[$+6.5$, $+10.1$]} & \makecell{$+7.2$ \\ \scriptsize[$+4.3$, $+9.9$]} & \makecell{$+3.8$ \\ \scriptsize[$+0.6$, $+7.1$]} & \makecell{$+12.7$ \\ \scriptsize[$+6.9$, $+18.8$]} & \makecell{$+15.0$ \\ \scriptsize[$+11.4$, $+18.6$]} & \makecell{$+9.3$ \\ \scriptsize[$+7.1$, $+11.7$]} & \makecell{$+4.5$ \\ \scriptsize[$+2.7$, $+6.5$]} \\
Hybrid $-$ generation & \makecell{$+5.9$ \\ \scriptsize[$+3.8$, $+7.9$]} & \makecell{$+5.8$ \\ \scriptsize[$+2.3$, $+9.7$]} & \makecell{$+0.7$ \\ \scriptsize[$-2.7$, $+3.8$]} & \makecell{$+9.9$ \\ \scriptsize[$+4.3$, $+16.1$]} & \makecell{$+11.4$ \\ \scriptsize[$+8.1$, $+14.9$]} & \makecell{$+8.2$ \\ \scriptsize[$+6.3$, $+10.2$]} & \makecell{$+5.1$ \\ \scriptsize[$+3.1$, $+7.1$]} \\
\bottomrule
\end{fittab}
\label{tab:objev_bench_generalization}
\end{table*}

\begin{table*}[t]
\centering
\caption{Further Objev-Bench Results. Other inputs of the models in \Cref{tab:objev_bench} and the representation study of \Cref{sec:exp_ablation}, trained on Objev-Bench alone from Qwen3.5 or Imajev-4B, with the columns of \Cref{tab:objev_bench}.}
\vspace{-2mm}
\renewcommand{\arraystretch}{1.0}
\footnotesize
\begin{fittab}{\textwidth}{l|c|c|l|cc|cc|cc}
\toprule
\hdrow & & & & \multicolumn{2}{c|}{Dev} & \multicolumn{2}{c|}{Test} & \multicolumn{2}{c}{Latency} \\
\hdrow \multirow{-2}{*}{Model} & \multirow{-2}{*}{Params} & \multirow{-2}{*}{Readout} & \multirow{-2}{*}{Input} & Exact & Group & Exact & Group & Image & Video \\
\dblrule
\multicolumn{10}{l}{\emph{Zero-shot vision-language models, other inputs}} \\
\midrule
Qwen3-VL-4B & 4B & Generation & Text boxes & 28.0 & 4.8 & 21.9 & 2.8 & 77 & 258 \\
Qwen3.5-9B & 9B & Generation & Marks & 33.2 & 5.0 & 27.4 & 2.9 & 166 & 355 \\
Qwen3-VL-2B & 2B & Generation & Marks & 12.2 & 1.0 & 9.1 & 0.9 & 133 & 280 \\
Qwen3.5-4B & 4B & Generation & Marks & 32.5 & 3.0 & 29.2 & 2.5 & 162 & 322 \\
Mistral-Small-3.2 & 24B & Generation & Marks & 13.1 & 0.3 & 10.8 & 0.9 & 128 & 559 \\
Qwen3-VL-32B & 32B & Generation & Marks & 39.7 & 9.4 & 33.6 & 7.3 & 158 & 501 \\
\midrule
\multicolumn{10}{l}{\emph{Generation trained on Objev-Bench alone}} \\
\midrule
Qwen3.5-4B & 4B & Generation & Hybrid & 71.7 & 46.5 & 66.7 & 40.6 & 205 & 428 \\
Qwen3.5-4B & 4B & Generation & Marks & 65.6 & 38.0 & 64.8 & 34.6 & 209 & 420 \\
Qwen3.5-4B & 4B & Generation & Text boxes & 67.9 & 41.2 & 61.0 & 34.5 & 210 & 434 \\
\midrule
\multicolumn{10}{l}{\emph{Question layout trained on Objev-Bench alone}} \\
\midrule
Qwen3.5-4B & 4B & Question & Marks & 62.4 & 36.3 & 59.4 & 30.9 & 86 & 277 \\
Qwen3.5-4B & 4B & Question & Text boxes & 64.3 & 38.2 & 59.8 & 35.2 & 86 & 266 \\
Qwen3.5-4B & 4B & Question & Hybrid & 69.0 & 44.2 & 63.5 & 39.4 & 88 & 266 \\
Imajev-4B & 4B & Question & Marks & 63.2 & 36.8 & 56.5 & 28.9 & 86 & 279 \\
Imajev-4B & 4B & Question & Text boxes & 67.2 & 41.8 & 59.6 & 34.3 & 86 & 266 \\
Imajev-4B & 4B & Question & Tokens & 67.0 & 40.4 & 58.7 & 35.4 & \textbf{81} & \textbf{260} \\
Imajev-4B & 4B & Question & Hybrid & 71.5 & 47.5 & 65.9 & 41.1 & 88 & 269 \\
Qwen3.5-9B & 9B & Question & Text boxes & 70.7 & 47.2 & 63.0 & 38.5 & 104 & 313 \\
Qwen3.5-9B & 9B & Question & Hybrid & \textbf{74.0} & \textbf{49.9} & \textbf{68.6} & \textbf{44.7} & 106 & 312 \\
\bottomrule
\end{fittab}
\label{tab:objev_bench_more}
\end{table*}

\noindent\textbf{Annotation Filter.}
\begin{table*}[t]
\centering
\caption{Objev-Bench Dev Before and After the Annotation Filter. Exact and Group in percent, with paired differences in Exact and their 95\% intervals over source media in the lower block, computed before rounding.}
\vspace{-2mm}
\renewcommand{\arraystretch}{1.0}
\footnotesize
\begin{fittab}{0.8\textwidth}{l|c|l|cc|cc}
\toprule
\hdrow & & & \multicolumn{2}{c|}{Unfiltered} & \multicolumn{2}{c}{Filtered} \\
\hdrow \multirow{-2}{*}{Model} & \multirow{-2}{*}{Readout} & \multirow{-2}{*}{Input} & Exact & Group & Exact & Group \\
\dblrule
Qwen3.5-4B &  &  & 30.1 & 3.0 & 32.5 & 3.0 \\
Qwen3.5-9B &  &  & 30.8 & 4.7 & 33.2 & 5.0 \\
 &  & \multirow{-3}{*}{Marks} & 33.2 & 5.9 & 34.8 & 6.6 \\
\multirow{-2}{*}{Qwen3.8-27B} & \multirow{-4}{*}{ZS} & Text boxes & 34.5 & 6.5 & 36.2 & 7.1 \\
\midrule
 &  & Marks & 65.4 & 37.3 & 65.6 & 38.0 \\
 &  & Text boxes & 68.0 & 41.4 & 67.9 & 41.2 \\
 & \multirow{-3}{*}{Generation} & Hybrid & 71.6 & 46.2 & 71.7 & 46.5 \\
 &  & Marks & 62.2 & 35.2 & 62.4 & 36.3 \\
 &  & Text boxes & 64.9 & 38.9 & 64.3 & 38.2 \\
\multirow{-6}{*}{Qwen3.5-4B} & \multirow{-3}{*}{Question} & Hybrid & 69.4 & 44.5 & 69.0 & 44.2 \\
\midrule
 &  & Text boxes & 67.3 & 41.7 & 67.2 & 41.8 \\
 &  & Marks & 63.0 & 35.9 & 63.2 & 36.8 \\
\multirow{-3}{*}{Imajev-4B} & \multirow{-3}{*}{Question} & Tokens & 66.5 & 39.8 & 67.0 & 40.4 \\
\midrule
Imajev-4B &  & Hybrid & 71.6 & 47.7 & 71.5 & 47.5 \\
 &  & Text boxes & 70.5 & 46.0 & 70.7 & 47.2 \\
\multirow{-2}{*}{Qwen3.5-9B} & \multirow{-3}{*}{Question} & Hybrid & 73.9 & 49.7 & 74.0 & 49.9 \\
\midrule
Objev-0.8B &  &  & 59.3 & 32.5 & 59.5 & 33.6 \\
Objev-4B &  &  & 71.7 & 49.1 & 71.7 & 49.1 \\
Objev-9B &  &  & 73.4 & 50.7 & 73.5 & 51.6 \\
Objev-4B, ensemble &  &  & 72.5 & 52.8 & 72.7 & 53.3 \\
Objev-9B, ensemble & \multirow{-5}{*}{Question} & \multirow{-5}{*}{Hybrid} & 75.1 & 54.3 & 75.3 & 54.8 \\
\midrule
 &  & Text boxes & 68.8 & 43.3 & 68.9 & 43.8 \\
 & \multirow{-2}{*}{Question} & Tokens & 67.8 & 43.4 & 68.5 & 44.8 \\
 &  & Hybrid & 70.8 & 47.1 & 70.8 & 47.3 \\
 & \multirow{-2}{*}{After list} & Tokens & 67.5 & 43.8 & 67.7 & 44.1 \\
\multirow{-5}{*}{Qwen3.5-4B} & Generation & Hybrid & 70.4 & 46.7 & 70.0 & 46.5 \\
\midrule
\multicolumn{3}{l|}{Tokens $-$ marks, Imajev-4B init.} & \multicolumn{2}{c|}{$+3.5$ [$+1.9$, $+5.2$]} & \multicolumn{2}{c}{$+3.8$ [$+2.0$, $+5.7$]} \\
\multicolumn{3}{l|}{Tokens $-$ text boxes} & \multicolumn{2}{c|}{$-0.8$ [$-2.2$, $+0.8$]} & \multicolumn{2}{c}{$-0.3$ [$-2.0$, $+1.5$]} \\
\multicolumn{3}{l|}{Tokens question $-$ marks generation (LoRA)} & \multicolumn{2}{c|}{$+1.1$ [$-0.8$, $+3.0$]} & \multicolumn{2}{c}{$+1.3$ [$-0.8$, $+3.5$]} \\
\multicolumn{3}{l|}{Hybrid $-$ text boxes, 4B} & \multicolumn{2}{c|}{$+4.4$ [$+3.1$, $+5.6$]} & \multicolumn{2}{c}{$+4.3$ [$+2.8$, $+5.7$]} \\
\multicolumn{3}{l|}{Hybrid $-$ text boxes, 9B} & \multicolumn{2}{c|}{$+3.4$ [$+2.1$, $+4.7$]} & \multicolumn{2}{c}{$+3.2$ [$+1.8$, $+4.7$]} \\
\multicolumn{3}{l|}{Hybrid, 9B $-$ 4B} & \multicolumn{2}{c|}{$+2.3$ [$+0.9$, $+3.7$]} & \multicolumn{2}{c}{$+2.4$ [$+0.9$, $+4.0$]} \\
\multicolumn{3}{l|}{Objev-4B $-$ hybrid, 4B} & \multicolumn{2}{c|}{$+0.0$ [$-1.5$, $+1.6$]} & \multicolumn{2}{c}{$+0.1$ [$-1.6$, $+2.0$]} \\
\multicolumn{3}{l|}{Objev-9B $-$ Objev-4B} & \multicolumn{2}{c|}{$+1.7$ [$+0.3$, $+3.1$]} & \multicolumn{2}{c}{$+1.8$ [$+0.3$, $+3.4$]} \\
\multicolumn{3}{l|}{Objev-4B, ensemble $-$ Objev-4B} & \multicolumn{2}{c|}{$+0.9$ [$-0.1$, $+1.9$]} & \multicolumn{2}{c}{$+1.0$ [$-0.1$, $+2.2$]} \\
\multicolumn{3}{l|}{Objev-9B, ensemble $-$ Objev-9B} & \multicolumn{2}{c|}{$+1.7$ [$+0.9$, $+2.8$]} & \multicolumn{2}{c}{$+1.7$ [$+0.8$, $+2.9$]} \\
\multicolumn{3}{l|}{Objev-4B $-$ all-task text boxes} & \multicolumn{2}{c|}{$+2.8$ [$+1.6$, $+4.1$]} & \multicolumn{2}{c}{$+2.8$ [$+1.4$, $+4.1$]} \\
\multicolumn{3}{l|}{Objev-4B $-$ all-task tokens} & \multicolumn{2}{c|}{$+3.9$ [$+2.6$, $+5.2$]} & \multicolumn{2}{c}{$+3.2$ [$+1.7$, $+4.5$]} \\
\multicolumn{3}{l|}{Objev-4B $-$ all-task after-list readout} & \multicolumn{2}{c|}{$+0.8$ [$-0.4$, $+1.9$]} & \multicolumn{2}{c}{$+0.9$ [$-0.5$, $+2.1$]} \\
\multicolumn{3}{l|}{Objev-4B $-$ all-task RAS-style} & \multicolumn{2}{c|}{$+4.2$ [$+2.9$, $+5.6$]} & \multicolumn{2}{c}{$+4.0$ [$+2.6$, $+5.5$]} \\
\multicolumn{3}{l|}{Objev-4B $-$ all-task generation} & \multicolumn{2}{c|}{$+1.3$ [$-0.1$, $+2.6$]} & \multicolumn{2}{c}{$+1.7$ [$+0.2$, $+3.1$]} \\
\multicolumn{3}{l|}{Objev-4B, ensemble $-$ all-task generation} & \multicolumn{2}{c|}{$+2.1$ [$+0.7$, $+3.6$]} & \multicolumn{2}{c}{$+2.7$ [$+1.1$, $+4.3$]} \\
\multicolumn{3}{l|}{Hybrid $-$ tokens, 4B} & \multicolumn{2}{c|}{$+5.2$ [$+3.8$, $+6.5$]} & \multicolumn{2}{c}{$+4.6$ [$+3.0$, $+5.9$]} \\
\multicolumn{3}{l|}{Hybrid $-$ marks, 4B} & \multicolumn{2}{c|}{$+8.6$ [$+7.1$, $+10.4$]} & \multicolumn{2}{c}{$+8.4$ [$+6.5$, $+10.1$]} \\
\multicolumn{3}{l|}{Hybrid question $-$ marks generation (LoRA)} & \multicolumn{2}{c|}{$+6.2$ [$+4.4$, $+8.1$]} & \multicolumn{2}{c}{$+5.9$ [$+3.8$, $+7.9$]} \\
\multicolumn{3}{l|}{Hybrid question $-$ hybrid generation, Qwen3.5-4B} & \multicolumn{2}{c|}{$-2.2$ [$-3.6$, $-0.8$]} & \multicolumn{2}{c}{$-2.7$ [$-4.2$, $-1.3$]} \\
\bottomrule
\end{fittab}
\label{tab:objev_bench_filtered}
\end{table*}

The programs of the main release are not restricted to exhaustively annotated LVIS categories, so \Cref{tab:objev_bench_filtered} repeats every result on a filtered subset built from LVIS metadata alone, and no model output enters the filter. Its model, readout and input columns follow \Cref{tab:objev_bench,tab:objev_bench_more}.
A category is \emph{involved} in a question when membership in it decides the answer: the queried category for ordinal and logic questions, both compared categories for size comparison, both categories of a chained program, the category of every offered region for counting, the category of the second reference for same-side questions, and the category of every option for statement verification.
A question passes when no involved category is listed as not exhaustively annotated for the image in \texttt{not\_exhaustive\_category\_ids}, every involved category is annotated in the image or listed among its verified negatives, and no offered or marked region overlaps (box IoU at least 0.5) an annotation of an involved category other than its own label.
A group is kept when all its questions pass. In dev this keeps 368 of the 598 LVIS groups; by family, 34 of 75 chained, 17 of 32 size, 46 of 93 counting, 73 of 100 logic, 67 of 100 ordinal, 66 of 99 same-side and 65 of 99 statement groups.
The 14 ReVOS groups from MOSE-origin videos are removed as well, and the other families are unchanged, giving 1,346 of 1,590 groups and 4,871 of 5,783 questions.
Every model of \Cref{tab:objev_bench,tab:objev_bench_more} is scored with and without the filter; the order by Exact changes only between systems at most 0.3 points apart without the filter, and every paired difference in the lower block of \Cref{tab:objev_bench_filtered} keeps its sign.
The filter is conservative about annotation completeness and says nothing about wording, which is what the manual check covers.

\noindent\textbf{Distance from Training.}
\Cref{tab:objev_bench_generalization} splits the filtered dev by how far a question is from Objev-Bench train, from the predictions of \Cref{tab:objev_bench,tab:objev_bench_more}.
Its Unseen fam. and Seen fam. columns hold the human-written questions of families without and with training questions, Novel comb. the template questions whose categories are combined in a way never used in the Objev-Bench training set, and Seen comb. the other 1,097 template questions.
Macro is the mean over the 13 families, and Cons. is, over groups whose base question is correct, the share of their other questions that are correct.
All decision models start from Imajev-4B except the 9B rows, and the generation LoRA starts from Qwen3.5-4B.
Of the 3,452 human-written questions, the 2,093 of Perception Test and D$^3$ belong to families with no training questions, and none of the other 1,359 has its text in the Objev-Bench training set.
Of the 1,419 template questions, 322 combine categories in a way never used in training, and at most 18 questions of the unfiltered dev use a program structure absent from training; operators and templates are shared, so this tests new compositions of seen concepts, not new operators.
Hybrid leads text boxes on unseen families ($+6.2$ [3.9, 8.7]) and on novel combinations ($+5.3$ [0.2, 10.4]) at least as much as overall ($+4.3$), and leads only by $+1.7$ [$-$0.8, 4.1] on the human-written questions of seen families, where all trained models from 4B up are between 76.8 and 83.7.
Over groups whose base question is answered correctly, hybrid answers 86.5\% of the other questions, against 85.1\% for text boxes, 81.9\% for marks and 81.4\% for the generation LoRA (column Cons.; each model over its own groups); over the groups whose base question both hybrid and text boxes answer, the two reach 88.5\% and 86.5\% ($+1.9$ [0.6, 3.5]).

\noindent\textbf{Format Validity of the Generative Rows.}
A generated answer is well formed when the whole output is ``none'' or a comma-separated list of distinct offered letters (one letter for text-option questions).
The rates are 99.90\% for Qwen3.5-4B, 100\% for Qwen3.5-9B and 87.15\% for Qwen3.8-27B, whose other outputs are explanatory text cut at the 64-token limit; the fine-tuned Qwen3.5-4B LoRA is at 99.96\%.
Exact accuracy on well-formed answers alone is 32.45, 33.18 and 37.29\%, against 32.46, 33.18 and 34.80\% on all questions.
The 27B model answers ``none'' to 58.8\% of the questions, which is consistent with its exact accuracy coinciding with the always-empty shortcut on several question families.
Across further zero-shot models and prompts, exact accuracy stays far below the trained controls (Exact / Group): with text boxes instead of marks Qwen3.5-4B reaches 29.2 / 2.5, Qwen3.5-9B 28.6 / 3.5 and Qwen3.8-27B 36.2 / 7.1; Qwen3-VL-4B reaches 28.7 / 3.6 with marks and 28.0 / 4.8 with text boxes, Qwen3-VL-2B 12.2 / 1.0 and 10.8 / 1.2, and Mistral-Small-3.2-24B 13.1 / 0.3 and 9.5 / 0.7.
The geometry-only and text-only shortcut baselines are logistic regressions, cross-validated over source media, that see the box geometry of options and references or the words of the question and text options.
ReasonSeg test and D$^3$ images appear both in Objev-Bench and in their official evaluations of \Cref{tab:broad,tab:unified_multi}.

\noindent\textbf{Hybrid Instances and Long Descriptions.}
\begin{table}[t]
\centering
\caption{Long Descriptions on the Objev-Caption Test Half. 639 groups and 2,497 questions on 290 images, with ms the median per question on an H100. Only the Objev rows were trained on this task.}
\vspace{-2mm}
\renewcommand{\arraystretch}{1.1}
\small
\begin{fittab}{0.7\linewidth}{l|l|cc|c}
\toprule
\hdrow Training & System & Exact & Group & ms \\
\dblrule
 & Qwen3.5-9B & 38.6 & 20.2 & -- \\
\multirow{-2}{*}{Zero-shot, generation} & Qwen3.8-27B & 50.4 & 26.0 & 160 \\
\midrule
 & Imajev-4B, text boxes & 75.8 & 50.7 & 84 \\
 & Imajev-4B, object tokens & 77.9 & 55.1 & 78 \\
 & Imajev-4B, hybrid & 81.8 & 59.8 & 86 \\
\multirow{-4}{*}{Objev-Bench train} & Qwen3.5-9B, hybrid & 81.5 & 62.3 & 105 \\
\midrule
 & Objev-0.8B & 94.0 & 86.9 & 60 \\
 & Objev-4B & 97.2 & 93.9 & 89 \\
\multirow{-3}{*}{All tasks} & Objev-9B & 99.2 & 97.7 & 104 \\
\bottomrule
\end{fittab}
\label{tab:caption}
\end{table}

In \Cref{tab:caption}, the zero-shot rows generate their answer and the Objev-Bench train rows are the Objev-Bench models of \Cref{tab:objev_bench_more}.
On Objev-Bench, 9B minus 4B is $+2.4$ [0.9, 4.0] for hybrid and $+3.5$ [1.7, 5.1] for text boxes; the other paired differences of these models are in \Cref{sec:exp_bench}.
Median latency per image and per video question is 86 and 279\,ms for marks, 86 and 266 for text boxes, 81 and 260 for object tokens and 88 and 269 for hybrid on Imajev-4B, and 104 and 313 for text boxes and 106 and 312 for hybrid on Qwen3.5-9B.
The Objev-Caption test set uses human sentences only and has 943 groups (4,013 questions) that give a description, 32.8 words on average, and ask for the instance among the offered regions, with reorder, change-question, remove-target and add-negative variants, and 333 groups (999 questions) that give an instance and ask for its description among four, with reorder and change-reference variants.
Its images belong to RefCOCO-family validation or test splits and to no training split. Of its 530 images, 240 also lie in a selection split and are dropped, so its test half keeps 639 of the 1,276 groups on 290 images and there is no development half. Each description joins the human referring sentences written for one instance, so the task tests retrieval with long descriptions and is not evidence of following long instructions. Its 8,886 training groups are part of the Objev training set, so in \Cref{tab:caption} only the Objev rows were trained on this task.
On the complete test set, shortcut probes reach at most 24.0\% exact accuracy on the first family and 26.4\% on the second.
On its test half, hybrid minus text boxes is $+6.0$ [4.0, 8.0], hybrid minus object tokens $+3.9$ [1.7, 6.1], object tokens minus text boxes $+2.1$ [$-$0.2, 4.4] and 9B hybrid minus 4B hybrid $-0.4$ [$-$3.0, 2.3].

\noindent\textbf{Richer Instance Features.}
\begin{table*}[t]
\centering
\caption{Representation, Video Pooling and Readout Variants of the Hybrid Model. All rows are trained from Imajev-4B on the Objev-Bench and Objev-Caption training questions and scored on Objev-Bench dev and the Objev-Caption test half, and $\Delta$ is Objev-Bench Exact minus hybrid.}
\vspace{-2mm}
\renewcommand{\arraystretch}{1.1}
\small
\begin{fittab}{\textwidth}{l|cc|ccc|c|c}
\toprule
\hdrow & \multicolumn{2}{c|}{Image / video} & \multicolumn{3}{c|}{Objev-Bench} & Objev-Caption & \\
\hdrow \multirow{-2}{*}{Variant} & Tokens & ms & Exact / Group & Image & Video & Exact / Group & \multirow{-2}{*}{$\Delta$} \\
\dblrule
Text boxes & 1451 / 2783 & 86 / 266 & 67.5 / 41.9 & 76.1 & 60.4 & 96.3 / 92.2 & $-5.2$ [$-6.9$, $-3.5$] \\
\midrule
Hybrid & 1497 / 2814 & 87 / 270 & 72.7 / 49.0 & 79.7 & 66.9 & 96.2 / 91.5 & -- \\
Four tokens & 1524 / 2833 & 89 / 272 & 72.6 / 49.5 & 79.8 & 66.6 & 96.7 / 93.1 & $-0.1$ [$-1.2$, $+0.9$] \\
Four tokens, crop features & 1524 / 2833 & 102 / 288 & 71.5 / 47.7 & 78.7 & 65.6 & 97.2 / 93.7 & $-1.2$ [$-2.4$, $+0.0$] \\
Four tokens, pruned visual tokens & 1439 / 1329 & 87 / 235 & 66.9 / 43.5 & 78.6 & 57.2 & 96.4 / 91.7 & $-5.8$ [$-7.4$, $-4.3$] \\
\midrule
Middle frames pooled $2{\times}2$ & 1497 / 1859 & 88 / 249 & 70.5 / 46.0 & 78.6 & 63.8 & 97.0 / 93.6 & $-2.2$ [$-3.4$, $-1.0$] \\
Middle frames pooled $3{\times}3$ & 1497 / 1669 & 88 / 238 & 70.0 / 45.7 & 78.9 & 62.7 & 96.5 / 92.3 & $-2.6$ [$-3.9$, $-1.4$] \\
\midrule
Compact at the options, new head & 674 / 2171 & 77 / 242 & 65.9 / 40.6 & 70.4 & 62.2 & 96.5 / 92.5 & $-6.8$ [$-8.4$, $-5.3$] \\
Compact at the options, native codes & 674 / 2171 & 76 / 243 & 65.4 / 39.7 & 70.1 & 61.5 & 96.4 / 93.1 & $-7.3$ [$-8.8$, $-5.8$] \\
Compact after the option list, new head & 766 / 2246 & 76 / 242 & 71.6 / 49.1 & 79.1 & 65.4 & 97.1 / 93.9 & $-1.1$ [$-2.4$, $+0.0$] \\
\bottomrule
\end{fittab}
\label{tab:objtoken_variants}
\end{table*}

\Cref{tab:objtoken_variants} retrains text boxes and hybrid together with eight variants on the Objev-Bench training set plus the Objev-Caption training questions.
On Objev-Bench, four tokens per instance differ from hybrid by $-0.1$ [$-$1.2, 0.9], adding crop features to four tokens costs 1.1 [0.0, 2.1], and the crop variant exceeds text boxes by 4.0 [2.5, 5.6]; pruning visual tokens costs 5.7 [4.2, 7.2] points against four tokens and 9.4 on videos.
Pooling the middle video frames into $2{\times}2$ or $3{\times}3$ block means shortens video sequences from 2,814 to 1,859 or 1,669 tokens but costs 2.2 [1.0, 3.4] or 2.6 [1.4, 3.9] points overall and 3.1 or 4.2 on videos.
The readout after the option list writes one line per option (label, object token and a decision mark) once all options are listed and reads them with a new binary head; against hybrid it is significantly lower on GroundMoRe text questions ($-9.4$ [$-$16.4, $-$2.4]) and ordinal questions ($-3.6$ [$-$6.5, $-$0.7]).
Reading at the option tokens themselves loses 6.8 points with a new head and 7.3 with the native codes because, under causal attention, an option cannot see the options after it: counting drops by 40.9 and 41.5 and ordinal questions by 31.8 and 29.5 points.
Under this recipe, the tested four-token and crop-feature variants do not improve exact accuracy over hybrid instances, and the two ways of shortening the sequence that we tried lose accuracy; the compact readout after the option list is the exception (\Cref{sec:exp_speed}).
With its training questions included, the Objev-Caption test set no longer separates the representations: all reach 96.2 to 97.2\% exact accuracy, against 75.8 to 81.8\% in the transfer setting of \Cref{tab:caption}.

\begin{table}[t]
\centering
\caption{Objev-Bench Test by Modality. 3,453 groups and 12,321 questions on 525 LVIS images and 1,072 Perception Test videos unused by any other split, built after the representation was chosen on dev. No PT train leaves out Perception Test train videos.}
\vspace{-2mm}
\renewcommand{\arraystretch}{1.1}
\small
\begin{fittab}{0.8\linewidth}{l|l|cc|ccc}
\toprule
\hdrow & & \multicolumn{2}{c|}{All} & Image & Video & No PT train \\
\hdrow \multirow{-2}{*}{Training} & \multirow{-2}{*}{Model} & Exact & Group & Exact & Exact & Exact \\
\dblrule
 & Marks, question & 56.5 & 28.9 & 69.3 & 48.6 & 57.6 \\
 & Text boxes, question & 59.6 & 34.3 & 79.5 & 47.3 & 61.9 \\
 & Tokens, question & 58.7 & 35.4 & 76.2 & 47.7 & 60.7 \\
\multirow{-4}{*}{Objev-Bench} & Hybrid, question & 65.9 & 41.1 & 82.2 & 55.8 & 67.9 \\
\midrule
 & Objev-0.8B & 52.0 & 26.2 & 69.2 & 41.2 & 53.8 \\
\multirow{-2}{*}{All tasks} & Objev-4B & 64.6 & 40.1 & 81.6 & 54.1 & 66.6 \\
\midrule
\multirow{-1}{*}{Objev-Bench} & Hybrid, generation & 66.7 & 40.6 & 83.8 & 56.1 & 68.6 \\
\bottomrule
\end{fittab}
\label{tab:fresh_holdout}
\end{table}

\noindent\textbf{Objev-Bench Test.}
After the instance representation and the training recipe were chosen on dev (\Cref{sec:bench}), we built the test split with the same generators on media that no other split of this work uses (\Cref{tab:fresh_holdout}).
Its sources are LVIS v1 val images and Perception Test valid and train videos. A medium is new if no training set, Objev-Bench dev, pilot, referring evaluation or evaluation split of another benchmark contains its COCO or Perception Test id. No training set of this work uses Perception Test train, and the table also reports the set without it.
A 64-bit DCT perceptual hash of each image, and of three key frames of each video, is compared with the 191,599 images and videos in our data at a Hamming distance of at most 4. It finds 9 near duplicates, among them two COCO images renamed in MaskGroups-HQ, and their 20 groups are removed.
A separate script recomputes every gold answer from the LVIS val annotations or the Perception Test source answers without calling the generator. It also checks that no-target questions have empty answers and that each variant keeps or changes the base answer as it should. None of the 14,597 questions before the checks disagrees, and the script detects all 100 gold answers we corrupted on purpose.
No deciding comparison falls within the near-tie thresholds of the generator, and 13 Perception Test groups whose two gold boxes overlap at IoU 0.5 or more are removed. The annotation-only filter keeps 3,543 of 4,429 built groups and the checks keep 3,511. These two checks remove 32 groups, one of them for both reasons, and the human check of \Cref{sec:supp_human} leaves 3,453 groups.
Text-only and geometry-only classifiers, cross-validated over source media, reach 20 to 27\% exact per family, at most 2.2 points above always answering empty; statement has no empty answers, and both stay below its most frequent answer.
Eight of the 13 families have new media. The other five have none, since every eligible ReasonSeg test query, D$^3$ image, ReVOS valid video and GroundMoRe test clip was already tried for Objev-Bench dev and their other splits are training or selection data.
Only 778 new LVIS images show eight or more instances, so an image carries up to seven groups, one per program family, instead of two. All intervals resample source media, so the groups of one image are drawn together.

\Cref{sec:exp_bench} gives the exact lead of hybrid on this set. Its group lead over text boxes is 6.8 [5.3, 8.3], its exact lead without Perception Test train 6.0 [5.0, 7.2], and tokens alone are 0.9 below text boxes.
Against the hybrid model trained on Objev-Bench alone, Objev-4B is $-1.3$ [$-2.3$, $-0.3$], and $-0.6$ [$-1.7$, 0.6] on images. That model, initialized from Imajev-4B, shows no detected difference from the hybrid generation LoRA from Qwen3.5-4B, $-0.8$ [$-$1.8, 0.1], which is 2.1 above Objev-4B.
Objev-9B answers 69.5\% of the questions, $+4.9$ [3.9, 5.8] over Objev-4B, with $+1.9$ [0.5, 3.1] on images and $+6.7$ [5.4, 8.1] on videos.

\section{Track Association}
\label{sec:supp_assoc}
\begin{table*}[t]
\centering
\caption{Tracking on DanceTrack Val. Assoc.-tuned is the hybrid model tuned on association questions, and Objev-4B runs in its cascade with the same weight and margin. Calls is the share of frames in which the decision model is asked, and ms/frame the mean association time without the detector, on one H100 for OC-SORT, Deep OC-SORT and both BoT-SORT rows and on one H800 for the other rows, so ms/frame compares only within each GPU.}
\vspace{-2mm}
\renewcommand{\arraystretch}{1.1}
\small
\begin{fittab}{0.9\textwidth}{l|l|cccc|cc}
\toprule
\hdrow Detections & Association & HOTA & AssA & IDF1 & IDSW & Calls (\%) & ms/frame \\
\dblrule
 & IoU matching & 50.5 & 32.5 & 48.0 & 2821 & -- & 0.0 \\
 & ByteTrack & 47.1 & 31.5 & 51.9 & 1932 & -- & 0.6 \\
 & ByteTrack, detection boxes & 52.6 & 35.1 & 52.2 & 2027 & -- & 0.6 \\
 & OC-SORT & 52.3 & 35.5 & 52.0 & 1937 & -- & 1.2 \\
 & Deep OC-SORT, OSNet ReID & 52.6 & 36.0 & 52.2 & 1949 & -- & 13.1 \\
 & BoT-SORT, OSNet ReID & 55.2 & 38.9 & 55.3 & 2200 & -- & 14.4 \\
 & BoT-SORT, OSNet ReID, + assoc.-tuned (cascade) & 55.3 & 38.7 & 56.1 & 1771 & -- & 155.8 \\
 & Assoc.-tuned, every track asked & 55.5 & 39.4 & 55.4 & 1981 & 99.9 & 693.8 \\
 & Assoc.-tuned, cascade & 55.3 & 39.0 & 55.1 & 1955 & 54.6 & 204.6 \\
 & Assoc.-tuned, cascade, batched, merged LoRA & 55.5 & 39.2 & 55.4 & 1969 & 54.6 & 131.0 \\
\multirow{-11}{*}{YOLOX-X} & Objev-4B, cascade, batched, merged LoRA & 55.9 & 39.6 & 56.5 & 1746 & 54.6 & 130.1 \\
\midrule
 & IoU matching & 77.8 & 61.5 & 73.1 & 760 & -- & 0.1 \\
 & ByteTrack & 64.7 & 51.3 & 72.1 & 785 & -- & 0.8 \\
 & ByteTrack, detection boxes & 75.9 & 59.0 & 72.5 & 793 & -- & 0.8 \\
 & Assoc.-tuned, every track asked & 80.1 & 65.1 & 76.4 & 612 & 99.9 & 1371.5 \\
\multirow{-5}{*}{Ground truth} & Assoc.-tuned, cascade & 80.2 & 65.3 & 76.5 & 589 & 46.1 & 485.3 \\
\bottomrule
\end{fittab}
\label{tab:tracking}
\end{table*}

\begin{table}[t]
\centering
\caption{Association Questions on the DanceTrack Test Half. Exact-set accuracy over 312 groups with two frames, by frame gap and on questions without an offered target.}
\vspace{-2mm}
\renewcommand{\arraystretch}{1.1}
\small
\begin{fittab}{0.8\linewidth}{l|l|c|ccc|c}
\toprule
\hdrow & & & \multicolumn{3}{c|}{Frame Gap} & \\
\hdrow \multirow{-2}{*}{Training} & \multirow{-2}{*}{Model} & \multirow{-2}{*}{Exact} & 1--5 & 6--60 & 61--200 & \multirow{-2}{*}{No Target} \\
\dblrule
 & Qwen3.5-4B & 17.3 & 15.1 & 18.3 & 18.6 & 0.0 \\
 & Qwen3.5-9B & 18.9 & 17.3 & 19.6 & 19.9 & 1.0 \\
\multirow{-3}{*}{Zero-shot, marks} & Qwen3.8-27B & 25.7 & 22.4 & 25.6 & 29.2 & 37.2 \\
\midrule
 & Marks & 34.2 & 29.8 & 35.6 & 37.2 & 78.5 \\
 & Text boxes & 44.1 & 58.7 & 32.1 & 41.7 & 75.6 \\
 & Object tokens & 37.9 & 41.3 & 32.1 & 40.4 & 70.8 \\
\multirow{-4}{*}{Objev-Bench train} & Hybrid & 45.6 & 64.4 & 30.8 & 41.7 & 56.1 \\
\midrule
 & Marks & 63.7 & 79.2 & 52.9 & 59.0 & 84.9 \\
 & Text boxes & 70.6 & 92.9 & 58.7 & 60.3 & 83.3 \\
 & Object tokens & 67.3 & 86.2 & 53.5 & 62.2 & 80.4 \\
\multirow{-4}{*}{+ Association train} & Hybrid & 70.8 & 93.3 & 59.0 & 60.3 & 83.7 \\
\midrule
 & Objev-0.8B & 55.9 & 83.7 & 39.4 & 44.6 & 78.5 \\
 & Objev-4B & 66.0 & 88.8 & 52.9 & 56.4 & 83.0 \\
\multirow{-3}{*}{All tasks} & Objev-9B & 68.2 & 91.7 & 55.1 & 57.7 & 89.1 \\
\bottomrule
\end{fittab}
\label{tab:assoc_bench}
\end{table}

\noindent\textbf{Cascade.} We insert the decision model into the first association step of ByteTrack~\cite{zhang2022bytetrack} on DanceTrack~\cite{sun2022dancetrack} with YOLOX-X~\cite{ge2021yolox} detections.
A track is shown at its last observation as the reference instance and up to eight nearby detections of the current frame as options; the yes probability is mixed into the IoU similarity with weight 0.3.
In the \emph{cascade}, IoU and motion resolve unambiguous matches and the model is asked only when the two best overlaps of a track or detection differ by less than 0.2, or the track is lost.
The hybrid Objev-Bench model is trained for 1,500 more updates on association questions from DanceTrack train, and the weight and margin are chosen on five held-out training sequences.
On the 25 validation sequences (\Cref{tab:tracking}) the cascade, with batched questions and merged LoRA, reaches 55.5 HOTA~\cite{luiten2021hota}, 39.2 AssA and 55.4 IDF1.
This tracker model was selected on training sequences only. The all-task Objev models, however, were selected with the association dev half, which comes from 12 of the 25 validation sequences; on the other 13 sequences Objev-4B in the same cascade reaches 59.0 HOTA, 44.4 AssA and 59.4 IDF1, 5.3 HOTA [0.5, 11.4] above ByteTrack with detection-box output (53.7) and 1.1 [$-$1.4, 4.5] above BoT-SORT (58.0), against 3.4 and 0.7 over all 25 sequences.
The association times of \Cref{tab:tracking} are means on one H800, or on one H100 for the BoxMOT trackers, and exclude the detector, which takes 9.8\,ms per frame for YOLOX-X. ByteTrack reports Kalman-filtered boxes and the other rows the matched detection.
It is 8.4 HOTA [6.2, 10.9] above ByteTrack (47.1), but about 5.5 points of this come from reporting the matched detection boxes instead of Kalman-filtered ones: against ByteTrack with the same detection-box output (52.6), association itself gains 3.0 HOTA [0.9, 5.5], 4.1 AssA [1.3, 7.6] and 3.2 IDF1 [0.8, 5.9].
It is 3.2 HOTA [1.2, 5.4] above OC-SORT~\cite{cao2023ocsort} and 2.9 [0.6, 5.1] above Deep OC-SORT~\cite{maggiolino2023deepocsort} with re-identification, and not detectably different from BoT-SORT~\cite{aharon2022botsort} ($+0.3$ [$-$2.2, 2.7]), which takes 14\,ms per frame on an H100 but has 231 [84, 398] more identity switches.
We also put the cascade inside BoT-SORT: its first association keeps the fused IoU and appearance distance, the model is asked under the same conditions as in our ByteTrack cascade (two nearby candidates within a similarity margin, or a lost track, at most eight options), and its yes probability is mixed into the similarity with a weight; margin and weight (0.05 and 0.3) were chosen by HOTA among six settings on the five calibration sequences, where the cascade gained 5.6 HOTA (73.2 against 67.6). On val the gain does not hold: HOTA $+0.1$ [$-$1.5, 1.6], IDF1 $+0.8$ [$-$1.4, 2.7], with 429 [274, 593] fewer identity switches, at 156\,ms per frame on one H100 (\Cref{tab:tracking}).
The cascade asks the model in 54.6\% of the frames and takes 131\,ms per frame on one H800, against 0.6\,ms for ByteTrack.
Objev-4B in the same cascade, with the same weight and margin and no recalibration, reaches 55.9 HOTA, 39.6 AssA and 56.5 IDF1 at 130\,ms per frame. It exceeds ByteTrack with detection-box output by 3.4 HOTA [0.9, 6.2] and 4.3 IDF1 [1.8, 7.3], and shows no detected difference from BoT-SORT, $+0.7$ [$-1.3$, 3.0] HOTA with 454 [271, 649] fewer identity switches, and with the association-tuned model, $+0.4$ [$-1.6$, 2.4].

\noindent\textbf{Protocol.}
DanceTrack~\cite{sun2022dancetrack} val has 25 sequences; detections are the YOLOX-X~\cite{ge2021yolox} model released with the DanceTrack ByteTrack baseline, 9.8\,ms per frame, and all trackers use the same detections and the official TrackEval HOTA and identity metrics.
Our tracker is the official ByteTrack~\cite{zhang2022bytetrack} with the decision model added to its first association step.
A track is shown in the frame of its last observation as the reference instance, the current frame holds up to eight detections whose IoU with the track's predicted box exceeds 0.1 as options, and the yes probability $p$ replaces the IoU similarity $s$ by $(1-w)s+wp$ before Hungarian matching.
The cascade asks only for tracks whose two best overlaps, or whose detection's two best overlaps, differ by less than the margin, and for lost tracks.
Weight $w$ and margin were chosen by HOTA on five DanceTrack train sequences held out from association training, over a grid of $w\in\{0.3,0.5,0.7\}$ and margins $\{0.2,0.4\}$; the chosen pair is $w=0.3$ and margin 0.2.
The reported box of a track is the matched detection.
Intervals are paired bootstrap intervals over the 25 sequences (2,000 draws) that re-aggregate HOTA across sequences.

\noindent\textbf{Results.}
The configuration of the main text, the cascade with batched questions and merged LoRA, reaches 55.5 HOTA, 39.2 AssA, 55.4 IDF1 and 1,969 identity switches at 131\,ms per frame; it exceeds ByteTrack by 8.44 HOTA [6.23, 10.88], ByteTrack with detection-box output by 2.95 HOTA [0.90, 5.46], 4.11 AssA [1.28, 7.58] and 3.20 IDF1 [0.75, 5.91] with $-58$ identity switches [$-$199, 74], and IoU matching by 5.01 HOTA [1.67, 8.40].
Weight and margin were chosen only on the five held-out training sequences.
The rows below refer to the unbatched cascade with unmerged LoRA.
With YOLOX-X detections the cascade exceeds ByteTrack with detection-box output by 2.79 HOTA [0.64, 5.30], 3.91 AssA [0.94, 7.39] and 2.92 IDF1 [0.36, 5.63], with $-0.13$ DetA [$-$0.84, 0.51] and 72 fewer identity switches [$-$205, 47]; asking about every track gives $+2.99$ HOTA [1.00, 5.55].
Against IoU matching the cascade gains 4.84 HOTA [1.51, 8.24], 7.12 IDF1 and 866 fewer identity switches.
ByteTrack's own output, which reports Kalman-filtered boxes, is 5.5 HOTA below the same association reported with detection boxes, so most of the 8.3-point gain over it comes from the box output.
With ground-truth boxes, an oracle whose timings share GPUs, the cascade exceeds ByteTrack with detection-box output by 4.36 HOTA [1.95, 6.89] and IoU matching by 2.41 [$-$0.50, 5.63], and has 589 identity switches against 760 for IoU matching.
The cascade asks the model in 54.6\% of the frames, 2.2 questions per frame on average, and takes a mean of 205\,ms per frame for association; asking about every track takes 694\,ms for 0.2 HOTA more.
Running the questions of a frame as one padded batch with frames decoded on arrival takes 150\,ms at 55.45 HOTA ($+0.11$ [$-$0.03, 0.31] against unbatched).
A model trained and run at $1280{\times}720$ instead of the default resolution reaches 75.9 instead of 70.8\% on the test-half association questions (\Cref{tab:assoc_bench}) but $-1.53$ HOTA [$-$3.29, 0.05] when tracking, against the batched default-resolution tracker.

\begin{table}[t]
\centering
\caption{All-Task Training Set by Source. Media are unique images or videos, Options are mean / maximum per question, Empty is the share of questions with no target, and Candidates is the pool of referring rows, annotated instances (GT) or SAM2 masks alone with no target inserted (SAM2; a row whose target no mask covers at IoU 0.5 uses GT). ReasonSeg repeats each of its 1,326 training expressions eight times, so its 10,608 questions are duplicated exposures. Questions are sampled uniformly with options reshuffled on every draw. The first stage makes 13,400 updates of 32 questions, about one pass over the capped version of this set, and the continuation 2,000 updates, about 0.15 passes.}
\vspace{-2mm}
\renewcommand{\arraystretch}{1.1}
\footnotesize
\begin{fittab}{\linewidth}{l|rrr|cc|c}
\toprule
\hdrow Source & Media & Groups & Questions & Options & Empty & Candidates \\
\dblrule
\multicolumn{7}{l}{\textit{Image referring}} \\
refcoco & 10,705 & 40,000 & 40,000 & 22.4 / 64 & 0.0 & GT+SAM2 \\
refcocoplus & 10,567 & 40,000 & 40,000 & 22.3 / 64 & 0.0 & GT+SAM2 \\
refcocog & 13,212 & 40,000 & 40,000 & 18.8 / 64 & 0.0 & GT+SAM2 \\
grefcoco & 10,844 & 78,665 & 78,665 & 21.4 / 64 & 12.1 & GT+SAM2 \\
lvis & 17,882 & 20,000 & 20,000 & 19.6 / 64 & 23.8 & GT+SAM2 \\
phrasecut & 17,002 & 20,000 & 20,000 & 32.0 / 64 & 0.0 & SAM2 \\
finecops & 12,178 & 20,000 & 20,000 & 33.3 / 64 & 53.9 & SAM2 \\
reasonseg & 239 & 10,608 & 10,608 & 41.0 / 64 & 0.4 & SAM2 \\
\multicolumn{7}{l}{\textit{Video referring}} \\
mevis & 1,000 & 9,961 & 9,961 & 4.3 / 21 & 17.7 & annotated \\
refytvos & 1,931 & 9,487 & 9,487 & 2.6 / 6 & 0.0 & annotated \\
revos & 487 & 5,830 & 5,830 & 6.0 / 31 & 0.4 & annotated \\
refdavis & 39 & 383 & 383 & 3.2 / 8 & 0.0 & annotated \\
\multicolumn{7}{l}{\textit{Objev-Bench, image}} \\
lvis ordinal & 6,370 & 6,370 & 27,935 & 9.2 / 12 & 22.8 & annotated \\
lvis count & 3,810 & 3,810 & 13,682 & 8.8 / 12 & 27.8 & annotated \\
lvis logic & 2,927 & 2,927 & 11,465 & 9.2 / 12 & 25.5 & annotated \\
lvis statement & 5,205 & 5,205 & 10,931 & 4.0 / 4 & 0.0 & annotated \\
lvis same side & 2,134 & 2,134 & 7,390 & 8.3 / 12 & 28.9 & annotated \\
lvis chain & 1,174 & 1,174 & 4,326 & 9.5 / 12 & 27.1 & annotated \\
lvis compare & 654 & 654 & 2,265 & 9.6 / 12 & 28.9 & annotated \\
caption select & 3,647 & 6,870 & 22,770 & 8.3 / 12 & 30.2 & annotated \\
caption text & 1,095 & 2,016 & 4,207 & 4.0 / 4 & 0.0 & annotated \\
reasonseg & 24 & 125 & 368 & 10.1 / 12 & 34.0 & annotated \\
\multicolumn{7}{l}{\textit{Objev-Bench, video}} \\
mevis referring & 250 & 1,010 & 3,167 & 5.8 / 19 & 31.9 & annotated \\
revos referring & 139 & 561 & 1,778 & 5.7 / 16 & 31.6 & annotated \\
revos reasoning & 122 & 406 & 1,277 & 5.7 / 12 & 31.8 & annotated \\
groundmore select & 168 & 340 & 1,046 & 2.8 / 5 & 32.5 & annotated \\
groundmore text & 115 & 115 & 240 & 4.0 / 4 & 0.0 & annotated \\
\multicolumn{7}{l}{\textit{Association}} \\
assoc adjacent & 35 & 2,345 & 7,035 & 4.3 / 8 & 33.3 & annotated \\
assoc crossing & 35 & 2,345 & 7,035 & 4.5 / 9 & 33.3 & annotated \\
assoc long & 35 & 2,310 & 6,930 & 4.7 / 9 & 33.3 & annotated \\
\midrule
Total & & 335,651 & 428,781 & & & \\
\bottomrule
\end{fittab}
\label{tab:train_ledger}
\end{table}

\noindent\textbf{Association Questions.}
\Cref{tab:assoc_bench} poses association as grouped decisions on two frames of DanceTrack val, with base, change-reference and remove-target variants, and scores the test half of 312 groups and 936 questions.
Zero-shot generative Qwen models reach 17 to 26\% exact accuracy.
The Objev-Bench models transfer partly, at 34 to 46\%, and 1,500 updates on association questions from DanceTrack train raise them to 63.7 to 70.8\%, with hybrid and text boxes highest at 70.8 and 70.6. The tracker uses this hybrid model.

\section{Objev on Every Benchmark}
\label{sec:supp_generalist}
\begin{table*}[t]
\centering
\caption{Objev Checkpoints on Every Benchmark. One grouped Yes/No interface for every benchmark, next to references that are task-tuned models of this paper or released systems with their own prompt.}
\vspace{-2mm}
\renewcommand{\arraystretch}{1.1}
\small
\begin{fittab}{\textwidth}{c|l|l|ccc|>{\raggedright\arraybackslash}p{5.2cm}}
\toprule
\hdrow & & & \multicolumn{3}{c|}{Objev} & \\
\hdrow & \multirow{-2}{*}{Benchmark} & \multirow{-2}{*}{Metric} & 0.8B & 4B & 9B & \multirow{-2}{*}{Reference} \\
\dblrule
 & Objev-Bench, filtered & Exact / Group & 59.5 / 33.6 & 71.7 / 49.1 & 73.5 / 51.6 & 71.5 / 47.5 (hybrid, Objev-Bench train only) \\
 & Objev-Bench video, 2 endpoints & Exact / Group & 50.6 / 24.0 & 58.8 / 34.4 & 64.3 / 41.1 & -- \\
 & Objev-Caption & Exact / Group & 94.0 / 86.9 & 97.2 / 93.9 & 99.2 / 97.7 & -- \\
\multirow{-4}{*}{\rotatebox{90}{Decision}} & Association, 8 frames & Exact / Group & 57.5 / 28.8 & 71.4 / 49.0 & 73.8 / 51.9 & -- \\
\midrule
 & gRefCOCO val & gIoU / N-acc & 81.2 / 67.2 & 85.2 / 72.6 & 85.5 / 73.7 & 87.5 / 85.7 (selector A) \\
 & RefCOCO val & Acc@0.5 & 94.9 & 96.9 & 96.9 & 97.1 (dedicated, Qwen3.5-4B) \\
 & RefCOCO testA & Acc@0.5 & 95.5 & 97.3 & 97.8 & -- \\
 & RefCOCO testB & Acc@0.5 & 93.6 & 95.9 & 95.9 & -- \\
 & RefCOCO+ val & Acc@0.5 & 88.7 & 93.0 & 93.6 & 94.5 (dedicated, Qwen3.5-4B) \\
 & RefCOCO+ testA & Acc@0.5 & 92.1 & 95.5 & 95.8 & -- \\
 & RefCOCO+ testB & Acc@0.5 & 84.7 & 89.4 & 90.7 & -- \\
 & RefCOCOg val & Acc@0.5 & 92.5 & 95.4 & 96.1 & 96.1 (dedicated, Qwen3.5-4B) \\
 & RefCOCOg test & Acc@0.5 & 92.1 & 95.1 & 95.4 & -- \\
\multirow{-10}{*}{\rotatebox{90}{Oracle}} & D$^3$ (intra-scenario) & gIoU / N-acc & 71.1 / 69.7 & 72.3 / 68.3 & 74.4 / 71.5 & 76.9 / 77.8 (Tokens-Q, gRefCOCO); 62.4 / 54.0 (RAS-13B) \\
\midrule
 & gRefCOCO val, Co-DETR & gIoU / N-acc & 74.0 / 69.3 & 77.8 / 73.9 & 78.1 / 74.6 & 80.3 / 84.6 (selector A); 68.9 / 57.2 (RAS-13B) \\
 & RefCOCO val, SAM2 & Acc@0.5 & 78.0 & 79.7 & 79.6 & -- \\
 & RefCOCO testA, SAM2 & Acc@0.5 & 82.3 & 83.5 & 83.4 & -- \\
 & RefCOCO testB, SAM2 & Acc@0.5 & 71.7 & 73.9 & 74.1 & -- \\
 & RefCOCO+ val, SAM2 & Acc@0.5 & 73.9 & 77.2 & 77.3 & -- \\
 & RefCOCO+ testA, SAM2 & Acc@0.5 & 79.3 & 81.7 & 81.6 & -- \\
 & RefCOCO+ testB, SAM2 & Acc@0.5 & 66.4 & 69.6 & 70.5 & -- \\
 & RefCOCOg val, SAM2 & Acc@0.5 & 73.6 & 75.4 & 75.4 & -- \\
 & RefCOCOg test, SAM2 & Acc@0.5 & 74.1 & 76.0 & 76.5 & -- \\
 & ReasonSeg val & gIoU / cIoU & 51.6 / 52.0 & 60.8 / 57.2 & 60.5 / 55.5 & 40.8 / 32.1 (RAS-13B); 62.6 / 65.0 (Sa2VA-4B) \\
 & ReasonSeg test & gIoU / cIoU & 51.6 / 47.7 & 62.6 / 60.6 & 63.3 / 60.4 & 39.5 / 33.8 (RAS-13B); 59.2 / 57.3 (Sa2VA-4B) \\
 & PhraseCut test & gIoU / cIoU & 43.8 / 47.5 & 45.7 / 48.6 & 46.7 / 49.1 & 38.1 / 40.2 (Tokens-Q, gRefCOCO) \\
 & Ref-L4 & Acc@0.5 & 67.3 & 69.8 & 70.2 & 65.2 (Tokens-Q, gRefCOCO) \\
 & FineCops-Ref test & Acc@0.5 / N-acc & 42.3 / 81.6 & 48.2 / 85.5 & 50.6 / 84.3 & 46.3 / 56.0 (Tokens-Q, gRefCOCO) \\
 & MaskGroups-HQ val & gIoU / cIoU & 55.0 / 64.0 & 61.7 / 69.7 & 63.0 / 70.7 & 49.4 / 62.7 (selector A); 55.3 / 59.1 (RAS-13B) \\
 & MeViS valid, SAM2.1 tracks & J\&F & 41.6 & 48.2 & 50.2 & 42.4 (video-only tokens, 4 frames) \\
\multirow{-17}{*}{\rotatebox{90}{Predicted}} & Ref-DAVIS17 valid, SAM2.1 tracks & J\&F & 59.8 & 62.5 & 62.3 & 46.7 (video-only tokens, 4 frames) \\
\bottomrule
\end{fittab}
\label{tab:generalist_all}
\end{table*}

\Cref{tab:generalist_all} evaluates the Objev checkpoints on every benchmark through the grouped decision prompt, with the candidates and candidate order of the per-benchmark evaluations; the references use their own prompts, so each comparison also changes the prompt.
The all-task training set has 335,651 groups and 428,781 questions (\Cref{tab:train_ledger}). Its media do not overlap any evaluation split. \Cref{tab:provenance} gives the role of every split and the media it shares with the selection splits.
\begin{table*}[t]
\centering
\caption{Role of Every Evaluation Split. Media are distinct source images or videos, matched across benchmarks by COCO or Visual Genome image, ReasonSeg file, video clip or DanceTrack sequence. \emph{Train} counts media shared with the Objev training set. \emph{Selection media} counts media shared with a split used for selection. Role: S chose the recipe (and, for Objev-Bench dev, the instance representation and the inference variants), T chose the absence threshold $\tau$, R is reported only.}
\vspace{-2mm}
\renewcommand{\arraystretch}{1.05}
\small
\begin{fittab}{0.9\textwidth}{l|r|r|l|c}
\toprule
\hdrow Split & Media & Train & Selection media & Role \\
\dblrule
RefCOCO val & 1,500 & 0 & 1,500 in gRefCOCO val & S \\
RefCOCO testA / testB & 1,500 & 0 & 1 in gRefCOCO val & R \\
RefCOCO+ val / testA / testB & 3,000 & 0 & 1,500 in RefCOCO val, 1,501 in gRefCOCO val & R \\
RefCOCOg val / test & 3,900 & 0 & 185 in RefCOCO val, 185 in gRefCOCO val & R \\
Ref-L4 & 9,735 & 0 & 1,495 in RefCOCO val, 1,496 in gRefCOCO val & R \\
FineCops-Ref test & 4,313 & 0 & 19 in RefCOCO val, 19 in gRefCOCO val & R \\
gRefCOCO val & 1,501 & 0 & 1,500 in RefCOCO val & S, T \\
gRefCOCO testA / testB & 1,500 & 0 & 1 in gRefCOCO val & R \\
ReasonSeg val & 200 & 0 & -- & S \\
ReasonSeg test & 779 & 0 & 100 in Objev-Bench dev & R \\
D$^3$ & 7,100 & 0 & 93 in Objev-Bench dev & R \\
PhraseCut test & 2,545 & 0 & -- & R \\
MaskGroups-HQ val & 661 & 0 & -- & R \\
MeViS valid\_u & 50 & 0 & -- & S \\
MeViS valid & 140 & 0 & -- & R \\
Ref-DAVIS17 valid & 30 & 0 & -- & S \\
Association, dev half & 12 & 0 & -- & S \\
Association, test half & 13 & 0 & -- & R \\
Objev-Caption test & 290 & 0 & -- & R \\
Objev-Bench dev & 921 & 0 & -- & S \\
Objev-Bench test & 1,597 & 0 & -- & R \\
\bottomrule
\end{fittab}
\label{tab:provenance}
\end{table*}

The Objev-Bench rows of \Cref{tab:generalist_all} are on the filtered dev, and Objev-Caption and association on their test halves.
Video rows use 8 frames and every predicted track, MeViS is J\&F on the expressions with a target of the 140-video valid split, and all values are percentages.
\begin{table}[t]
\centering
\caption{Objev Latency from the Evaluation Runs. Median ms per question on one H100 with unmerged LoRA and batch 1, media decoding excluded. Cand.\ is the median number of options.}
\vspace{-2mm}
\renewcommand{\arraystretch}{1.1}
\small
\begin{fittab}{0.6\linewidth}{l|c|cc}
\toprule
\hdrow & & \multicolumn{2}{c}{Objev} \\
\hdrow \multirow{-2}{*}{Benchmark} & \multirow{-2}{*}{Cand.} & 0.8B & 4B \\
\dblrule
Objev-Bench, 8 frames & 8 & 135 & 198 \\
Objev-Caption & 8 & 60 & 89 \\
Association, 8 frames & 4 & 204 & 277 \\
Association, 2 frames & 4 & 89 & 114 \\
gRefCOCO testA, oracle & 10 & 58 & 91 \\
gRefCOCO testA, Co-DETR & 25 & 77 & 178 \\
RefCOCO testA, oracle & 10 & 64 & 97 \\
RefCOCO testA, SAM2 & 36 & 98 & 231 \\
ReasonSeg test, SAM2 & 36 & 114 & 246 \\
MeViS valid, SAM2.1 tracks & 32 & 215 & 374 \\
\bottomrule
\end{fittab}
\label{tab:alltask_latency}
\end{table}

Objev uses the question layout, so its cost grows with the number of options (\Cref{tab:alltask_latency}).
In the evaluation runs, with unmerged LoRA, the 4B model takes 89\,ms per Objev-Caption question and 195\,ms per Objev-Bench question with eight options, and 178 to 374\,ms with 25 to 36 predicted candidates.
The matched job times Objev-4B at 114.8\,ms and Objev-0.8B at 60.5\,ms on gRefCOCO val with Co-DETR candidates and merged LoRA (\Cref{tab:latency_suite}). Images, LoRA merging and job differ between the two, so the matched job is the latency reference.

\noindent\textbf{Complete Candidate Lists.}
\begin{table}[t]
\centering
\caption{Complete Candidate Lists in the Continuation. The upper part gives validation scores of each checkpoint, where $N{>}24$ keeps the expressions with more candidates than the cap of the first stage. The lower part describes the candidate lists of training and validation.}
\vspace{-2mm}
\renewcommand{\arraystretch}{1.1}
\small
\begin{fittab}{\linewidth}{c|l|ccc|cc}
\toprule
\hdrow & & \multicolumn{3}{c|}{gRefCOCO, Co-DETR} & \multicolumn{2}{c}{RefCOCO, SAM2} \\
\hdrow \multirow{-2}{*}{Size} & \multirow{-2}{*}{Checkpoint} & gIoU & N-acc & $N{>}24$ & Acc & $N{>}24$ \\
\dblrule
 & Stage 1 & 53.5 & 46.2 & 23.5 & 45.1 & 29.9 \\
 & Capped, 1k & 65.7 & 65.2 & 49.4 & 63.4 & 56.2 \\
 & Capped, 2k & 54.3 & 48.2 & 26.8 & 31.1 & 10.0 \\
 & Complete, 1k & 76.5 & 77.7 & 75.1 & 77.3 & 76.0 \\
\multirow{-5}{*}{0.8B} & Complete, 2k & 74.0 & 69.3 & 72.5 & 78.0 & 76.9 \\
\midrule
 & Stage 1 & 68.0 & 63.1 & 52.8 & 73.0 & 69.1 \\
 & Capped, 1k & 73.9 & 68.5 & 66.6 & 78.4 & 76.8 \\
 & Capped, 2k & 68.2 & 61.8 & 54.6 & 75.6 & 72.7 \\
 & Complete, 1k & 77.5 & 73.5 & 76.1 & 79.3 & 78.3 \\
\multirow{-5}{*}{4B} & Complete, 2k & 77.8 & 73.9 & 76.5 & 79.7 & 78.8 \\
\bottomrule
\end{fittab}
\\[2mm]
\begin{fittab}{\linewidth}{c|l|cc|cc}
\toprule
\hdrow & & & & \multicolumn{2}{c}{Kept by the cap} \\
\hdrow & \multirow{-2}{*}{Lists} & \multirow{-2}{*}{Mean} & \multirow{-2}{*}{$N{>}24$} & Gold & Negatives \\
\dblrule
 & GT, capped & 10.0 & 0.0 & 100.0 & 93.8 \\
 & GT, complete & 10.6 & 6.6 & -- & -- \\
 & SAM2, capped & 21.8 & 0.4 & 100.0 & 61.0 \\
\multirow{-4}{*}{\rotatebox{90}{Training}} & SAM2, complete & 34.8 & 69.0 & -- & -- \\
\midrule
 & gRefCOCO, Co-DETR & 30.2 & 42.9 & -- & -- \\
\multirow{-2}{*}{\rotatebox{90}{Val}} & RefCOCO, SAM2 & 35.6 & 70.1 & -- & -- \\
\bottomrule
\end{fittab}
\label{tab:continuation_diag}
\end{table}

The first stage caps every referring candidate list at 24 and keeps every target. The cap shortens 69.0\% of the SAM2 training lists and 6.6\% of the oracle ones, and 42.9 and 70.1\% of the gRefCOCO and RefCOCO validation lists are longer (\Cref{tab:continuation_diag}).
Both continuations run 2,000 updates from the first-stage checkpoint on the same questions and differ only in whether the referring lists are capped.
For Objev-4B, against the capped continuation, the complete one gains 21.9 [20.0, 23.9] gIoU on gRefCOCO val expressions with more than 24 candidates and 0.3 [0.0, 0.6] on the others, and 6.0 [5.0, 7.1] and $-0.2$ [$-0.5$, 0.2] Acc on RefCOCO val with SAM2 masks.
The gap to selector A on gRefCOCO val is 12.3 [11.1, 13.4] gIoU after the first stage, 12.1 [11.1, 13.1] after the capped continuation and 2.5 [2.0, 3.0] after the complete one.
The step-1000 checkpoints show that the capped continuation is not monotone. At 4B it reaches 73.9 gIoU after 1,000 updates and falls back to 68.2 after 2,000, and at 0.8B it falls from 65.7 to 54.3, with RefCOCO accuracy on long lists falling from 56.2 to 10.0. The complete continuation is stable at 4B, 77.5 and 77.8, so the complete minus capped difference is 3.6 [2.9, 4.3] gIoU at 1,000 updates and 9.6 [8.6, 10.6] at 2,000. Relative to the first-stage checkpoint, complete lists add 9.8 [8.7, 11.0].

\noindent\textbf{Candidate Diagnostics and Interventions.}
\label{sec:supp_intervention}
\begin{table*}[t]
\centering
\caption{Candidate Diagnostics and Training Interventions on Development Data. Each diagnostic keeps the RefCOCO val and gRefCOCO val image, expression and targets, 3,000 expressions in all, and changes only the oracle candidates, namely the number $N$ of candidates with nested negatives, four negatives of other (Easy) or the target (Hard) category, and each target offered whole or as two complementary halves (Split). A to D continue Objev-4B for 1,000 updates. B samples the number of negatives and keeps hard ones first, C adds a second view of each question (reordered, a negative dropped, a target removed or targets split) with its own loss, and D ties corresponding outputs across the views and the union of split halves. Values are gIoU except Objev-Bench dev exact accuracy, averaged over seeds 0 to 2 for A, C and D. Seed standard deviations are at most 1.0 except Split, 3.0 for A and 2.6 for D. Cost is candidate judgments and seconds per update relative to A.}
\vspace{-2mm}
\renewcommand{\arraystretch}{1.1}
\footnotesize
\begin{fittab}{\textwidth}{l|cccccc|cc|cc|cc|c|c}
\toprule
\hdrow & \multicolumn{6}{c|}{Candidates $N$} & \multicolumn{2}{c|}{Negatives} & \multicolumn{2}{c|}{Targets} & \multicolumn{2}{c|}{Validation} & Bench & \\
\hdrow \multirow{-2}{*}{Model} & 8 & 16 & 24 & 32 & 48 & 64 & Easy & Hard & Whole & Split & gRefCOCO & ReasonSeg & dev & \multirow{-2}{*}{Cost} \\
\dblrule
Stage 1, capped & 92.1 & 90.7 & 90.1 & 88.2 & 60.9 & 39.1 & 97.9 & 95.1 & 94.9 & 68.5 & 68.0 & 57.0 & 71.0 & -- \\
Capped cont. & 92.0 & 90.1 & 89.5 & 87.6 & 64.0 & 48.9 & 97.3 & 94.7 & 94.8 & 69.4 & 68.2 & 56.6 & 71.0 & -- \\
Objev-4B & 92.0 & 90.2 & 89.7 & 89.2 & 89.2 & 88.7 & 97.1 & 94.9 & 94.9 & 63.8 & 77.8 & 60.8 & 71.7 & -- \\
\midrule
A, CE & 92.0 & 90.1 & 89.5 & 89.1 & 88.8 & 88.6 & 97.2 & 95.2 & 95.0 & 66.6 & 77.1 & 60.6 & 71.1 & 1.0/1.0 \\
B, augmented & 91.7 & 89.8 & 88.8 & 88.6 & 88.2 & 88.0 & 98.3 & 95.7 & 95.2 & 72.4 & 76.7 & 61.4 & 70.1 & 0.8/0.9 \\
C, variants & 92.3 & 90.3 & 89.5 & 89.0 & 88.6 & 88.3 & 94.9 & 94.2 & 93.9 & 90.1 & 77.3 & 59.8 & 71.6 & 1.9/1.9 \\
D, C with ties & 92.1 & 89.9 & 88.9 & 88.1 & 87.4 & 87.1 & 94.4 & 94.1 & 93.9 & 84.0 & 74.7 & 58.2 & 71.5 & 1.9/1.9 \\
\bottomrule
\end{fittab}
\label{tab:intervention}
\end{table*}

The cap changes no label. The 99,225 capped training questions keep the gold set of their complete version and lose only negatives.
With image, expression and targets fixed, the first-stage model holds 88.2 gIoU at 32 oracle candidates and falls to 60.9 at 48 and 39.1 at 64, the capped continuation reaches 48.9 at 64, and Objev-4B stays at 88.7 (\Cref{tab:intervention}). Complete-list training changes the number of candidates, the share of targets among them and the sequence length together, with lists of up to 64 in training, so the gain cannot be assigned to the count alone, but it holds where only the count varies.
We then asked whether training on candidate interventions improves the decisions further, with a rule fixed before any result. Arm D had to exceed B on the count or granularity diagnostics, keep its gain on UPN candidates, and lose at most 0.5 gIoU on gRefCOCO or ReasonSeg val.
Grouped variants (C) raise Split gIoU from 66.6 to 90.1, on halves of the kind C trains on, but lower Easy by 2.3, Hard by 1.0 and ReasonSeg by 0.8. The ties of D lower every column against C except Whole, where the two are equal, by 2.6 gIoU on gRefCOCO val, so D fails the rule and Objev keeps the plain continuation.
Seeds 0 to 2 of A differ by up to 1.9 gIoU on gRefCOCO val, so single-seed differences of that size on this split are within training noise.

\noindent\textbf{Matched All-Task Controls.}
\label{sec:supp_alltask}
\begin{table*}[t]
\centering
\caption{Matched All-Task Controls. Every row is trained with the Objev recipe, 13,400 updates on capped candidate lists and 2,000 on complete lists from the same Qwen3.5 weights, and differs from Objev only in the instance representation or the readout. RefCOCO is Acc@0.5 with oracle candidates, gRefCOCO val uses Co-DETR candidates, ReasonSeg test SAM2 masks and MeViS valid\_u SAM2.1 tracks. Objev-4B over three seeds varies by at most 0.95 on these columns except Bench group (1.2).}
\vspace{-2mm}
\renewcommand{\arraystretch}{1.1}
\footnotesize
\begin{fittab}{\textwidth}{l|l|cc|cc|c|c|cc|c}
\toprule
\hdrow & & \multicolumn{2}{c|}{RefCOCO} & \multicolumn{2}{c|}{gRefCOCO val} & ReasonSeg & MeViS & \multicolumn{2}{c|}{Objev-Bench} & Assoc. \\
\hdrow \multirow{-2}{*}{Size} & \multirow{-2}{*}{Model} & testA & testB & gIoU & N-acc & test & valid\_u & exact & group & exact \\
\dblrule
\multirow{6}{*}{0.8B} & Objev (hybrid, question layout) & 95.5 & 93.6 & 74.0 & 69.3 & 51.6 & 48.2 & 59.5 & 33.6 & 57.5 \\
 & Text boxes & 95.5 & 93.4 & 73.5 & 68.2 & 51.3 & 42.5 & 52.0 & 25.1 & 55.6 \\
 & Object tokens & 95.8 & 93.7 & 74.4 & 70.8 & 51.2 & 49.2 & 56.5 & 28.9 & 54.7 \\
 & Hybrid, after-list readout & 95.6 & 93.4 & 74.2 & 69.3 & 52.8 & 48.3 & 59.3 & 34.5 & 58.1 \\
 & RAS-style (tokens, after-list) & 95.9 & 93.5 & 74.2 & 69.1 & 52.2 & 49.4 & 57.1 & 31.7 & 55.1 \\
 & Hybrid, generation & 95.5 & 93.3 & 72.6 & 66.4 & 51.3 & 54.3 & 57.3 & 31.6 & 61.2 \\
\midrule
\multirow{6}{*}{4B} & Objev (hybrid, question layout) & 97.3 & 95.9 & 77.8 & 73.9 & 62.6 & 57.8 & 71.7 & 49.1 & 71.4 \\
 & Text boxes & 97.2 & 95.5 & 77.4 & 72.9 & 61.8 & 57.3 & 68.9 & 43.8 & 69.6 \\
 & Object tokens & 97.5 & 95.6 & 78.1 & 75.9 & 61.4 & 57.0 & 68.5 & 44.8 & 65.5 \\
 & Hybrid, after-list readout & 97.4 & 95.7 & 78.3 & 75.2 & 62.8 & 56.6 & 70.8 & 47.3 & 72.1 \\
 & RAS-style (tokens, after-list) & 97.3 & 95.9 & 78.3 & 75.3 & 60.6 & 57.8 & 67.7 & 44.1 & 67.0 \\
 & Hybrid, generation & 97.1 & 95.7 & 76.7 & 70.6 & 61.4 & 58.3 & 70.0 & 46.5 & 75.6 \\
\midrule
\multirow{6}{*}{9B} & Objev (hybrid, question layout) & 97.8 & 95.9 & 78.1 & 74.6 & 63.3 & 60.1 & 73.5 & 51.6 & 73.8 \\
 & Text boxes & 97.7 & 96.0 & 77.7 & 72.8 & 63.4 & 58.8 & 73.0 & 49.9 & 73.2 \\
 & Object tokens & 97.6 & 96.0 & 79.4 & 78.0 & 62.9 & 58.8 & 72.4 & 49.1 & 68.3 \\
 & Hybrid, after-list readout & 97.8 & 96.0 & 79.1 & 76.1 & 63.0 & 60.6 & 74.6 & 53.0 & 74.1 \\
 & RAS-style (tokens, after-list) & 97.6 & 95.8 & 79.0 & 76.2 & 61.8 & 60.1 & 72.1 & 50.5 & 69.0 \\
 & Hybrid, generation & 97.5 & 95.9 & 77.6 & 72.0 & 63.4 & 60.2 & 75.2 & 52.8 & 77.8 \\
\bottomrule
\end{fittab}
\label{tab:alltask_controls}
\end{table*}

Under one two-stage all-task recipe from the same Qwen3.5 weights (\Cref{tab:alltask_controls}), Objev-4B exceeds text boxes by 2.8 and object tokens by 3.2 exact on Objev-Bench dev, and by 5.3 and 4.3 group, while referring accuracy with oracle candidates differs by at most 0.4 and object tokens reach 2.0 points more gRefCOCO val N-acc.
The RAS-style model keeps the RAS design of one visual token per candidate, every candidate in the prompt and an independent score per candidate read after the list, but pools over the candidate box instead of its mask and uses our backbone, data and recipe; it therefore changes input and readout together and does not reproduce RAS-13B. The after-list readout of the same hybrid instances is within 1.3 points on every column except Objev-Bench group ($-1.8$), and generation is 1.7 exact below on dev and 3.3 points below in N-acc but 4.2 above on association. On Objev-Bench test, Objev-4B exceeds the all-task text-box and token models by 3.0 [2.1, 3.9] and 1.8 [0.9, 2.7] and the after-list readout by 0.3 [$-0.5$, 1.1], but is 3.5 [2.5, 4.5] below the all-task generation model, which takes 2.2 times as long per image question (\Cref{tab:latency_readout}); Objev-9B exceeds that model by 1.4 and Qwen3.5-9B trained on text boxes from Objev-Bench alone (\Cref{tab:objev_bench_more}, not the all-task 9B text-box control below) by 6.5 [5.5, 7.5]. At 0.8B and 9B, hybrid instances exceed text boxes by 7.5 and 0.5 exact on dev, object tokens by 3.0 and 1.1, and the RAS-style model (object tokens read after the list) by 2.4 and 1.4. At 9B the after-list readout and generation are 1.1 and 1.7 above the question layout on dev. On test the 9B text-box and after-list models both reach 69.9 exact against 69.5 for Objev-9B, differences of $-0.4$ [$-1.3$, 0.5] and $-0.4$ [$-1.2$, 0.4] for Objev-9B, while object tokens reach 66.1 ($+3.4$ [2.4, 4.4]) and the RAS-style model 68.5 ($+1.0$ [0.1, 2.0]). At 9B the lead of hybrid instances over text boxes therefore does not hold on test, and the after-list readout shows no detected difference from the question layout. The all-task 9B generation model reaches 72.3 exact, 2.9 [1.9, 3.8] above Objev-9B, against 3.5 at 4B, and 0.7 [$-0.3$, 1.8] above Objev-9B with averaged option orders.

\noindent\textbf{Counterfactual Absence.}
\label{sec:supp_absence}
\begin{table}[t]
\centering
\caption{Counterfactual Absence Supervision. Same first stage, data and 2,000 updates, with or without the added no-target questions. gRefCOCO with the Co-DETR candidates released with RAS at 0.5, RefCOCO and RefCOCO+ testB with oracle candidates, MeViS valid\_u J\&F, Objev-Bench exact.}
\vspace{-2mm}
\renewcommand{\arraystretch}{1.1}
\small
\begin{fittab}{\linewidth}{l|cc|cc|cc|c|cc}
\toprule
\hdrow & \multicolumn{2}{c|}{gRef testA} & \multicolumn{2}{c|}{gRef testB} & & & & \multicolumn{2}{c}{Objev-Bench} \\
\hdrow \multirow{-2}{*}{Model} & gIoU & N-acc & gIoU & N-acc & \multirow{-2}{*}{RefC} & \multirow{-2}{*}{RefC+} & \multirow{-2}{*}{MeViS} & Dev & Test \\
\dblrule
Objev-0.8B & 77.2 & 64.3 & 68.5 & 63.2 & 93.6 & 84.7 & 48.2 & 59.5 & 52.0 \\
+ absence & 79.1 & 74.9 & 70.2 & 71.3 & 93.9 & 84.7 & 46.8 & 59.2 & 51.1 \\
\midrule
Objev-4B & 80.2 & 70.2 & 71.7 & 65.1 & 95.9 & 89.4 & 57.8 & 71.7 & 64.6 \\
+ absence & 81.5 & 78.3 & 72.9 & 71.5 & 96.1 & 90.2 & 57.4 & 71.3 & 63.5 \\
\midrule
Objev-9B & 80.3 & 70.4 & 71.5 & 63.4 & 95.9 & 90.7 & 60.1 & 73.5 & 69.5 \\
+ absence & 81.9 & 80.1 & 73.7 & 73.2 & 95.9 & 91.0 & 60.3 & 73.6 & 69.1 \\
\bottomrule
\end{fittab}
\label{tab:absence}
\end{table}

The counterfactual questions are built from the complete-list all-task set, 14,111 from RefCOCO+ and 14,095 from RefCOCOg groups. On gRefCOCO val with Co-DETR candidates they add 2.9 [2.6, 3.3] gIoU and 7.8 [7.1, 8.6] N-acc, and with oracle candidates val gIoU rises from 85.2 to 88.7. The T-acc cost is 0.5 to 1.0 points with Co-DETR candidates at 4B. At 0.8B the gains are larger, 4.0 [3.6, 4.4], 1.9 [1.6, 2.2] and 1.7 [1.3, 2.1] gIoU and 10.5, 10.6 and 8.1 N-acc on val, testA and testB, for 1.1 to 2.2 points of T-acc and 1.4 J\&F on MeViS. At 9B they are 3.6 [3.3, 4.0], 1.6 [1.3, 1.9] and 2.2 [1.8, 2.6] gIoU and 9.4, 9.7 and 9.8 N-acc, for 0.7 to 1.5 points of T-acc, with MeViS $+0.2$ and Objev-Bench dev and test exact $+0.1$ and $-0.4$.

\noindent\textbf{Training Seeds.}
\label{sec:supp_seeds}
Retrained with seeds 1 and 2 under the Objev-Bench recipe, the four Imajev-4B representations keep their order on the filtered dev. Hybrid exceeds text boxes by 4.29 [2.76, 5.75], 3.43 [1.80, 4.85] and 3.92 [2.38, 5.41] exact for seeds 0 to 2, a mean of 3.88 with standard deviation 0.43, tokens by 3.92 $\pm$ 0.60 and marks by 7.06 $\pm$ 1.13. Under the all-task recipe, we retrained Objev-4B, its text-box control and its after-list control with seeds 1 and 2. On Objev-Bench test, hybrid instances exceed text boxes by 3.0 [2.1, 3.9], 3.8 [2.9, 4.7] and 3.2 [2.3, 4.1] exact for seeds 0 to 2, all intervals above zero. The after-list readout differs by $+0.3$ [$-0.5$, 1.1], $+1.7$ [0.9, 2.5] and $-0.4$ [$-1.2$, 0.5], so the two readouts do not differ consistently in accuracy.

\noindent\textbf{Joint Training versus Specialists.}
\label{sec:supp_specialist}
\begin{table}[t]
\centering
\caption{Joint Model versus Task Specialists. Each specialist is trained with the Objev-4B recipe on one task family with that family's share of the updates. Populations, candidates and metrics are those of the main tables; differences are Objev-4B minus specialist, with paired 95\% intervals over source media for question benchmarks.}
\vspace{-2mm}
\renewcommand{\arraystretch}{1.1}
\small
\begin{fittab}{\linewidth}{l|l|c|c|l}
\toprule
\hdrow Family & Benchmark & Specialist & Objev-4B & Difference \\
\dblrule
Association & Association, test half, exact & 62.5 & 71.4 & $+8.9$ [5.7, 12.6] \\
Caption & Objev-Caption, test half, exact & 96.5 & 97.2 & $+0.7$ [$-0.3$, 1.9] \\
Objev-Bench & Objev-Bench dev, exact & 70.7 & 71.7 & $+1.0$ [$-0.5$, 2.4] \\
Objev-Bench & Objev-Bench test, exact & 66.0 & 64.6 & $-1.3$ [$-2.2$, $-0.5$] \\
Referring & gRefCOCO val gIoU & 78.5 & 77.8 & $-0.7$ \\
Referring & gRefCOCO val N-acc & 75.5 & 73.9 & $-1.6$ \\
Referring & RefCOCO testA Acc@0.5, oracle & 97.5 & 97.3 & $-0.2$ \\
Referring & RefCOCO testB Acc@0.5, oracle & 95.6 & 95.9 & $+0.3$ \\
Referring & RefCOCOg test Acc@0.5 & 75.9 & 76.0 & $+0.1$ \\
Referring & PhraseCut test gIoU & 46.2 & 45.7 & $-0.5$ \\
Referring & FineCops-Ref Acc@0.5, with target & 50.7 & 48.2 & $-2.6$ \\
Referring & FineCops-Ref N-acc & 83.9 & 85.5 & $+1.5$ \\
Referring & ReasonSeg test gIoU & 61.7 & 62.7 & $+1.1$ \\
Video & MeViS valid J\&F & 36.0 & 48.2 & $+12.2$ \\
Video & Ref-DAVIS17 valid J\&F & 55.0 & 62.5 & $+7.5$ \\
\bottomrule
\end{fittab}
\label{tab:specialist}
\end{table}

Each specialist of \Cref{tab:specialist} is trained with the Objev-4B recipe (hybrid instances, question layout, seed 0, effective batch 32) on one task family only, for that family's share of the 13,400 capped and 2,000 complete-list updates: 8,415 and 1,256 for referring, 2,684 and 401 for Objev-Bench, 843 and 126 for captions, 802 and 120 for video and 656 and 98 for association. Each specialist thus sees as many updates on its family as Objev-4B does, without the other families, so the comparison holds task exposure fixed, not total compute. Every value uses the population, candidates and metric of the main tables: association and Objev-Caption on their test halves, the filtered Objev-Bench dev, and every SAM2.1 track on MeViS valid and Ref-DAVIS17. Objev-4B stays within 1.6 points of the referring specialist on all referring metrics except FineCops-Ref, where it is 2.6 lower with a target and 1.5 higher in N-acc; it shows no detected difference on captions and on Objev-Bench dev and is 1.3 [0.5, 2.2] exact lower on Objev-Bench test. It is higher on the families with the fewest updates: 8.9 [5.7, 12.6] exact on association and 12.2 and 7.5 J\&F on MeViS valid and Ref-DAVIS17. One shared checkpoint therefore costs at most 2.6 points against any exposure-matched specialist and gains most where a family has little training data of its own; whether specialists trained longer close the video and association gaps is not tested.

\noindent\textbf{Calibration of Objev-4B.}
\label{sec:supp_calibration}
We count a candidate as correct when its mask has IoU of at least 0.5 with a target, and score existence by the largest candidate probability. With Co-DETR candidates, expected calibration error over 15 bins is 0.7, 0.7 and 1.5 points on gRefCOCO val, testA and testB, and existence AUROC is 0.938, 0.935 and 0.852. On the unfiltered Objev-Bench dev, 5,783 questions of which 1,300 have no target, ECE is 2.3 and AUROC 0.925. Candidate-level ECE is dominated by the many negatives and does not measure existence calibration. Existence AUROC stays below that of selector A, 0.951 and 0.879 on testA and testB, and a threshold chosen on val does not transfer to testB (\Cref{tab:objev_threshold}), so the rejection deficit is not only a threshold effect.

\section{End-to-End References}
\label{sec:exp_e2e}
\begin{table}[t]
\centering
\caption{Native-pipeline references using each model's original outputs. RefCOCO reports raw Acc@0.5, gRefCOCO raw-mask gIoU on the 14,229-expression export, and J\&F on the 2,236 expressions with targets of MeViS valid (\cref{tab:video}). Box-only models have no raw-mask gIoU. Sa2VA-4B was not evaluated on the complete gRefCOCO split; on the 500-image subset of \cref{tab:latency_e2e}, scored with our protocol, it reaches 39.5 gIoU with 12.4 N-acc, that is, it almost never rejects a no-target expression. Outputs are not mapped to oracle candidates. Latency is the median per image.}
\label{tab:e2e}
\small
\renewcommand{\arraystretch}{1.1}
\setlength{\tabcolsep}{2.8pt}
\begin{tabular}{@{}lcccc@{}}
\toprule
Model & RefCOCO & gRefCOCO & MeViS & Latency \\
\midrule
SAM~3~\cite{carion2025sam3} & 68.4 & 68.8 & 41.1 & 58\,ms \\
Qwen3-VL-4B, boxes & 91.8 & -- & -- & 774\,ms \\
Sa2VA-4B~\cite{yuan2025sa2va} & 93.1 & -- & 47.1 & 207\,ms \\
Jag-0.8B~\cite{zhu2026jag} & 91.2 & -- & -- & 54\,ms \\
InstructSAM-2B~\cite{yuan2026instructsam} & 89.2 & 62.0 & -- & 207\,ms \\
\bottomrule
\end{tabular}
\end{table}

\Cref{tab:e2e} lists end-to-end models on their own outputs.
They solve a task that includes segmentation and are trained on different data.
With Co-DETR candidates Tokens-Q reaches 92.7 Acc@0.5 on RefCOCO val, against 93.1 for Sa2VA-4B end to end, so selection on detector candidates does not beat an end-to-end model of the same size there.
Its latencies are earlier per-model measurements. \Cref{tab:speed,tab:latency_e2e} compare end to end with candidate generation within one job, and the other selector latencies exclude generation.
\begin{table}[t]
\centering
\caption{Published gRefCOCO Results. Rows above the rule are reported by each paper with its own masks or candidates. FT marks fine-tuning on gRefCOCO train after general training, RL marks reinforcement learning after it, and the LISA row is reported by GSVA. Absence rows add counterfactual no-target questions to the all-task continuation (\Cref{tab:absence}), and Objev FT rows continue the all-task checkpoint for 2,000 updates on gRefCOCO train.}
\vspace{-2mm}
\renewcommand{\arraystretch}{1.1}
\small
\begin{fittab}{0.8\linewidth}{l|c|ccc|ccc|ccc}
\toprule
\hdrow & & \multicolumn{3}{c|}{val} & \multicolumn{3}{c|}{testA} & \multicolumn{3}{c}{testB} \\
\hdrow \multirow{-2}{*}{Method} & \multirow{-2}{*}{Masks} & gIoU & cIoU & N-acc & gIoU & cIoU & N-acc & gIoU & cIoU & N-acc \\
\dblrule
ReLA~\cite{liu2023gres} & Own & 63.60 & 62.42 & 56.37 & 70.03 & 69.26 & 59.02 & 61.02 & 59.88 & 58.40 \\
LISA-Llama2-13B, FT~\cite{lai2024lisa} & Own & 65.24 & 63.96 & 57.49 & 69.99 & 71.00 & 55.43 & 62.11 & 62.29 & 56.34 \\
GSVA-Vicuna-7B, FT~\cite{xia2024gsva} & Own & 66.47 & 63.29 & 62.43 & 71.08 & 69.93 & 65.31 & 62.23 & 60.47 & 60.56 \\
GSVA-Llama2-13B, FT~\cite{xia2024gsva} & Own & 70.04 & 66.38 & 66.02 & 73.29 & 72.79 & 64.72 & 65.45 & 63.20 & 62.47 \\
Latent-VG~\cite{yu2025latentvg} & Own & 72.45 & 68.23 & 70.42 & 74.51 & 73.53 & 68.64 & 66.12 & 64.16 & 62.34 \\
PropVG~\cite{dai2025propvg} & Own & 73.29 & 69.23 & 72.83 & 74.43 & 74.20 & 69.87 & 65.87 & 64.76 & 64.97 \\
DeRIS-L~\cite{dai2025deris} & Own & 77.67 & 72.00 & 82.22 & 75.30 & 73.73 & 78.30 & 67.99 & 67.38 & 66.81 \\
Text4Seg-13B~\cite{lan2025text4seg} & Own & 74.8 & 69.8 & -- & 75.1 & 74.3 & -- & 68.0 & 67.1 & -- \\
HiMTok-8B, FT~\cite{wang2025himtok} & Own & 72.1 & 70.4 & -- & 73.5 & 74.9 & -- & 71.7 & 72.0 & -- \\
ARGenSeg-8B~\cite{wang2025argenseg} & Own & 74.7 & 72.2 & -- & 73.7 & 73.6 & -- & 70.4 & 70.0 & -- \\
Ground-V PSALM-G5, FT~\cite{zong2025groundv} & Own & 67.3 & 68.0 & 87.2 & 77.3 & 75.2 & 89.7 & 78.9 & 73.1 & 90.6 \\
SAMTok-3B, RL~\cite{zhou2026samtok} & Own & 79.4 & 73.7 & 81.5 & 79.4 & 77.7 & 77.7 & 71.3 & 69.8 & 72.0 \\
VGent, FT~\cite{kang2025vgent} & Own & 77.14 & 69.33 & 83.33 & -- & -- & -- & -- & -- & -- \\
RAS-13B General~\cite{cao2025ras} & Co-DETR & 68.86 & 64.44 & 57.19 & 74.83 & 74.40 & 54.86 & 66.74 & 64.51 & 54.13 \\
RAS-13B, FT~\cite{cao2025ras} & Co-DETR & 74.64 & 70.48 & 69.05 & 77.45 & 76.99 & 64.62 & 69.42 & 67.90 & 62.92 \\
\midrule
Objev-0.8B & Co-DETR & 74.00 & 70.34 & 69.32 & 77.19 & 77.45 & 64.29 & 68.47 & 67.57 & 63.18 \\
Objev-4B & Co-DETR & 77.82 & 73.76 & 73.94 & 80.19 & 80.04 & 70.16 & 71.70 & 71.46 & 65.11 \\
Objev-9B & Co-DETR & 78.14 & 74.25 & 74.65 & 80.34 & 80.18 & 70.42 & 71.52 & 71.26 & 63.39 \\
Objev-0.8B, absence & Co-DETR & 77.99 & 72.85 & 79.86 & 79.07 & 78.27 & 74.86 & 70.16 & 68.55 & 71.31 \\
Objev-4B, absence & Co-DETR & 80.71 & 75.19 & 81.78 & 81.53 & 80.65 & 78.28 & 72.92 & 71.47 & 71.45 \\
Objev-9B, absence & Co-DETR & 81.77 & 76.36 & 84.04 & 81.94 & 80.83 & 80.14 & 73.69 & 72.40 & 73.20 \\
Objev-4B, FT & Co-DETR & 80.45 & 75.39 & 79.95 & 82.20 & 81.47 & 78.11 & 74.54 & 73.45 & 72.18 \\
Objev-9B, FT & Co-DETR & 81.13 & 75.90 & 81.91 & 82.47 & 81.56 & 80.90 & 74.93 & 73.55 & 74.26 \\
Objev-4B, absence, FT & Co-DETR & 81.33 & 76.07 & 82.08 & 82.54 & 81.51 & 80.45 & 75.37 & 74.15 & 75.18 \\
Objev-9B, absence, FT & Co-DETR & 81.31 & 76.09 & 82.27 & 82.25 & 81.40 & 80.54 & 75.36 & 73.94 & 75.74 \\
\bottomrule
\end{fittab}
\label{tab:reported_gres}
\end{table}

\begin{table}[t]
\centering
\caption{Published Referring Video Segmentation Results. Rows above the rule are reported by each paper with its own masks, MeViS on the official valid server except VRS-HQ and UniPixel, which do not state how they score it. Objev rows use SAM2.1 tracks, MeViS on the expressions with targets.}
\vspace{-2mm}
\renewcommand{\arraystretch}{1.1}
\small
\begin{fittab}{0.7\linewidth}{l|c|ccc|ccc}
\toprule
\hdrow & & \multicolumn{3}{c|}{Ref-DAVIS17 valid} & \multicolumn{3}{c}{MeViS valid} \\
\hdrow \multirow{-2}{*}{Method} & \multirow{-2}{*}{Backbone} & J\&F & J & F & J\&F & J & F \\
\dblrule
LMPM~\cite{ding2023mevis} & Swin-T & -- & -- & -- & 37.2 & 34.2 & 40.2 \\
DsHmp~\cite{he2024dshmp} & Swin-T & 64.0 & 60.8 & 67.2 & 46.4 & 43.0 & 49.8 \\
DsHmp~\cite{he2024dshmp} & Swin-B & 64.9 & 61.7 & 68.1 & -- & -- & -- \\
ReferDINO~\cite{liang2025referdino} & Swin-T & 66.7 & 62.9 & 70.7 & 48.0 & 43.6 & 52.3 \\
ReferDINO~\cite{liang2025referdino} & Swin-B & 68.9 & 65.1 & 72.9 & 49.3 & 44.7 & 53.9 \\
SAMWISE~\cite{cuttano2025samwise} & SAM2-B & 70.6 & 67.4 & 74.5 & 49.5 & 46.6 & 52.4 \\
MPG-SAM2~\cite{rong2025mpgsam2} & SAM2-L & 72.4 & 68.8 & 76.0 & 53.7 & 50.7 & 56.7 \\
VISA~\cite{yan2024visa} & Chat-UniVi-13B & 70.4 & 67.0 & 73.8 & 44.5 & 41.8 & 47.1 \\
VRS-HQ~\cite{gong2025vrshq} & Chat-UniVi-13B & 74.4 & 71.0 & 77.9 & 50.9 & 48.0 & 53.7 \\
SOLA~\cite{kim2024sola} & SAM2-L & -- & -- & -- & 48.6 & 45.2 & 52.1 \\
GLUS~\cite{lin2025glus} & 7B & -- & -- & -- & 51.3 & 48.5 & 54.2 \\
UniPixel~\cite{liu2025unipixel} & 7B & 76.4 & 72.7 & 80.1 & 55.8 & 53.2 & 58.3 \\
VideoLISA~\cite{bai2024videolisa} & 3.8B & 68.8 & 64.9 & 72.7 & 44.4 & 41.3 & 47.6 \\
Sa2VA~\cite{yuan2025sa2va} & 4B & 73.8 & -- & -- & 46.2 & -- & -- \\
\midrule
Objev & 0.8B & 59.8 & 56.7 & 62.9 & 41.6 & 39.3 & 43.9 \\
Objev & 4B & 62.5 & 59.5 & 65.5 & 48.2 & 46.1 & 50.3 \\
Objev & 9B & 62.3 & 59.6 & 65.0 & 50.2 & 48.0 & 52.4 \\
\bottomrule
\end{fittab}
\label{tab:reported_video}
\end{table}

\noindent\textbf{Published Results.}
\Cref{tab:reported_gres,tab:reported_video} copy the numbers that end-to-end methods report in their papers, on their own masks and after their own training, so they are unmatched references. With the same Co-DETR candidates on gRefCOCO val, the released decision models Imajev-4B and d1-3B, asked zero-shot through their own yes/no readout about each marked candidate, reach 44.6 and 28.4 gIoU and 55.0 and 33.8 N-acc, against 77.8 and 73.9 for Objev-4B.
On gRefCOCO all published rows are trained on gRefCOCO train, and RAS-13B uses the Co-DETR masks that our models receive.
Objev-4B exceeds every published testA gIoU, SAMTok-3B by 0.8. On val SAMTok-3B reaches 79.4 gIoU, above the 77.8 of Objev-4B. On testB HiMTok-8B equals it at 71.7 and Ground-V reaches 78.9, though Ground-V trains on COCO 2017 images, which include the gRefCOCO test images, and does not state that they were excluded.
DeRIS-L, Ground-V, SAMTok-3B and VGent have higher N-acc than Objev-4B on every split they report.
On Ref-DAVIS17 the published video models reach 64.0 to 76.4 J\&F, above the 62.5 of Objev-4B with SAM2.1 tracks that cover 73.8\% of the targets.

\section{Qualitative Results}
\label{sec:supp_qual}
\begin{figure*}[t]
\centering
\includegraphics[width=\textwidth]{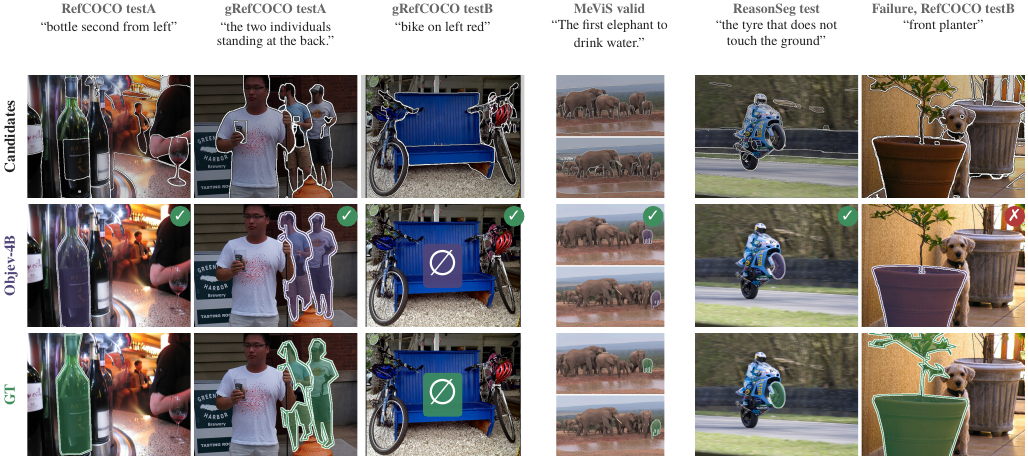}
\vspace{-2mm}
\caption{Predictions of Objev-4B. A check marks Acc@0.5 on RefCOCO, gIoU of at least 0.5 or a correct empty answer on gRefCOCO and ReasonSeg, and J\&F of at least 0.5 on MeViS.}
\label{fig:qualitative}
\end{figure*}

\Cref{fig:qualitative} shows predictions of Objev-4B on the reported splits, with SAM2 candidates on RefCOCO and ReasonSeg, the Co-DETR candidates on gRefCOCO and every SAM2.1 track on MeViS. The gRefCOCO columns are a multi-target and a no-target expression, the MeViS column shows two of the eight sampled frames, and the last column is a failure on RefCOCO testB whose target is covered by a candidate.

\section{Object-Token Components}
\label{sec:supp_components}
\begin{table}[t]
\centering
\caption{Components of the Object Token on RefCOCO. Acc@0.5 of selector A with SAM2 candidates on testA and testB and with oracle candidates on val.}
\vspace{-2mm}
\renewcommand{\arraystretch}{1.1}
\small
\begin{fittab}{0.65\linewidth}{l|l|cc|c}
\toprule
\hdrow & & \multicolumn{2}{c|}{SAM2} & Oracle \\
\hdrow \multirow{-2}{*}{Variant} & \multirow{-2}{*}{Token $o_i$} & testA & testB & val \\
\dblrule
Full & $\bar v_i+W\bar v_i+g(b_i)$ & 83.77 & 73.78 & 97.05 \\
Default init & same, random init & 83.72 & 73.86 & 96.93 \\
Pooled only & $\bar v_i$ & 83.56 & 73.35 & 96.49 \\
No geometry & $\bar v_i+W\bar v_i$ & 83.40 & 73.39 & 96.43 \\
No projection & $\bar v_i+g(b_i)$ & 83.61 & 73.82 & 96.91 \\
Geometry only & $g(b_i)$ & 83.60 & 73.97 & 95.62 \\
\bottomrule
\end{fittab}
\label{tab:adapter_ablation}
\end{table}

\Cref{tab:adapter_ablation} ablates the components of \Cref{eq:objtok} in selector A.
The selector A recipe starts from Qwen3.5-4B with SAM2 training candidates. All rows run on one GPU with 32 accumulation steps, and default init keeps the random initialization of $W$ and the last layer of $g$.
With SAM2 candidates, a token that carries only box geometry, $g(b_i)$, matches the full token on testA and testB, so on single-target referring the pooled appearance adds no measurable accuracy there. With oracle candidates on val it is 1.4 points below the full token.
On Objev-Bench, by contrast, a geometry-only token removes the gain of hybrid over text boxes (\Cref{sec:exp_bench}).

\end{document}